\ifdefined\XeTeXversion\else\ifdefined\directlua\else\pdfoutput=1\fi\fi 
\RequirePackage{fix-cm}
\documentclass[11pt]{article}
\PassOptionsToPackage{lining}{FiraMono}
\usepackage[nologo]{thefinai}

\usepackage{float}
\usepackage{placeins}
\usepackage{pifont}
\usepackage{makecell}
\usepackage{algorithm}
\usepackage{algpseudocode}
\crefname{algorithm}{Algorithm}{Algorithms}
\Crefname{algorithm}{Algorithm}{Algorithms}

\newcommand{\meanstd}[2]{%
  \ensuremath{#1{\scriptstyle\pm#2}}%
}

\newtcbox{\hlcell}[1][finaiblue!15]{%
  enhanced, nobeforeafter, tcbox raise base,
  arc=2pt, colback=#1, frame hidden, boxrule=0pt,
  boxsep=0pt, left=3pt, right=3pt, top=1.2pt, bottom=1.2pt%
}
\newtcbox{\hlcellsm}[1][finaiblue!15]{%
  enhanced, nobeforeafter, tcbox raise base,
  arc=1.6pt, colback=#1, frame hidden, boxrule=0pt,
  boxsep=0pt, left=1.8pt, right=1.8pt, top=1pt, bottom=1pt%
}

\title{Self Decision Distillation:\\
  From Token Prediction to Jev-Like Typed Decision Making}
\date{\today}

\author{%
  Haobo Fu\textsuperscript{1,*,\dag}, 
  Weiming Liu\textsuperscript{1,\dag}, 
  Zhengcheng Wang\textsuperscript{1,\dag}, 
  Hanlin Yang\textsuperscript{1,\dag},
  Xinzhe Ni\textsuperscript{1,\dag}, 
  Liang Zhu\textsuperscript{1,\dag}, 
  Zhe Ni\textsuperscript{1,\dag}, 
  Wentao Zhou\textsuperscript{1,\dag}, 
  Baofeng Zhang\textsuperscript{1,\dag},
  Liwen Zhu\textsuperscript{1,\dag}, 
  Wenkai Fang\textsuperscript{2,\dag}, 
  Yingsha Xie\textsuperscript{3,\dag}, 
  Xiliang Zhang\textsuperscript{1}, 
  Xianliang Wang\textsuperscript{1}, 
  Jiahao Wu\textsuperscript{1}, 
  Zihang Ma\textsuperscript{1,4}, 
  Xincheng Yao\textsuperscript{1,5}, 
  Haitong Ma\textsuperscript{1,5}, 
  Stefano V. Albrecht\textsuperscript{6},
  Shumin Deng\textsuperscript{2}, 
  Li Shen\textsuperscript{3}, 
  Shuai Li\textsuperscript{5}, 
  Jialin Liu\textsuperscript{7}, 
  Kai Li\textsuperscript{8},
  Junliang Xing\textsuperscript{9},
  Fangyun Zhou\textsuperscript{1},
  Minwen Deng\textsuperscript{1},
  Qiang Fu\textsuperscript{1},
  Wei Yang\textsuperscript{1,*}%
}
\affiliation[1]{Tencent AIPD}
\affiliation[2]{Zhejiang University}
\affiliation[3]{Sun Yat-sen University}
\affiliation[4]{Fudan University}
\affiliation[5]{Shanghai Jiao Tong University}
\affiliation[6]{Nanyang Technological University}
\affiliation[7]{Lingnan University}
\affiliation[8]{Institute of Automation, Chinese Academy of Sciences}
\affiliation[9]{Tsinghua University}

\authornote{\textsuperscript{*}Project lead}
\authornote{\textsuperscript{\dag}Core contributors}

\correspondence{\href{mailto:haobofu@tencent.com}{haobofu@tencent.com}}
\metadata[Website]{\href{https://tencent-aipd.github.io/llm2jev-sdd}{tencent-aipd.github.io/llm2jev-sdd}}

\begin{document}

\begin{abstract}
TypeSafe's \emph{System-1} model, Jev, matches frontier large language models (LLMs) on \emph{System-1} decision tasks at much lower cost and latency.
We study LLM2Jev---how to adapt a pretrained LLM on labeled tasks into a single-pass Jev model to maximize typed decision quality without autoregressive decoding.
Since an LLM's accuracy often relies on autoregressive token-by-token reasoning, we ask whether such reasoning can be distilled into fast intuition, i.e., how Jev makes decisions.
To this end, we propose \mbox{\textbf{Self Decision Distillation (SDD)}}, where an LLM distills its own reasoning into a Jev student initialized from itself with minimal and effective architectural changes.
SDD trains the student with (i) a cross-entropy loss over options via a lightweight scoring head and (ii) an auxiliary, option-conditioned next-token prediction loss supervised by self-generated reasoning rationales via the original pretrained language modeling head (discarded at inference).
Moreover, an information bottleneck via an attention mask couples rationale supervision with decision readout, leading to better representations for decision making than label-only supervision.
Across multiple \emph{System-1} benchmarks, SDD improves data efficiency and final performance over label-only fine-tuning and alternative reasoning distillation baselines.
Notably, as shown in \cref{fig:teaser_orak}, our SDD-fine-tuned \mbox{Qwen3-4B-Jev} surpasses much larger zero-shot frontier LLMs on the LLM game benchmark Orak, while being on average $\boldsymbol{{\sim}40\times}$~faster and $\boldsymbol{{\sim}284\times}$~cheaper in end-to-end serving than the second-best, GPT-6.2 Sol.
\end{abstract}

\maketitle

\begin{figure}[!ht]
    \centering
    \includegraphics[width=\linewidth]{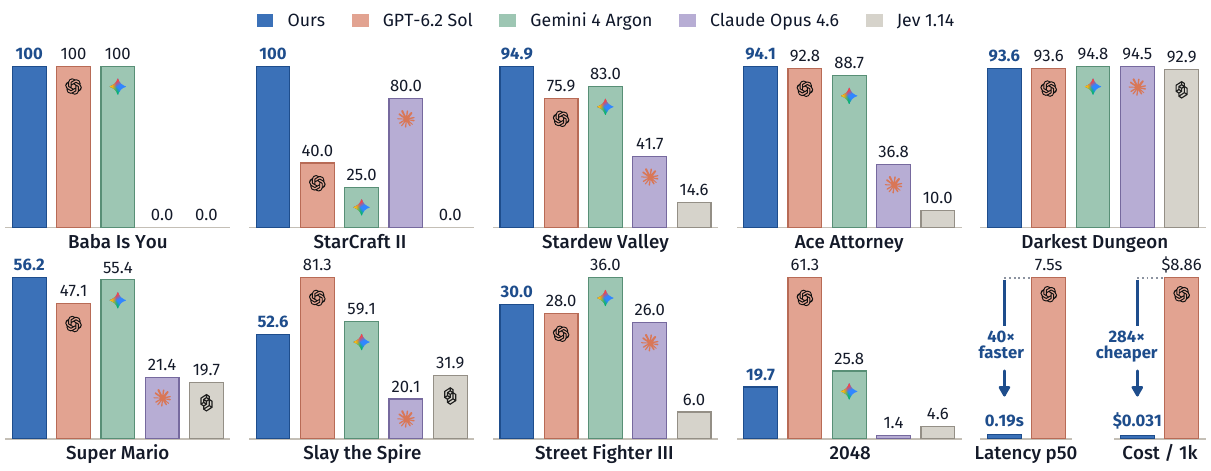}
    \caption{Scores (0--100) for Qwen3-4B-Jev (Ours) and other zero-shot models on Orak~\citep{park2026orak}. Median latency per decision and cost per 1{,}000 decisions are averaged over all nine games.}
    \label{fig:teaser_orak}
\end{figure}
\clearpage

\section{Introduction}

\label{sec:intro}
Recent advances in large language models (LLMs) \citep{gpt4,gemini,anthropic2026claudeopus46,grattafiori2024llama,deepseekr1,yang2025qwen3,team2025kimi,li2025minimax,hunyuan4preview,glm2024chatglm} have demonstrated increasingly impressive reasoning and instruction-following abilities. The phenomenal performance of LLMs is largely driven by their \emph{autoregressive token prediction}: the model completes a task or reaches a correct answer by generating a sequence of intermediate tokens (known as the reasoning trace). As explained in chain-of-thought (CoT) \citep{wei2022cot}, this significantly improves the ability of LLMs to perform complex reasoning, as opposed to directly producing the answer. However, deploying these advanced LLMs in the real world is expensive. This is partly because every task or question requires $m$ sequential forward passes to generate an $m$-token reasoning trace (along with growing attention and KV cache overhead), incurring latency and compute that scale with the length of the reasoning trace. Given the wide spectrum of possible tasks in the real world, a natural question arises: as opposed to tasks such as chatbots or code generation where the answer itself is a sequence of tokens, is autoregressive token prediction necessary for tasks (the so-called \emph{System-1} tasks) where the desired output is a single typed decision?

The recent Jev model \citep{typesafe2026jev} from TypeSafe answers the question: a model that emits typed, schema-constrained decisions can match frontier LLMs on \emph{System-1} tasks at a fraction of the cost and latency. As described on TypeSafe's website, Jev is a decision-only model, which takes structured input (such as `state', `question', and `options') and returns typed probabilities instead of generated text in a single forward pass. Since the technical details of TypeSafe Jev are not fully revealed, there have been several follow-ups \citep{semif2026, apus2026fastbrowseruse, nimble2026, kev2026, li2026llm, shen2026lightdecision}, trying to replicate the performance of Jev. In some follow-ups, the option-position logits are read out as the probability after a single forward pass without decoding in the original LLM, which can be either training-free or supervised fine-tuned. Some other follow-ups append an additional head to the LLM, which is then supervised fine-tuned using Jev-like training data. None of these follow-ups has tried to exploit the reasoning ability of an LLM to aid the development of a Jev model, with one exception \citep{duan2026general}, which we compare with and discuss in our experiments. Yet, as we show in our experiments (\cref{subsubsec:rq2}), reasoning capability is still crucial for some \emph{System-1} tasks. This elicits the underlying problem, which we term LLM2Jev (\cref{sec:prelim-problem}), studied in this paper: how can we effectively adapt a pretrained LLM into its single-pass Jev version to maximize typed decision quality without autoregressive decoding? 



Prior to the Jev model, there have been various related research efforts on making reasoning more efficient in LLMs, such as reasoning in a latent space \citep{hao2024training, cheng2024compressed}, length-compressible reasoning \citep{kang2025c3ot, ma2025cot}, distilling from long explicit reasoning models to short or implicit reasoning models \citep{yu2024distilling, deng2023implicit, deng2024explicit}, learning to skip some reasoning steps \citep{liu2024can}, reinforcement-learning-based methods \citep{chen2024not, luo2026o1}, etc. For a complete overview on this topic, readers may refer to some of the surveys \citep{chen2026reasoning, sui2025stop, feng2025efficient}. However, despite achieving efficiency and performance improvements, none of these methods is fully applicable to the problem of LLM2Jev. The unifying reason, in a nutshell, is that every surveyed method still optimizes within the autoregressive generative substrate, while Jev eliminates autoregressive decoding entirely, replacing it with one parallel forward pass to a typed decision head. More profoundly, there is a non-negligible gap between the task of autoregressive token
prediction and one single-pass decision making, which poses unique challenges we need to address in LLM2Jev.


We focus on decoder-only LLMs in this paper. Since initially the Jev backbone in LLM2Jev is inherited verbatim from its original LLM, an immediate challenge we face is how we modify the original decoder-only Transformer \citep{vaswani2017attention} architecture for the purpose of typed decision making while maximizing the utility of the original parameters, which are trained for next-token prediction. The way we architecturally turn an LLM into its Jev version is to reuse the causal LLM backbone to encode the shared context once and replay each option in parallel, outputting a hidden state for each option in the question. A shared linear layer is then added to transform each hidden state into a scalar, and the softmax operation is applied to these scalars, obtaining the final probability distribution over the options\footnote{We explain our method using the Choice typed decision, and the extension to Noul and Score typed decisions is straightforward.}. As we show in our experiments (\cref{sec:exp-arch}), our architecture achieves higher accuracy, stronger option-count scalability, and better permutation robustness than related architectures in the LLM2Jev literature. We hypothesize that the main reason is that our architecture preserves the information integration ability of the original LLM better than existing alternatives.

A baseline training method on our new architecture for LLM2Jev would be supervised fine-tuning (SFT) of the model on a labeled dataset $\{ (x, y^\star) \}$, where $x$ denotes the input context (i.e., state, question, and options) and $y^\star$ denotes the ground-truth label. Yet, given the small volume of the dataset $\{ (x, y^\star) \}$ compared to that of LLM pretraining, supervision only on $\{ (x, y^\star) \}$ pairs may incur a shortcut problem, where the model's predicted decision $y$ relies on superficial correlations in $x$. To alleviate this shortcut problem, we propose to add an auxiliary learning task, where the model is also trained to perform next-token prediction of self-generated CoT reasoning traces from the base LLM for each option. Moreover, we introduce an information bottleneck to further improve the representation learning process for decision making in LLM2Jev. While the general idea of learning through auxiliary tasks has been extensively investigated in deep learning \citep{liu2019self} and reinforcement learning \citep{lyle2021effect}, whether and how it applies to LLM2Jev is still an open question. To summarize, we make the following contributions in this paper:

\begin{itemize}
\item \textbf{Scope of Research.} We identify a new research problem named LLM2Jev, where a pretrained LLM is adapted on labeled decision tasks into its Jev version so that typed decisions can be made in a single forward pass with high decision quality. We argue that both the architecture design and learning algorithm play an important role in LLM2Jev.

\item \textbf{Architecture.} We propose PostOpt, a simple and effective architecture modification to decoder-only LLMs for the problem of LLM2Jev. As we demonstrate in the experiments, our architecture is consistently better than the alternatives in the literature. We analyze and explain this improvement through multiple lenses of experimental analysis.

\item \textbf{Learning Algorithm.} Based on PostOpt, we introduce \emph{Self Decision Distillation} (SDD), a learning algorithm that targets LLM2Jev, where the original LLM (teacher) distills its reasoning ability into its Jev version (student). The student is fine-tuned on both the cross-entropy loss over options and the auxiliary option-dependent next-token prediction loss of teacher-generated CoT reasoning traces, together with an information bottleneck.

\item \textbf{Experiments and Analysis.} We conduct extensive experiments on various benchmarks where typed decision making is applied, in both game and more general decision-making scenarios. Our new architecture PostOpt trained via SDD achieves the strongest overall results across diverse benchmarks (particularly on reasoning-intensive Choice, Noul, and game tasks), which require different levels of reasoning. We conduct comprehensive ablations to study the key design choices in SDD. We analyze the performance gains in both in-distribution and out-of-distribution tasks. 

\item \textbf{Capability at Scale on Games.} We demonstrate that our SDD-fine-tuned Qwen3-4B-Jev model
surpasses much larger zero-shot frontier LLMs on the LLM game benchmark Orak (\cref{fig:teaser_orak}), yet is on average $\sim$40$\times$ faster and $\sim$284$\times$ cheaper in end-to-end serving than the second-best, GPT-6.2 Sol. To the best of our knowledge, this is the first time a Jev model is able to show superior performance to much larger zero-shot frontier LLMs (with thinking mode) on game benchmarks in an end-to-end manner, i.e., without any workflow tailored for breaking the original question (state mapping to final action) into a sequence of sub-questions to simplify Jev decision making.
\end{itemize}

An important feature of the Jev model from TypeSafe is that all answers are accompanied by calibrated probabilities and confidence scores. In this paper, we treat calibration of the resulting typed decisions as a secondary question. We measure it but do not add explicit calibration training, leaving reinforcement-learning-based calibration to future work.

\section[Preliminaries]{Preliminaries}
\label{sec:prelim}

\subsection{\emph{System-1} Decision Tasks}
\label{sec:prelim-tasks}

We consider \emph{System-1} decision tasks as problems whose solution is a single structured decision rather than an open-ended generation, such as chatbots or code generation. Formally, a \emph{System-1} decision task defines a distribution over inputs $x \in \mathcal{X}$ (a state, a question, options, and optional hints, encoded as a token sequence) paired with a ground-truth label $y^\star \in \mathcal{Y}$, where the decision space $\mathcal{Y}$ is \emph{typed} (\cref{sec:prelim-types}). \emph{System-1} decision tasks are often associated with a \emph{System-1} thinking mode, where decisions are made rapidly and directly (e.g., via single-pass inference in Jev). Yet, this does not necessarily mean it suffices to solve \emph{System-1} decision tasks with only \emph{System-1} thinking. For instance, the game of Go is a \emph{System-1} decision task according to our definition, which most would agree requires slow \emph{System-2} thinking to play well, either for humans or computers. In other words, a capable LLM can solve a \emph{System-1} task in \emph{System-2} thinking mode, by generating a reasoning trace $r = (r_1, \dots, r_m)$, $r_t \in \mathcal{V}$ (the vocabulary), before committing to a decision.

\subsection{The Jev Typed Decision Interface}
\label{sec:prelim-types}

A single-pass typed decision model forgoes the autoregressive rollout and instead maps an input directly to a distribution over a typed decision space in one forward pass. We adopt the type system of Jev, which takes as input a shared textual \emph{state} together with a set of independent, typed \emph{questions}, and evaluates each question in parallel against the state in a single forward pass. Without loss of generality, we focus on the single-question setting throughout this paper, as multiple independent questions over a shared state naturally reduce to parallel single-question evaluations sharing the cached state prefix. We consider the three decision types that cover the \emph{System-1} tasks we study:
\begin{itemize}
    \item \textbf{Choice.} A categorical decision over a finite option set, $\mathcal{Y} = \{1, \dots, K\}$. The model outputs a probability distribution over the $K$ options together with a scalar confidence (derived from the predicted distribution, e.g., its maximum probability).
    \item \textbf{Noul.} A Boolean decision $\mathcal{Y} = \{0, 1\}$, for which the model outputs a single probability in $[0,1]$.
    \item \textbf{Score.} An \emph{ordinal} decision over ordered levels like ``$1 \prec 2 \prec \dots \prec S$''. The levels carry an order, so errors between distant levels are worse than between adjacent ones. The decision is reported as a \emph{fractional} value that may fall between adjacent levels, alongside a distribution over levels and a scalar confidence.
\end{itemize}

\subsection{Decoder-only LLMs and Autoregressive Decision Making}
\label{sec:prelim-ar}

\paragraph{Decoder-only LLMs} Modern LLMs are overwhelmingly \emph{decoder-only} Transformers \citep{radford2019language,brown2020language}: a stack of $N$ identical blocks, each composed of masked (causal) multi-head self-attention followed by a position-wise feed-forward network, with residual connections and normalization around both. The causal mask constrains every position to attend only to itself and earlier positions, so the representation at position $t$ summarizes its prefix, i.e., the model never conditions on future tokens. A final linear projection and softmax map the position-$t$ representation to a distribution over the vocabulary $\mathcal{V}$, and the whole network is trained by next-token prediction. Formally, a pretrained LLM $p_{\theta_0}$ with parameters $\theta_0$ defines a factorized distribution over generated token sequences,
\begin{equation}
p_{\theta_0}(r_{1:m} \mid x) = \prod_{t=1}^{m} p_{\theta_0}(r_t \mid x, r_{<t}),
\label{eq:ar}
\end{equation}
where $x$ is the input context and each factor is produced by one forward pass through the stack. Generation is therefore \emph{autoregressive}: a token is sampled from $p_{\theta_0}(r_t \mid x, r_{<t})$ and appended to the context, and the loop repeats, each step extending the KV cache by one position.

\begin{figure}[ht]
    \centering
    \includegraphics[width=0.98\textwidth]{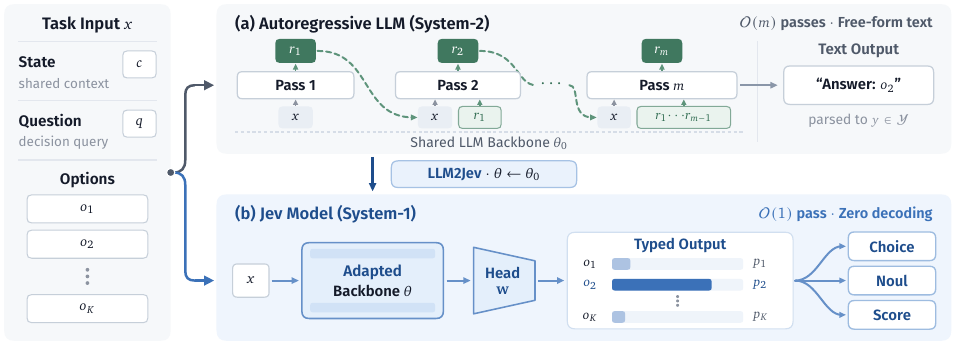}
    \caption{\textbf{The LLM2Jev problem formulation.}
    \textbf{(a)} A pretrained LLM generates an $m$-token reasoning trace autoregressively before answering.
    \textbf{(b)} LLM2Jev adapts the same LLM to produce a typed decision in a single forward pass without decoding.}
    \label{fig:llm2jev_paradigm}
\end{figure}

\paragraph{Solving \emph{System-1} Tasks Autoregressively} This same generative substrate is how a capable LLM solves a \emph{System-1} task in \emph{System-2} mode (\cref{fig:llm2jev_paradigm}(a)). Rather than emitting the decision immediately, the model first generates a reasoning trace $r = (r_1,\dots,r_m)$ via the autoregressive loop in \cref{eq:ar}, and then generates the final answer conditioned on $(x, r)$, which is parsed into a decision $y \in \mathcal{Y}$. CoT prompting elicits such traces, and self-consistency~\citep{wang2022self} further improves reliability by sampling multiple traces and aggregating their parsed answers. The competence of this procedure comes at an inference cost of $\mathcal{O}(m)$ sequential forward passes to generate a length-$m$ trace, plus the growing KV cache over that trace. For a task whose output is a single decision in $\mathcal{Y}$, this serial generation dominates both latency and compute.

\subsection{Formalizing LLM2Jev}
\label{sec:prelim-problem}

As illustrated in \cref{fig:llm2jev_paradigm}, the LLM2Jev problem studies how to adapt a pretrained autoregressive LLM into its \emph{Jev version}---a single-pass typed decision model---on typed decision tasks. Initially, we are given a pretrained LLM  $p_{\theta_0}$ that solves \emph{System-1} tasks in \emph{System-2} mode, together with a labeled dataset $\mathcal{D} = \{(x, y^\star)\}$ of inputs paired with ground-truth labels. The goal is to produce a single-pass decision model $p_{\theta,\mathbf{w}}$ that emits a typed decision (\cref{sec:prelim-types}) in a \emph{single forward pass}, maximizing decision quality on the target task under a fixed $\mathcal{O}(1)$ inference budget without autoregressive reasoning rollouts. Three properties distinguish LLM2Jev from generic distillation \citep{hinton2015distilling} or reasoning compression:

\begin{itemize}
    \item \textbf{Parameter inheritance (minimal delta).} The Jev parameters in LLM2Jev consist of $(\theta, \mathbf{w})$, where the backbone $\theta$ is initialized \emph{verbatim} from the pretrained LLM ($\theta \leftarrow \theta_0$) and lightly adapted during post-training (e.g., via LoRA~\citep{hu2022lora}), and $\mathbf{w}$ denotes optional lightweight typed head parameters with $|\mathbf{w}| \ll |\theta_0|$. The transformation is a lightweight post-training step rather than retraining from scratch.
    \item \textbf{Substrate change (single-pass, non-generative).} At deployment the Jev model performs \emph{no} autoregressive decoding: the $\mathcal{O}(m)$ serial cost in reasoning length $m$ collapses to a single pass, i.e., $\mathcal{O}(1)$ in $m$. This is a change of the inference substrate, not merely a shorter trace.
    \item \textbf{Typed output.} The Jev output conforms to the typed system (Choice / Noul / Score, \cref{sec:prelim-types}). In other words, the Jev model reads out a structured, schema-constrained decision rather than free-form text.
\end{itemize}


\section{Methods}
\label{sec:method}


The first challenge we face in LLM2Jev is designing an effective architectural modification. Ultimately, we need to compute a logit for each option in a typed question. Moreover, this computation should be based on the information of all options rather than only one or a few options, aside from the shared information in state and question. To this end, we propose to modify the decoder-only LLM backbone for the purpose of LLM2Jev in a way such that we can ``replay'' each option. We refer to this architecture as PostOpt. A baseline learning algorithm on PostOpt for LLM2Jev would be simple SFT on a labeled dataset. As we argued in \cref{sec:intro}, simple SFT may incur a shortcut problem when the training data for LLM2Jev is small, given the task differences between LLM (next-token prediction) and Jev (option classification). More importantly, as we demonstrate in the experiments (\cref{subsubsec:rq2}), reasoning is still crucial for an LLM's performance on many \emph{System-1} tasks. Hence, it is worth explicitly distilling the reasoning ability of the original LLM into its Jev version. For these reasons, we develop SDD on top of our new architecture PostOpt. In the rest of this section, we first present PostOpt (\cref{sec:method-postopt}), followed by a description of SDD (\cref{sec:method-sdd}). Afterwards, we summarize our method by presenting the overall training pipeline and its inference mode (\cref{sec:method-train_test}).

\subsection{PostOpt: A New Architecture for LLM2Jev}
\label{sec:method-postopt}

\begin{figure}[t]
    \centering
    \includegraphics[width=0.98\textwidth]{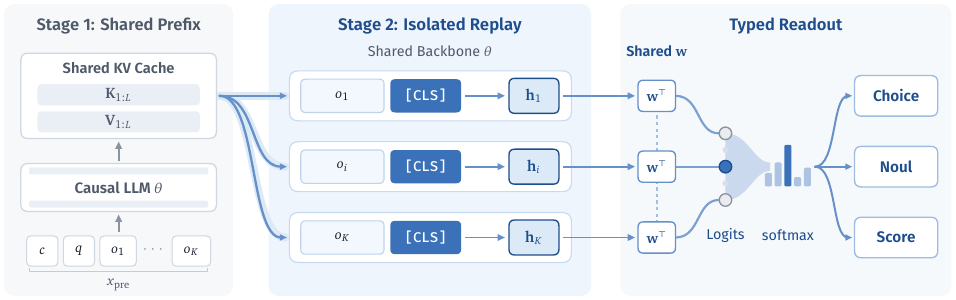}
    \caption{\textbf{The PostOpt architecture for LLM2Jev.} Stage~1 encodes the shared prefix $x_{\mathrm{pre}}$ once to cache context, question, and all options; Stage~2 replays each option $o_i$ followed by \texttt{[CLS]} in parallel with  shared starting positions and cross-option attention masked.}
    \label{fig:postopt_arch}
\end{figure}

We believe a good single-pass typed decision architecture built on a pretrained decoder-only LLM should have the following properties: (i) the scoring of every option $o_1, \dots, o_K$ should condition on the shared state, question, and \emph{all} other options; (ii) the scoring should be symmetric across options and invariant to option order; and (iii) the scoring should be scalable as $K$ grows, so using probabilities on existing vocabulary tokens (e.g., $26$ English letters) as the scoring is insufficient. To satisfy these properties, PostOpt splits context encoding and option scoring into two stages within a single forward pass (\cref{fig:postopt_arch}):
\begin{enumerate}
    \item \textbf{Stage 1: Shared Prefix Encoding.} We concatenate the state, question, and all $K$ options into a shared prefix $x_{\mathrm{pre}}$ and encode it once with standard causal attention. This produces a shared KV cache over the full context.
    \item \textbf{Stage 2: Parallel Option-Isolated Replay.} In the same forward pass, we replay all $K$ options in parallel after $x_{\mathrm{pre}}$, appending a readout token \texttt{[CLS]}\footnote{In practice, we employ an unused special token from the pretrained tokenizer as \texttt{[CLS]}, leaving the vocabulary and embedding table unchanged. See \cref{app:token_implementation} for details.} to each option $o_i$ to summarize $x_{\mathrm{pre}}$ and $o_i$. Specifically, an \emph{option-isolated attention mask} lets each replayed option attend to the shared KV cache and causally to itself, while blocking attention to other replayed options. Also, \emph{shared positional indexing} starts every replayed option at the same position immediately after $x_{\mathrm{pre}}$, avoiding order bias and positional drift.
\end{enumerate}

Furthermore, to produce typed decisions, let $\mathbf{h}_i \in \mathbb{R}^d$ denote the final-layer hidden state at \texttt{[CLS]} for option $o_i$. PostOpt projects each $\mathbf{h}_i$ through a single shared linear readout vector $\mathbf{w} \in \mathbb{R}^d$ and normalizes across the $K$ options via softmax:
\begin{equation}
p_{\theta,\mathbf{w}}(y = i \mid x) = \frac{\exp(\mathbf{w}^\top \mathbf{h}_i)}{\sum_{j=1}^{K} \exp(\mathbf{w}^\top \mathbf{h}_j)}.
\label{eq:postopt_readout}
\end{equation}
The resulting decision distribution $p_{\theta,\mathbf{w}}(\cdot \mid x)$ covers all three Jev types (\cref{sec:prelim-types}): Choice directly, Noul as a binary \texttt{No}/\texttt{Yes} Choice ($K=2$), and Score as an $S$-level Choice ($K=S$). 


\subsection{Self Decision Distillation}
\label{sec:method-sdd}


PostOpt enables a pretrained LLM to score all options in a single forward pass. However, training it solely on decision labels leaves the LLM's explicit reasoning ability largely unexploited. While a decision label specifies which option to choose, the LLM itself can often explain why an option is appropriate or what consequences it may entail. We propose Self Decision Distillation (SDD) to leverage such reasoning as additional supervision for learning option representations, without requiring autoregressive decoding at inference.

\begin{figure}[t]
    \centering
    \includegraphics[width=\linewidth]{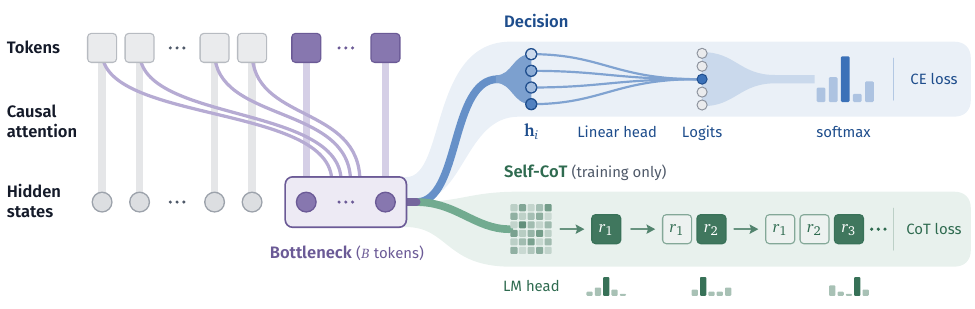}
    \caption{\textbf{Overview of SDD.} An attention mask makes the last $B$ tokens before the split a shared bottleneck for option scoring and rationale prediction. Only the decision branch runs at inference.}
    \label{fig:sdd_method}
\end{figure}

\paragraph{Parallel Rationale Supervision}
We exploit the option-wise structure of PostOpt to supervise the reasoning associated with each option separately. For each selected option $o_i$, we use the frozen pretrained LLM $p_{\theta_0}$ to generate a rationale $r^{(i)}$ offline, explaining why $o_i$ is appropriate or what outcome it may lead to.
A straightforward way to incorporate these rationales is to place them before the decision readout, as in conventional CoT reasoning. This, however, would require generating rationales at inference. Instead, we introduce an auxiliary rationale prediction branch in parallel with the decision branch (\cref{fig:sdd_method}). Both branches start immediately after $o_i$ and share the Transformer backbone. The decision branch scores $o_i$ from the hidden state of \texttt{[CLS]}, while the rationale branch predicts $r^{(i)}$ using the original language modeling head. Since \texttt{[CLS]} cannot attend to the rationale, the auxiliary branch can be removed at inference without changing the decision computation.

\paragraph{Shared Information Bottleneck}
Although the two branches share the same backbone, standard causal attention allows them to extract information independently from the entire input. Consequently, learning to generate better rationales may have limited impact on the representations used for decision-making. To encourage both branches to rely on common representations, we introduce a shared bottleneck (\cref{fig:sdd_method}).
Specifically, we designate the last $B \geq 1$ tokens before the two branches split as the bottleneck $\mathcal{B}_i$ for each option $o_i$. These tokens retain the original causal attention of PostOpt and can thus aggregate information from the shared prefix $x_{\mathrm{pre}}$ and $o_i$. 
We then restrict both branches to attend only to $\mathcal{B}_i$ and their own context.\footnote{We retain the first prefix token as an attention sink~\citep{xiao2024efficient} but omit it from \cref{eq:bottleneck_mask,eq:cot_loss} for clarity.} We refer to the restriction on the rationale branch as \emph{CoT-BN} and that on the decision branch as \emph{CE-BN}. Formally, for a key position $u$, the attention mask $\mathbf{M}$ is defined as
\begin{equation}
\begin{alignedat}{2}
&\text{CoT-BN:}\quad & \mathbf{M}\big(r^{(i)}_t, u\big) &=
\begin{cases}
0, & u \in \mathcal{B}_i \cup \{r^{(i)}_1, \dots, r^{(i)}_t\}, \\
-\infty, & \text{otherwise},
\end{cases} \\
&\text{CE-BN:}\quad & \mathbf{M}\big(\texttt{[CLS]}, u\big) &=
\begin{cases}
0, & u \in \mathcal{B}_i \cup \{\texttt{[CLS]}\}, \\
-\infty, & \text{otherwise}.
\end{cases}
\end{alignedat}
\label{eq:bottleneck_mask}
\end{equation}
For a rationale $r^{(i)} = (r^{(i)}_1, \dots, r^{(i)}_{m_i})$, the auxiliary next-token prediction loss is
\begin{equation}
\mathcal{L}_{\mathrm{CoT}}^{(i)} = -\frac{1}{m_i} \sum_{t=1}^{m_i} \log p_\theta\!\left(r^{(i)}_t \;\middle|\; \mathcal{B}_i, r^{(i)}_{<t}\right).
\label{eq:cot_loss}
\end{equation}

With both restrictions in place, rationale prediction and option scoring rely on the same bottleneck representations in $\mathcal{B}_i$. We jointly optimize the backbone and readout parameters $(\theta, \mathbf{w})$ by minimizing
\begin{equation}
\mathcal{L}(\theta, \mathbf{w})
=
\underbrace{
-\log p_{\theta,\mathbf{w}}(y^\star \mid x)
}_{\mathcal{L}_{\mathrm{CE}}}
+
\lambda \sum_{i=1}^{K}
\alpha_i \mathcal{L}_{\mathrm{CoT}}^{(i)},
\label{eq:sdd_total_loss}
\end{equation}
where $\lambda > 0$ controls the strength of rationale supervision, and $\alpha_i \geq 0$ ($\sum_{i=1}^{K}\alpha_i = 1$) specifies the relative weight of each option's rationale loss.



\subsection{Training and Inference}
\label{sec:method-train_test}

\Cref{alg:sdd} summarizes the training and inference procedures.
During training, all supervised rationales are processed in
parallel via teacher forcing. At inference, we discard the
rationale branches and CoT-BN while retaining CE-BN. The resulting
Jev model scores all options in a single forward pass without
autoregressive decoding.

\begin{algorithm}[htbp]
\caption{LLM2Jev with PostOpt and SDD}
\label[algorithm]{alg:sdd}
\small
\begin{algorithmic}[1]
\Function{Train}{LLM $p_{\theta_0}$, dataset $\mathcal{D}$, bottleneck width $B$, rationale loss weight $\lambda$, option weights $\{\alpha_i\}_{i=1}^{K}$}
    \State Generate offline rationales $r^{(i)}$ using $p_{\theta_0}$
    for each $o_i$ with $\alpha_i > 0$ in $\mathcal{D}$.
    \State Initialize $\theta \leftarrow \theta_0$ and randomly initialize $\mathbf{w}$.
    \For{each training step}
        \State Sample $(x,y^\star)$ and its associated rationales.
        \State Encode $x_{\mathrm{pre}}$ once and replay all options with
        parallel rationale branches under \cref{eq:bottleneck_mask}.
        \State Update $(\theta,\mathbf{w})$ by minimizing
        \cref{eq:sdd_total_loss}.
    \EndFor
    \State \Return Jev model $p_{\theta,\mathbf{w}}$
\EndFunction
\Statex
\Function{Inference}{Jev model $p_{\theta,\mathbf{w}}$, input $x$}
    \State Encode $x_{\mathrm{pre}}$ once and replay all options
    in parallel with CE-BN and no rationale branches.
    \State \Return $p_{\theta,\mathbf{w}}(\cdot \mid x)$
    via \cref{eq:postopt_readout}.
\EndFunction
\end{algorithmic}
\end{algorithm}



\FloatBarrier

\section{Evaluation and Analysis}
\label{sec:experiments}
In this section, we evaluate PostOpt and SDD on various \emph{System-1} benchmarks and test the underlying hypotheses motivating our method design.
Our experimental study is organized around the following six research questions.
\begin{enumerate}[label=\textbf{RQ\arabic*.}, ref=RQ\arabic*]
    \item\label{rq:1} Does readout architecture play an important role in LLM2Jev? (\cref{sec:exp-arch})
    
    \item\label{rq:2} How much performance improvement do explicit reasoning traces bring to the task of \emph{System-1} decision making for LLMs? (\cref{subsubsec:rq2})

    \item\label{rq:3} How does SDD in general compare to other related methods that distill knowledge from a reasoning-enabled teacher to a Jev-like student? (\cref{sec:exp-sdd})

    \item\label{rq:4} Under what circumstances and from what perspectives does SDD outperform other baselines and why? (\cref{sec:exp-mechanism})

    \item\label{rq:5} How much does each component of SDD contribute, and how robust is SDD to its hyperparameters? (\cref{sec:exp-ablation})

    \item\label{rq:6} In the domain of games, is SDD able to fine-tune a much smaller (e.g., 4B) Jev model that outperforms much larger zero-shot frontier LLMs (with reasoning enabled) while being significantly faster and cheaper? (\cref{sec:exp-orak})
    
\end{enumerate}

\subsection{Experimental Setup}
\label{sec:exp-setup}

\paragraph{Benchmarks}
We conduct our experiments using both general decision benchmarks and an LLM game benchmark. The non-game experiment contains 27 benchmarks covering a broad range of decision-making tasks like mathematical reasoning, logical reasoning, commonsense question answering, etc. These benchmarks cover three decision tasks across Choice, Noul and Score, where 17 benchmarks are in-distribution (ID) with our training dataset and the remaining 10 benchmarks are held out for out-of-distribution (OOD) testing. More information about these benchmarks and the data splits is provided in \cref{app:non_game_benchmark}.
For game decision-making, we evaluate on nine games from the Orak benchmark \citep{park2026orak} spanning six game genres with text states and discrete action menus: Action (\emph{Street Fighter III} [SF3], \emph{Super Mario} [Mario]), Strategy (\emph{StarCraft II} [SC2], \emph{Slay the Spire} [STS]), RPG (\emph{Darkest Dungeon} [DD]), Puzzle (\emph{Baba Is You} [Baba], \emph{2048}), Adventure (\emph{Ace Attorney} [AA]), and Simulation (\emph{Stardew Valley} [SV]). Detailed descriptions of these games and their training and validation splits are given in \cref{app:game_benchmarks}.

\paragraph{CoT Data Generation}
All auxiliary CoT traces are self-generated offline by each Jev student's same-size frozen base teacher (an LLM). In game scenarios, different action options lead to distinct outcomes and thus produce different CoT texts across options. Therefore, we apply the auxiliary CoT task to all option branches\footnote{In practice, for game decisions with more than ten options, we prompt the frozen base LLM to select up to ten options per decision for training efficiency, always including the ground-truth action (\cref{app:cot_generation}).}.
In non-game scenarios, however, CoT rationales for both the ground-truth option and other options mainly consist of an overall reasoning of the question, making the CoT content highly similar across options. As a result, we apply the auxiliary CoT task solely to the branch for the ground-truth option.
More details of the CoT generation procedures are provided in \cref{app:cot_generation}. 

\paragraph{Backbone and Baselines}
We use Qwen3-4B \citep{yang2025qwen3} as the default backbone unless otherwise stated. For architecture baselines, we compare our PostOpt against two representative architectures: Logits Readout \citep{zhuang2026startlux} 
and Kev \citep{kev2026}. The former makes decisions by directly reading out option-token probabilities from the original LLM's final-layer language modeling head, whereas the latter uses a shared pointer head to obtain decision probabilities for each option. The details of these architectures are shown in \cref{app:model-architecture}. For baselines of learning algorithms, we compare SDD against SFT, Curriculum \citep{liu2026uft} and LUPI (Learning Using Privileged Information, \citet{vapnik2009new})  built on the same PostOpt architecture. SFT trains PostOpt with the cross-entropy loss of options only. Curriculum augments SFT with a hint-decreasing mechanism: the self LLM generated CoT (as hints to the question) is put into the context of the PostOpt student, and the hints are gradually diminished via a curriculum during the whole training process. LUPI trains a PostOpt teacher via SFT with the hints (i.e., the privileged information) always in the context. Afterwards, the PostOpt student, which has no access to the hints, is trained via both the hard and soft label (from the PostOpt teacher) cross-entropy loss.

\paragraph{Metrics}
We evaluate discrete Choice, Noul, and offline game action selection using Accuracy (Acc), and Score tasks using mean absolute error (MAE) between the expected predicted rating and the ground-truth score. Unless otherwise specified, all reported means are macro-averages across benchmarks: we first compute the mean over samples within each benchmark and then take an equally weighted average across all benchmarks. To assess probability calibration on discrete decisions, we additionally report Expected Calibration Error (ECE). Full per-benchmark calibration breakdowns are provided in \cref{app:nongame_ece,app:game_offline_acc_ece}. For online gameplay, we report per-game normalized scores, the macro-average score, and average ranks across models. Online multi-seed evaluation protocols and per-game episode budgets
are detailed in \cref{app:game_eval_protocol,tab:game_eval_episodes}.

\paragraph{Training Setting}
We share training hyperparameters across game and non-game benchmarks. Unless otherwise stated, SDD uses a bottleneck width of $B=2$ and an auxiliary CoT loss weight of $\lambda=1$. Detailed training configurations and hyperparameters are provided in \cref{app:training_setting}.
We average offline results over five training seeds for non-game benchmarks and three for games.

\begin{table}[htbp]
  \centering
  \begingroup
  \scriptsize
  \setlength{\tabcolsep}{1.5pt}
  \renewcommand{\arraystretch}{1.15}
  \newcommand{\archbest}[1]{\hlcellsm[finaiblue!15]{#1}}
  \newcommand{\trainbest}[1]{\hlcellsm[finaigold!15]{#1}}
  \newcommand{\hdr}[1]{\textbf{\begin{tabular}[c]{@{}c@{}}#1\end{tabular}}}

  \caption{Architecture and training-method comparisons on non-game benchmarks. Per-dataset results are mean $\pm$ SD (in \% for Choice/Noul and MAE for Score); Average rows report macro-average accuracy ($\uparrow$), with macro-average ECE ($\downarrow$, in \%) in brackets.}
  \label{tab:nongame_all}
  \label{tab:readout}
  \label{tab:train}

  \begin{tabularx}{\textwidth}{@{}lc *{3}{>{\centering\arraybackslash}X} @{\hspace{7pt}} *{4}{>{\centering\arraybackslash}X}@{}}
  \toprule
  & & \multicolumn{3}{c}{\textcolor{finaiblue}{\textbf{Architecture Comparison}}}
      & \multicolumn{4}{c}{\textcolor{finaigold!55!black}{\textbf{Training-Method Comparison}}} \\
  & & \multicolumn{3}{c}{SFT for all architectures}
      & \multicolumn{4}{c}{PostOpt for all training methods} \\
  \cmidrule(lr){3-5}\cmidrule(lr){6-9}
  \textbf{Dataset} & \textbf{Split}
    & \hdr{Logits\\Readout} & \textbf{Kev} & \hdr{PostOpt\\(Ours)}
    & \textbf{SFT} & \textbf{Curriculum} & \textbf{LUPI} & \hdr{SDD\\(Ours)} \\
  \midrule

  \rowcolor{black!10}
  \multicolumn{9}{l}{\textbf{Choice / ID} \quad (Accuracy $\uparrow$)} \\
  ANLI & \multirow{13}{*}{ID} & \meanstd{80.10}{1.26} & \archbest{\meanstd{\mathbf{80.45}}{0.48}} & \meanstd{80.20}{0.73} & \meanstd{80.20}{0.73} & \meanstd{79.15}{1.28} & \meanstd{78.97}{0.60} & \trainbest{\meanstd{\mathbf{80.85}}{1.17}} \\
  CLINC150 & & \meanstd{75.85}{1.96} & \meanstd{86.88}{1.08} & \archbest{\meanstd{\mathbf{87.35}}{0.63}} & \meanstd{87.35}{0.63} & \meanstd{88.33}{0.96} & \meanstd{87.78}{0.98} & \trainbest{\meanstd{\mathbf{88.45}}{0.86}} \\
  CLUTRR & & \meanstd{62.62}{1.50} & \meanstd{66.70}{1.35} & \archbest{\meanstd{\mathbf{68.53}}{1.81}} & \meanstd{68.53}{1.81} & \meanstd{69.65}{1.36} & \meanstd{68.58}{1.49} & \trainbest{\meanstd{\mathbf{70.25}}{2.55}} \\
  ContractNLI & & \archbest{\meanstd{\mathbf{85.68}}{0.83}} & \meanstd{85.66}{0.52} & \meanstd{85.47}{0.80} & \meanstd{85.47}{0.80} & \meanstd{84.16}{0.63} & \meanstd{85.97}{1.00} & \trainbest{\meanstd{\mathbf{86.00}}{0.43}} \\
  ESCI & & \archbest{\meanstd{\mathbf{55.85}}{0.95}} & \meanstd{54.57}{0.85} & \meanstd{53.90}{1.20} & \meanstd{53.90}{1.20} & \meanstd{53.67}{2.14} & \meanstd{54.20}{1.03} & \trainbest{\meanstd{\mathbf{56.12}}{0.79}} \\
  GSM8K & & \meanstd{60.35}{0.48} & \meanstd{58.70}{15.72} & \archbest{\meanstd{\mathbf{63.60}}{1.69}} & \meanstd{63.60}{1.69} & \meanstd{65.88}{1.85} & \meanstd{64.05}{3.41} & \trainbest{\meanstd{\mathbf{66.72}}{1.81}} \\
  HellaSwag & & \meanstd{90.47}{1.00} & \meanstd{89.75}{0.81} & \archbest{\meanstd{\mathbf{91.03}}{0.57}} & \meanstd{91.03}{0.57} & \meanstd{89.83}{0.86} & \meanstd{90.85}{0.60} & \trainbest{\meanstd{\mathbf{91.07}}{0.19}} \\
  LogiQA & & \archbest{\meanstd{\mathbf{63.62}}{1.97}} & \meanstd{63.40}{0.27} & \meanstd{63.38}{1.30} & \meanstd{63.38}{1.30} & \meanstd{64.42}{0.95} & \trainbest{\meanstd{\mathbf{64.45}}{0.86}} & \meanstd{64.18}{1.12} \\
  MNLI & & \meanstd{85.66}{1.15} & \meanstd{85.34}{0.57} & \archbest{\meanstd{\mathbf{86.45}}{0.72}} & \meanstd{86.45}{0.72} & \meanstd{86.18}{1.13} & \trainbest{\meanstd{\mathbf{87.58}}{0.53}} & \meanstd{86.61}{0.91} \\
  ProofWriter & & \meanstd{72.44}{3.82} & \meanstd{75.40}{1.10} & \archbest{\meanstd{\mathbf{75.56}}{1.11}} & \meanstd{75.56}{1.11} & \meanstd{73.08}{2.54} & \meanstd{75.20}{2.89} & \trainbest{\meanstd{\mathbf{78.04}}{2.10}} \\
  QASC & & \meanstd{70.28}{1.14} & \meanstd{71.20}{0.86} & \archbest{\meanstd{\mathbf{71.83}}{1.39}} & \meanstd{71.83}{1.39} & \meanstd{71.58}{0.70} & \meanstd{71.92}{1.52} & \trainbest{\meanstd{\mathbf{73.62}}{0.97}} \\
  Reasoning-Horn & & \meanstd{55.43}{1.69} & \archbest{\meanstd{\mathbf{58.65}}{2.62}} & \meanstd{56.28}{2.89} & \meanstd{56.28}{2.89} & \meanstd{52.38}{1.11} & \meanstd{57.00}{1.38} & \trainbest{\meanstd{\mathbf{60.80}}{2.37}} \\
  StepGame & & \meanstd{62.38}{2.04} & \meanstd{64.28}{1.20} & \archbest{\meanstd{\mathbf{66.08}}{1.43}} & \trainbest{\meanstd{\mathbf{66.08}}{1.43}} & \meanstd{63.42}{1.32} & \meanstd{64.78}{2.05} & \meanstd{65.40}{1.30} \\
  \rowcolor{black!5}
  \textbf{Choice Avg.} & \textbf{ID} & $70.83$\,{$\scriptstyle[17.80]$} & $72.38$\,{$\scriptstyle[16.76]$} & \archbest{$\mathbf{73.05}$}\,{$\scriptstyle[17.90]$} & $73.05$\,{$\scriptstyle[17.90]$} & $72.44$\,{$\scriptstyle[10.45]$} & $73.18$\,{$\scriptstyle[17.23]$} & \trainbest{$\mathbf{74.47}$}\,{$\scriptstyle[17.08]$} \\
  \addlinespace[4pt]

  \rowcolor{black!10}
  \multicolumn{9}{l}{\textbf{Choice / OOD} \quad (Accuracy $\uparrow$)} \\
  ARC-Challenge & \multirow{5}{*}{OOD} & \meanstd{86.88}{0.79} & \meanstd{85.73}{1.98} & \archbest{\meanstd{\mathbf{88.15}}{0.60}} & \meanstd{88.15}{0.60} & \meanstd{88.55}{0.72} & \trainbest{\meanstd{\mathbf{88.77}}{0.80}} & \meanstd{88.12}{0.61} \\
  BBH & & \meanstd{50.18}{1.00} & \meanstd{48.45}{0.91} & \archbest{\meanstd{\mathbf{51.15}}{1.47}} & \trainbest{\meanstd{\mathbf{51.15}}{1.47}} & \meanstd{50.38}{0.95} & \meanstd{50.73}{1.12} & \meanstd{51.02}{0.76} \\
  MMLU-Pro & & \meanstd{37.55}{0.82} & \meanstd{39.08}{3.38} & \archbest{\meanstd{\mathbf{42.05}}{1.37}} & \meanstd{42.05}{1.37} & \meanstd{42.95}{1.45} & \meanstd{42.23}{1.17} & \trainbest{\meanstd{\mathbf{44.52}}{0.76}} \\
  PIQA & & \meanstd{83.98}{1.25} & \meanstd{81.30}{0.56} & \archbest{\meanstd{\mathbf{85.00}}{1.54}} & \meanstd{85.00}{1.54} & \meanstd{83.62}{0.87} & \meanstd{85.12}{0.35} & \trainbest{\meanstd{\mathbf{86.08}}{0.44}} \\
  WinoGrande & & \meanstd{64.05}{1.48} & \archbest{\meanstd{\mathbf{67.08}}{0.91}} & \meanstd{66.40}{0.85} & \meanstd{66.40}{0.85} & \meanstd{65.42}{1.10} & \meanstd{66.53}{1.60} & \trainbest{\meanstd{\mathbf{68.35}}{0.55}} \\
  \rowcolor{black!5}
  \textbf{Choice Avg.} & \textbf{OOD} & $64.53$\,{$\scriptstyle[25.41]$} & $64.33$\,{$\scriptstyle[24.83]$} & \archbest{$\mathbf{66.55}$}\,{$\scriptstyle[24.18]$} & $66.55$\,{$\scriptstyle[24.18]$} & $66.18$\,{$\scriptstyle[17.79]$} & $66.68$\,{$\scriptstyle[23.32]$} & \trainbest{$\mathbf{67.62}$}\,{$\scriptstyle[21.78]$} \\
  \addlinespace[4pt]

  \rowcolor{black!10}
  \multicolumn{9}{l}{\textbf{Noul / ID} \quad (Accuracy $\uparrow$)} \\
  CLADDER & \multirow{3}{*}{ID} & \meanstd{76.63}{1.71} & \meanstd{78.25}{1.20} & \archbest{\meanstd{\mathbf{78.43}}{2.30}} & \meanstd{78.43}{2.30} & \meanstd{71.42}{0.99} & \meanstd{77.53}{1.70} & \trainbest{\meanstd{\mathbf{81.33}}{0.87}} \\
  PAWS-Wiki & & \meanstd{86.17}{0.71} & \meanstd{86.38}{0.61} & \archbest{\meanstd{\mathbf{86.73}}{0.53}} & \meanstd{86.73}{0.53} & \meanstd{86.65}{0.37} & \meanstd{86.90}{0.45} & \trainbest{\meanstd{\mathbf{87.15}}{0.68}} \\
  ProofWriter & & \meanstd{99.27}{0.60} & \archbest{\meanstd{\mathbf{99.67}}{0.33}} & \meanstd{99.53}{0.38} & \meanstd{99.53}{0.38} & \meanstd{99.60}{0.37} & \meanstd{99.40}{0.60} & \trainbest{\meanstd{\mathbf{99.87}}{0.18}} \\
  \rowcolor{black!5}
  \textbf{Noul Avg.} & \textbf{ID} & $87.36$\,{$\scriptstyle[9.23]$} & $88.10$\,{$\scriptstyle[7.94]$} & \archbest{$\mathbf{88.23}$}\,{$\scriptstyle[8.27]$} & $88.23$\,{$\scriptstyle[8.27]$} & $85.89$\,{$\scriptstyle[4.37]$} & $87.94$\,{$\scriptstyle[7.96]$} & \trainbest{$\mathbf{89.45}$}\,{$\scriptstyle[7.36]$} \\
  \addlinespace[4pt]

  \rowcolor{black!10}
  \multicolumn{9}{l}{\textbf{Noul / OOD} \quad (Accuracy $\uparrow$)} \\
  BoolQ & \multirow{4}{*}{OOD} & \meanstd{85.13}{0.46} & \meanstd{84.13}{0.42} & \archbest{\meanstd{\mathbf{85.60}}{0.53}} & \meanstd{85.60}{0.53} & \meanstd{83.40}{0.72} & \meanstd{84.87}{0.12} & \trainbest{\meanstd{\mathbf{86.53}}{0.64}} \\
  RTE & & \meanstd{87.20}{1.48} & \meanstd{86.28}{1.95} & \archbest{\meanstd{\mathbf{87.48}}{0.73}} & \meanstd{87.48}{0.73} & \meanstd{87.28}{1.46} & \trainbest{\meanstd{\mathbf{88.36}}{0.68}} & \meanstd{87.48}{0.91} \\
  StrategyQA & & \meanstd{61.80}{0.20} & \meanstd{63.80}{0.72} & \archbest{\meanstd{\mathbf{64.07}}{2.14}} & \meanstd{64.07}{2.14} & \meanstd{64.00}{1.22} & \meanstd{63.80}{1.06} & \trainbest{\meanstd{\mathbf{65.67}}{0.64}} \\
  WiC & & \meanstd{60.85}{4.98} & \archbest{\meanstd{\mathbf{63.48}}{5.30}} & \meanstd{63.03}{3.57} & \meanstd{63.03}{3.57} & \trainbest{\meanstd{\mathbf{66.75}}{3.92}} & \meanstd{61.55}{2.86} & \meanstd{65.27}{2.58} \\
  \rowcolor{black!5}
  \textbf{Noul Avg.} & \textbf{OOD} & $73.75$\,{$\scriptstyle[21.57]$} & $74.42$\,{$\scriptstyle[20.07]$} & \archbest{$\mathbf{75.05}$}\,{$\scriptstyle[20.45]$} & $75.05$\,{$\scriptstyle[20.45]$} & $75.36$\,{$\scriptstyle[10.58]$} & $74.65$\,{$\scriptstyle[19.71]$} & \trainbest{$\mathbf{76.24}$}\,{$\scriptstyle[18.81]$} \\
  \addlinespace[4pt]

  \rowcolor{black!10}
  \multicolumn{9}{l}{\textbf{Score} \quad (MAE $\downarrow$)} \\
  HelpSteer2 & ID & \meanstd{0.684}{0.016} & \meanstd{0.686}{0.012} & \archbest{\meanstd{\mathbf{0.673}}{0.018}} & \meanstd{0.673}{0.018} & \meanstd{0.683}{0.025} & \trainbest{\meanstd{\mathbf{0.659}}{0.016}} & \meanstd{0.662}{0.014} \\
  SummEval & OOD & \archbest{\meanstd{\mathbf{0.755}}{0.009}} & \meanstd{0.757}{0.022} & \meanstd{0.763}{0.008} & \meanstd{0.763}{0.008} & \trainbest{\meanstd{\mathbf{0.762}}{0.009}} & \meanstd{0.775}{0.006} & \meanstd{0.779}{0.011} \\
  \bottomrule
  \end{tabularx}

  \par\smallskip
  \begin{minipage}{\textwidth}
    \scriptsize
    Highlights follow mean accuracy or MAE and do not denote statistical significance.
    In Average rows, only accuracy is highlighted.
  \end{minipage}
  \endgroup
\end{table}

\begin{table}[htbp]
  \centering
  \begingroup
  \scriptsize
  \setlength{\tabcolsep}{1.5pt}
  \renewcommand{\arraystretch}{1.15}
  \newcommand{\archbest}[1]{\hlcellsm[finaiblue!15]{#1}}
  \newcommand{\trainbest}[1]{\hlcellsm[finaigold!15]{#1}}
  \newcommand{\hdr}[1]{\textbf{\begin{tabular}[c]{@{}c@{}}#1\end{tabular}}}
  \caption{Architecture and training-method comparisons on the nine Orak games. Scores are normalized to a 0--100 scale ($\uparrow$) and reported as mean $\pm$ SD over evaluation episodes using an ensemble of three independently trained models (see \cref{app:game_eval_protocol,tab:game_eval_episodes} for details). Average ranks ($\downarrow$) are computed separately within each comparison group.}
  \label{tab:game_all}
  \label{tab:online_architecture_llmlogits_a_best_seed}
  \label{tab:online_training_best_seed}
  \begin{tabularx}{\textwidth}{@{}lc *{3}{>{\centering\arraybackslash}X} @{\hspace{7pt}} *{4}{>{\centering\arraybackslash}X}@{}}
  \toprule
  & & \multicolumn{3}{c}{\textcolor{finaiblue}{\textbf{Architecture Comparison}}}
      & \multicolumn{4}{c}{\textcolor{finaigold!55!black}{\textbf{Training-Method Comparison}}} \\
  & & \multicolumn{3}{c}{SFT for all architectures}
      & \multicolumn{4}{c}{PostOpt for all training methods} \\
  \cmidrule(lr){3-5}\cmidrule(lr){6-9}
  \textbf{Genre} & \textbf{Game}
    & \hdr{Logits\\Readout} & \textbf{Kev} & \hdr{PostOpt\\(Ours)}
    & \textbf{SFT} & \textbf{Curriculum} & \textbf{LUPI} & \hdr{SDD\\(Ours)} \\
  \midrule

  Action & SF3 & \meanstd{25.4}{13.7} & \archbest{\meanstd{\mathbf{30.2}}{8.1}} & \meanstd{27.9}{10.1} & \meanstd{27.9}{10.1} & \meanstd{10.0}{14.0} & \meanstd{29.6}{5.8} & \trainbest{\meanstd{\mathbf{30.0}}{0.0}} \\
   & Mario & \meanstd{35.1}{9.7} & \meanstd{39.0}{13.4} & \archbest{\meanstd{\mathbf{57.8}}{22.6}} & \meanstd{57.8}{22.6} & \meanstd{36.8}{2.7} & \trainbest{\meanstd{\mathbf{65.9}}{19.2}} & \meanstd{56.7}{22.6} \\
  Adventure & AA & \archbest{\meanstd{\mathbf{95.2}}{2.7}} & \meanstd{60.0}{0.0} & \meanstd{88.4}{1.3} & \meanstd{88.4}{1.3} & \meanstd{10.0}{0.1} & \meanstd{88.2}{1.7} & \trainbest{\meanstd{\mathbf{89.9}}{0.0}} \\
  RPG & DD & \meanstd{93.8}{1.0} & \meanstd{93.8}{0.9} & \archbest{\meanstd{\mathbf{93.9}}{1.0}} & \meanstd{93.9}{1.0} & \trainbest{\meanstd{\mathbf{94.6}}{1.1}} & \meanstd{92.8}{4.6} & \meanstd{94.2}{1.5} \\
  Simulation & SV & \archbest{\meanstd{\mathbf{95.4}}{0.0}} & \meanstd{0.0}{0.0} & \meanstd{95.1}{0.0} & \meanstd{95.1}{0.0} & \meanstd{24.5}{0.0} & \meanstd{86.4}{0.0} & \trainbest{\meanstd{\mathbf{100.0}}{0.0}} \\
  Strategy & SC2 & \archbest{\meanstd{\mathbf{50.0}}{43.9}} & \meanstd{35.7}{49.7} & \meanstd{28.6}{46.9} & \meanstd{28.6}{46.9} & \meanstd{10.7}{29.0} & \meanstd{50.0}{51.9} & \trainbest{\meanstd{\mathbf{75.0}}{38.0}} \\
   & STS & \meanstd{24.0}{19.4} & \meanstd{21.6}{15.8} & \archbest{\meanstd{\mathbf{30.4}}{23.7}} & \trainbest{\meanstd{\mathbf{30.4}}{23.7}} & \meanstd{20.1}{13.8} & \meanstd{29.7}{21.5} & \meanstd{29.9}{21.8} \\
  Puzzle & Baba & \meanstd{40.0}{0.0} & \archbest{\meanstd{\mathbf{100.0}}{0.0}} & \archbest{\meanstd{\mathbf{100.0}}{0.0}} & \trainbest{\meanstd{\mathbf{100.0}}{0.0}} & \meanstd{20.0}{0.0} & \trainbest{\meanstd{\mathbf{100.0}}{0.0}} & \trainbest{\meanstd{\mathbf{100.0}}{0.0}} \\
   & 2048 & \meanstd{13.3}{6.7} & \meanstd{14.6}{8.0} & \archbest{\meanstd{\mathbf{14.9}}{8.2}} & \meanstd{14.9}{8.2} & \meanstd{12.3}{6.3} & \meanstd{13.8}{6.4} & \trainbest{\meanstd{\mathbf{17.0}}{9.3}} \\
  \midrule
  \multicolumn{2}{@{}l}{\textbf{Average $\uparrow$}} & 52.5 & 43.9 & \archbest{$\mathbf{59.7}$} & 59.7 & 26.6 & 61.8 & \trainbest{$\mathbf{65.8}$} \\
  \multicolumn{2}{@{}l}{\textbf{Average Rank $\downarrow$}} & 2.1 & 2.3 & \archbest{$\mathbf{1.6}$} & 2.2 & 3.7 & 2.6 & \trainbest{$\mathbf{1.6}$} \\
  \bottomrule
  \end{tabularx}
  \endgroup
\end{table}


\subsection{Results for \texorpdfstring{\hyperref[rq:1]{RQ1}}{RQ1}: Architecture Comparison}
\label{sec:exp-arch}

To analyze the role of architectural design in LLM2Jev, we first conduct detailed per-dataset comparisons of the proposed PostOpt architecture against Logits Readout and Kev on both game and non-game benchmarks. We then analyze the sensitivity of these architectures to changes in the number and order of options.

The architecture group in \cref{tab:nongame_all,tab:game_all} shows the detailed per-dataset comparison results. On the non-game benchmarks, our PostOpt achieves the best average performance on both the ID and OOD splits of the Choice and Noul tasks. On Score tasks, however, it does not show an advantage in MAE. This is possibly because our current method does not explicitly calibrate the predicted probability distributions. For the Orak games, our PostOpt architecture likewise achieves the highest average game score and the best average rank. 

\begin{figure}[htbp]
    \centering
    \includegraphics[width=0.92\textwidth]{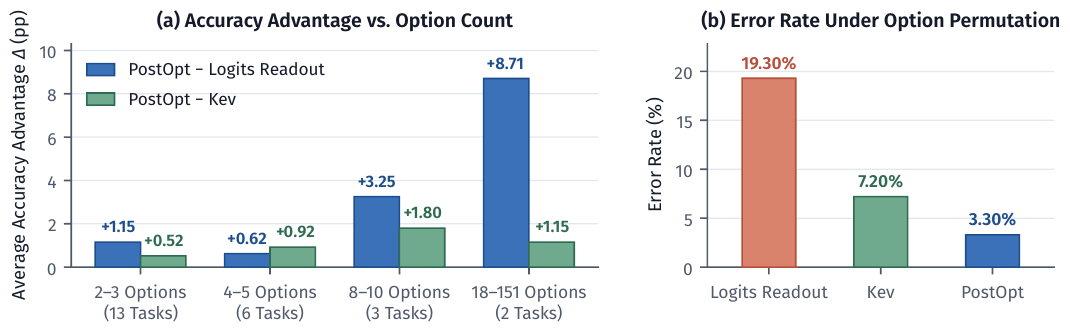}
    \caption{Robustness of PostOpt to option count and option-order permutation compared with Logits Readout and Kev. \textbf{(a)} Average accuracy advantage of PostOpt over Logits Readout and Kev across the non-game  benchmarks grouped by option count. \textbf{(b)} Prediction error rate under a shared random non-identity option permutation on 1,000 random test instances selected from those originally answered correctly by all three models.}
    \label{fig:arch_option_scaling_perm}
\end{figure}

\Cref{fig:arch_option_scaling_perm} shows the comparison on robustness to option count and option-order permutation. As shown in \cref{fig:arch_option_scaling_perm}(a), PostOpt's performance advantage over Logits Readout grows markedly as the number of options increases. This is because Logits Readout suffers from multi-token label composition (\texttt{AA}, \texttt{AB}, $\dots$) once the number of options exceeds $26$, which compounds estimation error. Yet, PostOpt and Kev do not suffer from this problem. \Cref{fig:arch_option_scaling_perm}(b) shows the robustness to option permutation of the three architectures. PostOpt exhibits the lowest rate of correct-to-incorrect prediction flips under option shuffling. This is because both Logits Readout and Kev encode the option sequence using causal attention, allowing later options to attend to more preceding information and thus creating an asymmetry in the information available to different options. In contrast, PostOpt addresses this asymmetry by replaying each option independently after a shared prefix. For additional analyses of the model architecture refer to \cref{app:model-architecture}.

\begin{takeaway}[Key Takeaway]
It is suggested that each option is scored after reading the whole context when turning a causal LLM into a single-pass decision model. PostOpt lets all options interact naturally in a shared prefix and then replays each option independently from the same position, resulting in scalability with option count and robustness to option order.
\end{takeaway}

\subsection{Results for \texorpdfstring{\hyperref[rq:2]{RQ2}}{RQ2}: Value of Reasoning Traces}
\label{subsubsec:rq2}

\begin{figure}[htbp]
  \centering
  \includegraphics[width=\textwidth]{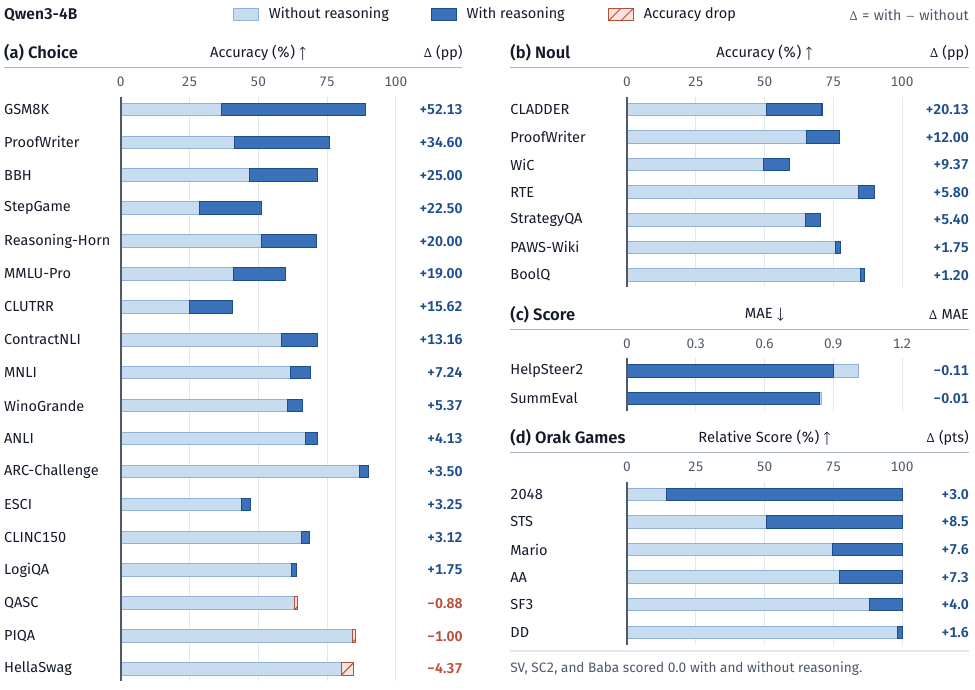}
  \caption{Effect of explicit reasoning across non-game benchmarks and Orak games.
  \textbf{(a)} Choice tasks.
  \textbf{(b)}~Noul tasks.
  \textbf{(c)} Score tasks.
  \textbf{(d)} Orak games (normalized to \emph{with-reasoning} as $100\%$).}
  \label{fig:reasoning_thinking_gain}
\end{figure}

To investigate the impact of explicit reasoning on \emph{System-1} decision-making tasks, we compare Qwen3-4B's performance with explicit reasoning enabled versus disabled on both game and non-game benchmarks. \Cref{fig:reasoning_thinking_gain}(a)--(c) show the performance differences on the non-game benchmarks, while panel (d) shows the differences in game scores. The results demonstrate that explicit reasoning improves decision-making performance in most cases. The gains are particularly pronounced for mathematical problems, logical reasoning tasks, and game scenarios involving complex chains of reasoning. Such tasks inherently demand multiple steps of reasoning. For tasks where direct question answering or discrimination (e.g., PIQA, BoolQ, and the game DD) is sufficient, the gains from explicit reasoning are limited. Overall, these results demonstrate the potential benefit of distilling the reasoning ability of LLMs for the purpose of LLM2Jev.

\begin{takeaway}[Key Takeaway]
Explicit reasoning via autoregressive token prediction boosts the performance of LLMs on most \emph{System-1} decision-making tasks, especially when multiple steps of reasoning are necessary for the task. This highlights the potential competence of reasoning distillation methods for the problem of LLM2Jev.
\end{takeaway}

\subsection{Results for \texorpdfstring{\hyperref[rq:3]{RQ3}}{RQ3}: Comparison with Distillation Baselines}
\label{sec:exp-sdd}

We compare the proposed SDD with SFT, Curriculum, and LUPI using the same PostOpt backbone in the training-method comparison groups in \cref{tab:nongame_all} and \cref{tab:game_all}. As shown in \cref{tab:nongame_all}, SDD achieves the best average performance in both the ID and OOD settings for Choice and Noul tasks on non-game benchmarks, whereas neither LUPI nor Curriculum shows a clear advantage over SFT.
In online gameplay, SDD also ranks first on six of the nine Orak games and achieves both the highest mean score and the best average rank (\cref{tab:game_all}). The reason why SDD outperforms LUPI and Curriculum might be that both LUPI and Curriculum incorporate CoT into the input during training, whereas SDD constructs auxiliary supervision tasks on these CoT data. Having a CoT reasoning trace in the input may cause an answer leakage problem from the hints, if the CoT data is not properly prepared. In other words, models trained by LUPI or Curriculum might tend to exploit shortcuts in the CoT reasoning traces, which are not available when the Jev student makes decisions at test time. In contrast, SDD avoids this issue by design. Moreover, by enforcing the auxiliary CoT prediction task, the learned representation for decision-making in SDD might carry more generalizable information. 

\begin{takeaway}[Key Takeaway]
SDD consistently outperforms SFT on both non-game and game benchmarks. Meanwhile, by introducing an auxiliary CoT prediction task with an information bottleneck, SDD demonstrates superior performance to other CoT distillation baselines such as LUPI and Curriculum.
\end{takeaway}

\subsection{Results for \texorpdfstring{\hyperref[rq:4]{RQ4}}{RQ4}: Mechanisms and Effective Regimes}
\label{sec:exp-mechanism}

\begin{figure}[t]
    \centering
     \includegraphics[width=0.96\linewidth]{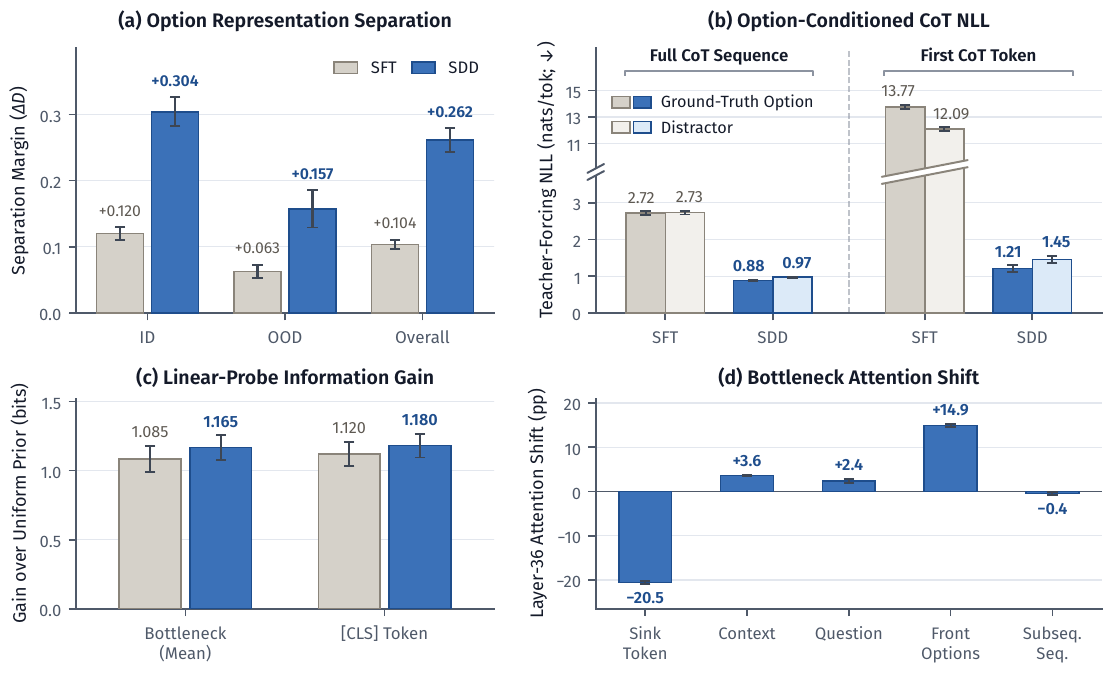}
    \caption{Mechanistic comparison between \textbf{SFT} and \textbf{SDD} on 400 stratified non-game test instances (200 ID and 200 OOD). \textbf{(a)} Cosine separation margin $\Delta D = D_{\mathrm{CW}} - D_{\mathrm{WW}}$ (distance from the ground-truth option to distractors minus distance between distractors) at \texttt{[CLS]}. \textbf{(b)} Option-conditioned teacher-forcing CoT NLL ($\downarrow$) on the branch for the ground-truth option vs.\ the distractor branch. \textbf{(c)} Linear-probe information gain $G_{\mathrm{probe}}$ relative to a uniform option prior (details in \cref{app:probe_protocol}).
    \textbf{(d)} Layer-36 bottleneck attention shift ($\mathrm{SDD} - \mathrm{SFT}$) across input regions (where \emph{Sink Token} denotes the first token of the input sequence).}
    \label{fig:sdd_mechanism_nongame}
\end{figure}

To better understand the mechanisms underlying SDD's performance gains over SFT, we design additional diagnostic experiments. On the non-game benchmarks, we examine the differences between SDD and SFT in terms of option representation separability, CoT text prediction perplexity, gains in linear-probe decision information, and attention distributions. \Cref{fig:sdd_mechanism_nongame}(a) shows that SDD training increases the separation between the representations of option readout tokens in the branches for the ground-truth option and the distractors. By introducing an information bottleneck during training, the model is required to encode information needed for CoT prediction into the bottleneck, which is also used for decision-making. This is reflected in the substantially lower negative log-likelihood (NLL) of CoT text predicted from the option-specific \texttt{[CLS]} token (\cref{fig:sdd_mechanism_nongame}(b)), together with increased linearly separable decision information in both \texttt{[CLS]} and the bottleneck tokens (\cref{fig:sdd_mechanism_nongame}(c)). These results indicate that SDD can directly improve the representations of these tokens. Furthermore, the attention analysis shows that SDD training reduces attention to the initial sink token and shifts more attention toward relevant information in the question and options (\cref{fig:sdd_mechanism_nongame}(d)). The case studies in \cref{app:appendix_sdd_attention_cases} and \cref{app:appendix_sdd_attention_cases_game} illustrate how this shift can extend to specific words and state variables that distinguish competing options.

\begin{figure}[t]
    \centering
    \includegraphics[width=0.96\linewidth]{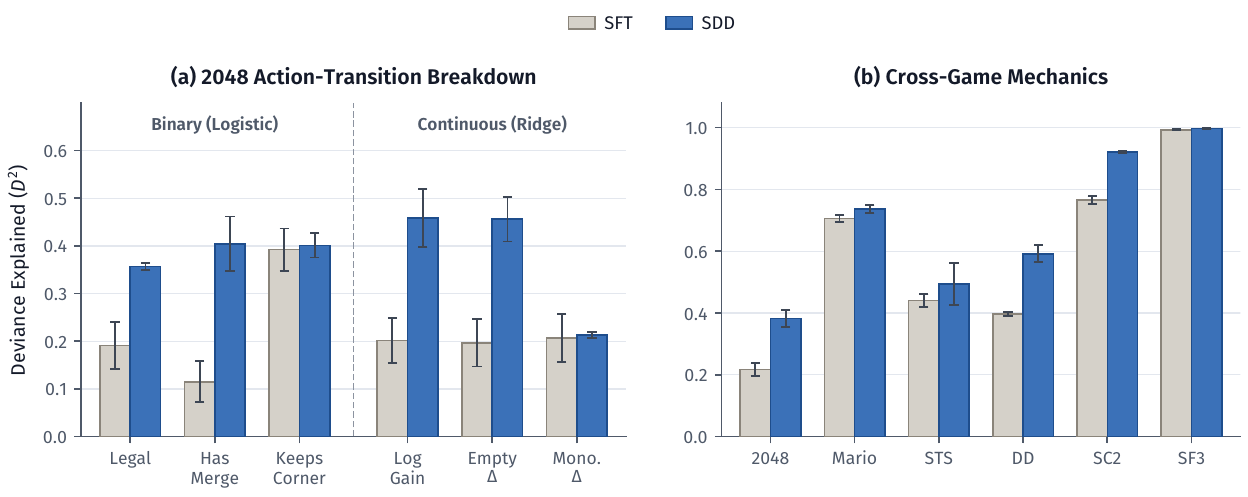}
    \caption{Layer-36 linear readability (deviance explained $D^2$, 5-fold nested cross-validation) at the \texttt{[CLS]} decision token on held-out game states. \textbf{(a)} Six deterministic \emph{2048} action-transition attributes, evaluated with logistic probes on binary targets and ridge probes on continuous targets. \textbf{(b)} Equal-weight macro-averaged $D^2$ on game mechanics across six games (details in \cref{app:probe_protocol}).}
    \label{fig:sdd_physics_game}
\end{figure}

Beyond these general diagnostics, we next turn to the game benchmark to examine whether SDD better encodes decision-relevant attributes in the \texttt{[CLS]} token than SFT. As a concrete example, \cref{fig:sdd_physics_game}(a) evaluates linear probes on the option-specific \texttt{[CLS]} representations in \emph{2048} to predict deterministic move outcomes, such as legality, tile merges, score gain, and empty-cell changes. Compared with SFT, SDD substantially improves linear readability across most of these transition attributes, showing that auxiliary CoT supervision enriches the decision token with outcome-relevant signals. This suggests that training with CoT prediction as an auxiliary task improves the model's understanding of game mechanics. \Cref{fig:sdd_physics_game}(b) shows similar improvements in the model's understanding of game dynamics across additional games.


\begin{figure}[t]
  \centering
  \includegraphics[width=0.96\linewidth]{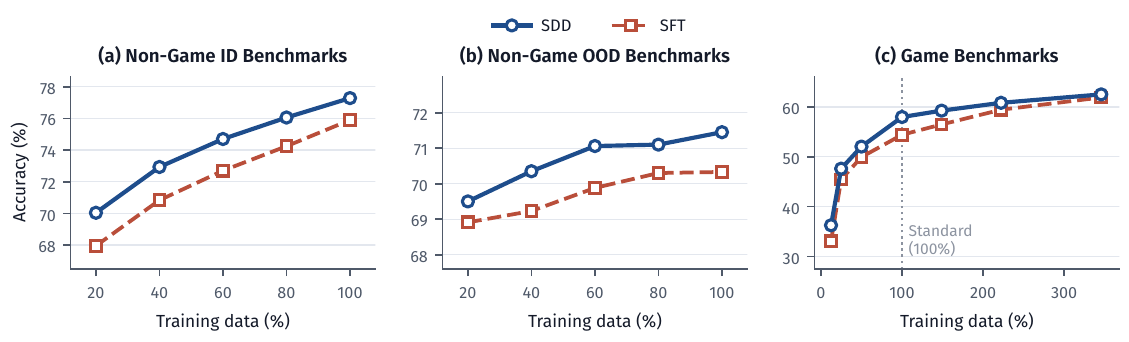}
  \caption{Performance of SDD and SFT across training-data scales.
  \textbf{(a)} Non-game ID accuracy.
  \textbf{(b)} Non-game OOD accuracy.
  \textbf{(c)} Game accuracy.}
  \label{fig:sdd_data_scaling}
\end{figure}

We further examine the effectiveness of SDD under different sizes of training data. \Cref{fig:sdd_data_scaling}(a) and (b) show that SDD consistently outperforms SFT across different training data sizes on the non-game benchmarks. In the ID setting, SDD matches SFT's test accuracy using approximately 80\% as much training data, while in the OOD setting, it achieves comparable accuracy with only 40\% as much training data. Similar findings hold in the game setting (\cref{fig:sdd_data_scaling}(c)), although SFT gradually catches up with SDD as the amount of training data increases. Beyond data scale, SDD also maintains consistent gains across backbone scales from 1.7B to 8B (\cref{app:model_size_scaling}).

\begin{figure}[t]
  \centering
  \includegraphics[width=0.94\linewidth]{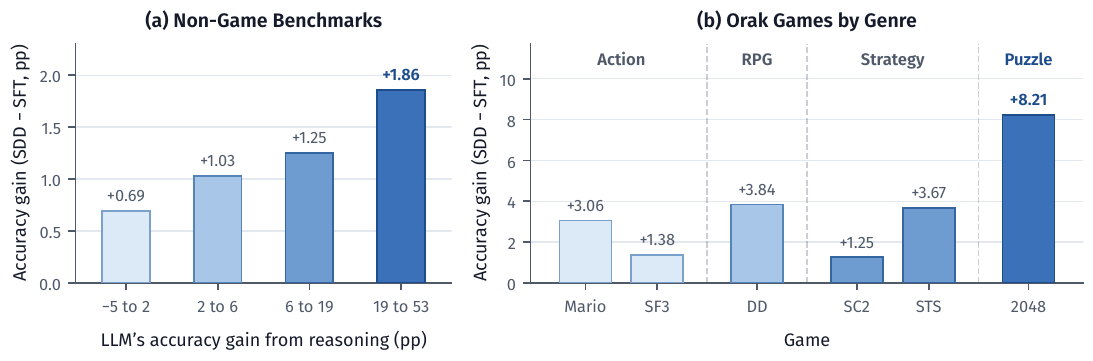}
  \caption{SDD's accuracy gain over SFT.
  \textbf{(a)} Non-game benchmarks grouped by the LLM's accuracy gain from explicit reasoning (\cref{fig:reasoning_thinking_gain}).
  \textbf{(b)} Gains in offline action accuracy by game and genre (\cref{tab:game_offline_acc_ece}).}
  \label{fig:sdd_reasoning_regime}
\end{figure}

\Cref{fig:sdd_reasoning_regime} examines the effectiveness of SDD for different tasks that require different steps of reasoning. 
For non-game benchmarks, we use the performance gain of reasoning in \cref{fig:reasoning_thinking_gain} as an indicator of the degree to which a task benefits from explicit reasoning. As shown in \cref{fig:sdd_reasoning_regime}(a), we can see the advantage of SDD over SFT increases with the degree of reasoning required in the benchmark. A similar pattern emerges in the game setting (\cref{fig:sdd_reasoning_regime}(b)), where SDD achieves its largest offline gain on \emph{2048}, the puzzle game that demands multi-step lookahead.

\begin{takeaway}[Key Takeaway]
By introducing an auxiliary CoT prediction task and an information bottleneck, SDD effectively improves representation learning for decision-making compared with SFT. The superiority of SDD over SFT persists across different training data scales, with more pronounced advantages on tasks that require more steps of reasoning.
\end{takeaway}

\subsection{Results for \texorpdfstring{\hyperref[rq:5]{RQ5}}{RQ5}: Ablations and Hyperparameter Robustness}
\label{sec:exp-ablation}
To examine the contribution of each component in SDD and its sensitivity to key design choices, we first ablate the auxiliary CoT supervision and the information bottleneck on both non-game and game benchmarks. We then evaluate the effect of bottleneck width and CoT generation quality on games.

\begin{table}[htbp]
  \centering
  \begingroup
  \scriptsize
  \setlength{\tabcolsep}{6pt}
  \renewcommand{\arraystretch}{1.18}
  \newcommand{\bestcell}[1]{\hlcell{#1}}
  \newcommand{\cmark}{\ding{51}}
  \newcommand{\xmark}{\textcolor{finaimuted}{\ding{55}}}
  \caption{Ablation of auxiliary CoT supervision and the reasoning bottleneck across non-game (Choice and Noul) and game benchmarks, reporting Macro Accuracy.}
  \label{tab:game_ablation_main}
  \begin{tabular*}{\textwidth}{@{\extracolsep{\fill}}l cc ccc c@{}}
  \toprule
  \multirow{2}{*}[-2pt]{\textbf{Method}}
    & \multirow{2}{*}[-2pt]{\textbf{CoT}}
    & \multirow{2}{*}[-2pt]{\textbf{BN}}
    & \multicolumn{3}{c}{\textbf{Non-Game Benchmarks}}
    & \textbf{Games} \\
  \cmidrule(lr){4-6}\cmidrule(l){7-7}
    & &
    & \textbf{Overall} & \textbf{ID} & \textbf{OOD}
    & \textbf{Overall} \\
  \midrule
  SFT
    & \xmark & \xmark
    & \meanstd{73.89}{0.36}
    & \meanstd{75.89}{0.40}
    & \meanstd{70.33}{0.33}
    & \meanstd{54.43}{1.06} \\
  SDD (no BN)
    & \cmark & \xmark
    & \meanstd{74.00}{0.30}
    & \meanstd{76.08}{0.52}
    & \meanstd{70.30}{0.53}
    & \meanstd{56.61}{0.60} \\
  \textbf{SDD}
    & \cmark & \cmark
    & \bestcell{\meanstd{\mathbf{75.18}}{0.10}}
    & \bestcell{\meanstd{\mathbf{77.28}}{0.35}}
    & \bestcell{\meanstd{\mathbf{71.45}}{0.23}}
    & \bestcell{\meanstd{\mathbf{58.00}}{0.94}} \\
  \bottomrule
  \end{tabular*}
  \endgroup
\end{table}

\begin{figure}[htbp]
    \centering
    \includegraphics[width=0.94\linewidth]{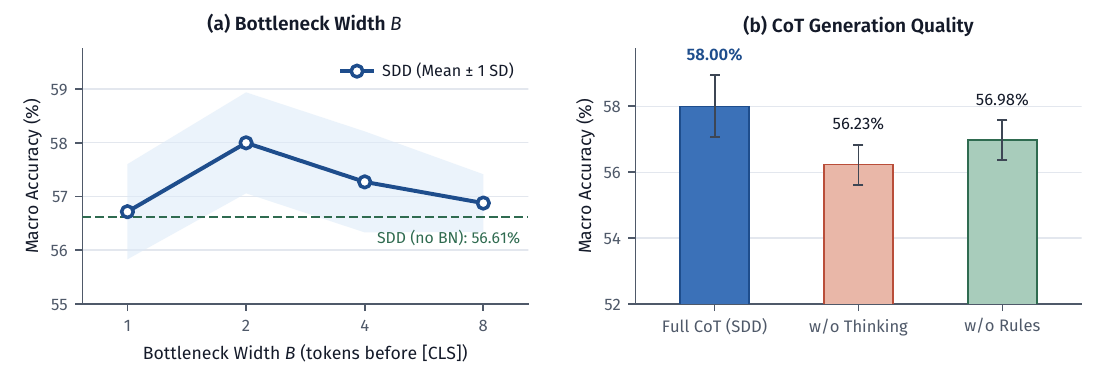}
    \caption{Bottleneck-width and CoT-quality ablations on the game validation set (mean $\pm$ SD). \textbf{(a)} SDD accuracy by bottleneck width $B$. \textbf{(b)} SDD accuracy with the default rationale generation (Full~CoT) and with teacher thinking or explicit game rules removed.}
    \label{fig:sdd_ablation_bottleneck_game}
\end{figure}

The results in \Cref{tab:game_ablation_main} show that both auxiliary CoT supervision and the information bottleneck are important for SDD's performance. On the non-game benchmarks, CoT supervision alone brings little improvement over SFT, and clear gains on both the ID and OOD splits appear only when it is combined with the information bottleneck. In contrast, on the game benchmark, CoT supervision alone already improves macro accuracy over SFT, and adding the bottleneck further boosts performance.

\Cref{fig:sdd_ablation_bottleneck_game}(a) shows the effect of varying the bottleneck width $B \in \{1, 2, 4, 8\}$. Accuracy peaks at $B=2$, reflecting a balance between representational capacity and compression, while remaining above both SFT and SDD (no BN) across all tested widths.
\Cref{fig:sdd_ablation_bottleneck_game}(b) shows that rationale quality also matters.
Specifically, removing teacher thinking produces vague, repetitive rationales that are easier to fit, lowering CoT loss but degrading accuracy. Conversely, removing explicit game rules preserves rationale diversity but introduces mechanics errors (\cref{app:cot_gen_quality}).
Additional ablations in the appendix further support our design choices. Combining both bottleneck masks (CoT-BN and CE-BN) yields higher accuracy than using either mask alone (\cref{app:write_read_synergy}), while SDD consistently outperforms SFT across the tested range of $\lambda$, peaking at $\lambda = 1$ (\cref{fig:sdd_cot_w,app:cot_loss_weight}). In game environments, supervising all selected actions also proves more effective than supervising only the ground-truth action (\cref{app:cot_supervision_scope}).

\begin{takeaway}[Key Takeaway]
Both auxiliary CoT supervision and the information bottleneck are essential for SDD, and their effectiveness depends on accurate, informative rationales. Moreover, SDD remains robust across a range of choices of key hyperparameters such as the bottleneck width and the auxiliary loss weight.
\end{takeaway}

\subsection{Results for \texorpdfstring{\hyperref[rq:6]{RQ6}}{RQ6}: Gameplay Performance, Latency, and Cost}
\label{sec:exp-orak}
In this section, we compare our Qwen3-4B-Jev model trained with SDD against much larger zero-shot frontier LLMs and the zero-shot official Jev model (Jev 1.14). We evaluate our model, trained on the expanded game training set ($346\%$ of the standard set), across all nine Orak games. We compare its local serving efficiency and cost against GPT-6.2 Sol\footnote{The price of our model is calculated by occupied GPU time following \citet{narayanan2023cheaply} and the price of GPT-6.2 Sol is calculated by its uncached API rates.}.

\begin{table}[htbp]
  \centering
  \begingroup
  \scriptsize
  \setlength{\tabcolsep}{1.2pt}
  \renewcommand{\arraystretch}{1.15}
  \newcommand{\topone}[1]{\hlcellsm{#1}}
  \newcommand{\na}{\textcolor{finaimuted}{---}}
  \caption{Orak gameplay performance across all nine games on a normalized 0--100 scale ($\uparrow$), reported as mean $\pm$ SD over evaluation episodes. \emph{Human (Novice)} is from Orak \citep{park2026orak}; latest frontier LLMs and official Jev are evaluated under the protocol in \cref{app:frontier_eval_protocol}, and Ours reports single-model (non-ensembled) performance pooled across three SDD-fine-tuned Qwen3-4B-Jev checkpoints (\cref{app:game_eval_protocol}). \textbf{Avg.} is the nine-game macro average, and \textbf{Avg.\ Rank} ($\downarrow$) is computed across all 18 models in \cref{tab:orak_performance_full}.}
  \label{tab:orak_performance}
  \begin{tabular*}{\textwidth}{@{\extracolsep{\fill}}lccccccccc@{\hspace{6pt}}cc@{}}
  \toprule
  \multirow{2}{*}{\textbf{Model}}
    & \multicolumn{2}{c}{\textbf{Action}}
    & \textbf{Adv.}
    & \textbf{RPG}
    & \textbf{Sim.}
    & \multicolumn{2}{c}{\textbf{Strategy}}
    & \multicolumn{2}{c}{\textbf{Puzzle}}
    & \multicolumn{2}{c}{\textbf{Overall}} \\
  \cmidrule(lr){2-3}\cmidrule(lr){4-4}\cmidrule(lr){5-5}\cmidrule(lr){6-6}\cmidrule(lr){7-8}\cmidrule(lr){9-10}\cmidrule(lr){11-12}
    & \textbf{SF3} & \textbf{Mario} & \textbf{AA} & \textbf{DD} & \textbf{SV}
    & \textbf{SC2} & \textbf{STS} & \textbf{Baba} & \textbf{2048}
    & \textbf{Avg.} & \textbf{Avg.\ Rank} \\
  \midrule
  \emph{Human (Novice)}
    & \meanstd{20.0}{20.0} & \meanstd{100.0}{0.0} & \meanstd{87.8}{2.6} & \meanstd{90.3}{2.0} & \meanstd{69.8}{19.9}
    & \meanstd{33.3}{57.7} & \meanstd{52.9}{23.2} & \meanstd{100.0}{0.0} & \meanstd{22.7}{10.4}
    & 64.1 & \na \\
  \midrule
  GPT-6.2 Sol
    & \meanstd{28.0}{11.0} & \meanstd{47.1}{22.6} & \meanstd{92.8}{4.5} & \meanstd{93.6}{1.0} & \meanstd{75.9}{0.0}
    & \meanstd{40.0}{54.8} & \topone{\meanstd{\mathbf{81.3}}{20.6}} & \topone{\meanstd{\mathbf{100.0}}{0.0}} & \topone{\meanstd{\mathbf{61.3}}{26.2}}
    & 68.9 & 3.6 \\
  Gemini 4 Argon
    & \topone{\meanstd{\mathbf{36.0}}{5.5}} & \meanstd{55.4}{18.5} & \meanstd{88.7}{0.0} & \topone{\meanstd{\mathbf{94.8}}{1.1}} & \meanstd{83.0}{0.0}
    & \meanstd{25.0}{50.0} & \meanstd{59.1}{33.4} & \topone{\meanstd{\mathbf{100.0}}{0.0}} & \meanstd{25.8}{16.3}
    & 63.1 & 3.1 \\
  Claude Opus 4.6
    & \meanstd{26.0}{15.2} & \meanstd{21.4}{0.0} & \meanstd{36.8}{16.4} & \meanstd{94.5}{1.4} & \meanstd{41.7}{32.0}
    & \meanstd{80.0}{44.7} & \meanstd{20.1}{16.3} & \meanstd{0.0}{0.0} & \meanstd{1.4}{1.2}
    & 35.8 & 9.5 \\
  Jev 1.14
    & \meanstd{6.0}{5.5} & \meanstd{19.7}{1.2} & \meanstd{10.0}{0.0} & \meanstd{92.9}{1.4} & \meanstd{14.6}{20.1}
    & \meanstd{0.0}{0.0} & \meanstd{31.9}{15.0} & \meanstd{0.0}{0.0} & \meanstd{4.6}{2.5}
    & 20.0 & 12.9 \\
  \midrule
  \textbf{Ours}
    & \meanstd{30.0}{0.0} & \topone{\meanstd{\mathbf{56.2}}{29.6}} & \topone{\meanstd{\mathbf{94.1}}{5.1}} & \meanstd{93.6}{2.5} & \topone{\meanstd{\mathbf{94.9}}{6.1}}
    & \topone{\meanstd{\mathbf{100.0}}{0.0}} & \meanstd{52.6}{29.2} & \topone{\meanstd{\mathbf{100.0}}{0.0}} & \meanstd{19.7}{11.3}
    & \topone{\textbf{71.2}} & \topone{\textbf{2.4}} \\
  \bottomrule
  \end{tabular*}
  \endgroup
\end{table}

\begin{table}[htbp]
  \centering
  \begingroup
  \scriptsize
  \setlength{\tabcolsep}{4pt}
  \renewcommand{\arraystretch}{1.15}
  \newcommand{\bestcell}[1]{\hlcell{#1}}
  \newcommand{\na}{\textcolor{finaimuted}{---}}
  \caption{Nine-game macro-average per-decision tokens ($\downarrow$), client-side end-to-end latency ($\downarrow$), and inference cost per 1{,}000 decisions ($\downarrow$) on matched real gameplay requests at single concurrency after warmup (single 4B model for Ours on $1\times\mathrm{H20}$). Per-game breakdowns and pricing details appear in \cref{tab:orak_efficiency_detail} (\cref{app:orak_efficiency}).}
  \label{tab:orak_efficiency}
  \begin{tabular*}{\textwidth}{@{\extracolsep{\fill}}l rrr rr r@{}}
  \toprule
  \multirow{2}{*}{\textbf{Model}}
    & \multicolumn{3}{c}{\textbf{Tokens / Decision}}
    & \multicolumn{2}{c}{\textbf{E2E Latency (ms)}}
    & \multirow{2}{*}{\textbf{Cost (\$/1k)}} \\
  \cmidrule(lr){2-4}\cmidrule(lr){5-6}
    & \textbf{In} & \textbf{Out} & \textbf{Total} & \textbf{P50} & \textbf{P95} & \\
  \midrule
  GPT-6.2 Sol & 1{,}137 & 659 & 1{,}795 & 7{,}461 & 8{,}674 & \$8.86 \\
  \textbf{Ours} & 1{,}115 & \bestcell{\textbf{0}} & \bestcell{\textbf{1{,}115}} & \bestcell{\textbf{187.7}} & \bestcell{\textbf{226.3}} & \bestcell{\textbf{\$0.0312}} \\
  \midrule
  \emph{Ours vs.\ GPT-6.2 Sol} & \na & $-100\%$ & $\mathbf{-37.9\%}$ & $\mathbf{39.7\times}$ faster & $\mathbf{38.3\times}$ faster & $\mathbf{284\times}$ cheaper \\
  \bottomrule
  \end{tabular*}
  \endgroup
\end{table}

The results in \cref{tab:orak_performance} (and \cref{tab:orak_performance_full} in the appendix) show that our model achieves a nine-game average score of 71.2 (2.4 average rank), exceeding the Human (Novice) reference and substantially outperforming earlier closed-source LLMs, comparably sized 1B--8B models, and the official Jev 1.14. It also achieves a higher overall score and better average rank than the latest thinking-enabled frontier LLMs, including GPT-6.2 Sol, Gemini 4 Argon, and Claude Opus 4.6. To the best of our knowledge, this is the first LLM2Jev study to train a 4B-parameter model that surpasses frontier closed-source models in gameplay. The results in \cref{tab:orak_efficiency} (and \cref{tab:orak_efficiency_detail} in the appendix) show that the single-pass design of our trained 4B-Jev model eliminates output-token generation and substantially accelerates inference, thereby significantly reducing gameplay latency and cost.

\begin{takeaway}[Key Takeaway] For some \emph{System-1} tasks such as games, SDD is able to fine-tune a much smaller Jev model that outperforms frontier LLMs
while being significantly faster and cheaper. 
\end{takeaway}

\section{Related Work}
\label{sec:related}

\paragraph{Jev and Single-Pass Decision Models} TypeSafe's Jev \citep{typesafe2026jev} showed that a single forward pass over structured inputs can emit typed decisions at a fraction of the cost and latency of autoregressive LLMs. 
Open follow-ups either use pretrained LLMs directly with option-logit readouts \citep{semif2026,apus2026fastbrowseruse,zhuang2026startlux}, adapt them through supervised fine-tuning \citep{nimble2026,li2026llm}, or train compact encoders from scratch \citep{laya2026,openjev2026}. Alternative readout architectures include block-causal pointer heads \citep{kev2026} and permutation-equivariant set attention over multimodal option branches \citep{shen2026lightdecision}. Other efforts focus on improving probability calibration through reinforcement learning \citep{gao2026beyond,shen2026lightdecision,sifa2026can}.
In parallel, \citet{duan2026general} benchmark single-pass decision models and explore LUPI-style soft-label distillation from a CoT teacher. Two gaps remain for LLM2Jev. 
Architecturally, vocabulary-logit readouts degrade when the option count exceeds single-token label identifiers, both logit and sequential pointer readouts suffer from causal order asymmetry (\cref{sec:exp-arch}), and set attention requires additional cross-option modules. PostOpt mitigates order asymmetry by replaying and scoring each option symmetrically after a shared causal prefix. Algorithmically, prior methods rely on decision labels or outcome-level soft targets, whereas SDD directly distills the LLM's own reasoning into per-option representations.

\paragraph{Efficient Explicit Reasoning} Although CoT reasoning \citep{wei2022cot} improves LLM accuracy, verbose traces and ``overthinking'' \citep{chen2024not} incur heavy decoding overhead. A broad literature therefore aims to shorten explicit reasoning traces \citep{sui2025stop,feng2025efficient}. RL methods enforce length penalties or target token budgets \citep{luo2026o1,aggarwal2025l1,arora2026training,team2025kimi,yeo2025demystifying}. Supervised and self-trained methods compress traces through long/short trace pairing \citep{kang2025c3ot}, controllable length directions in parameter space \citep{ma2025cot}, token pruning \citep{xia2025tokenskip}, concise self-training \citep{munkhbat2025self}, or learned step skipping \citep{liu2024can}. Training-free methods curb generation at inference through confidence-based early exit \citep{yang2025deer}, budget- or draft-constrained prompting \citep{han2024tale,xu2025chainofdraft}, or adaptive routing across concise sketching prompts \citep{aytes2025sketch}. All three families shorten the reasoning trace while preserving accuracy, yet still require multi-step autoregressive decoding with growing KV caches. PostOpt and SDD instead collapse inference to a single forward pass with zero generated tokens.

\paragraph{Latent-Space Reasoning} Rather than shortening visible text, latent-space reasoning shifts test-time deliberation into internal computation \citep{zhu2025latentsurvey,chen2026reasoning}. One line generates latent tokens autoregressively, feeding continuous hidden states or soft tokens back as inputs \citep{hao2024training,cheng2024compressed,shen2025codi,zhang2025softthinking,xu2025softcot} or running internal thought rollouts \citep{zelikman2024quietstar}. A second line appends pause or filler tokens to expand hidden computation within a forward pass \citep{goyal2024pause,pfau2024filler}. A third scales computation along depth rather than sequence length via looped Transformer blocks \citep{geiping2025recurrent,saunshi2025looped}. Yet these methods still spend extra test-time compute on internal rollouts, added tokens, or depth iterations, and most still decode text answers autoregressively. PostOpt and SDD instead perform a single standard-depth forward pass to a typed readout, avoiding both extra latent compute and text decoding.

\paragraph{Reasoning Distillation and Internalization} To remove test-time deliberation altogether, another line transfers reasoning strictly during training. Curriculum approaches anneal reasoning away over training, either by progressively dropping CoT tokens \citep{deng2024explicit} or by fading hints out of the input context \citep{liu2026uft}. Weight-internalization methods distill \emph{System-2} outputs or intermediate states into \emph{System-1} weights \citep{yu2024distilling,deng2023implicit}. In parallel, learning using privileged information (LUPI) \citep{vapnik2009new} formalizes training-only side signals, and generalized distillation \citep{lopezpaz2016unifying} transfers them via a privileged teacher's soft targets. Closer to SDD, multi-task rationale distillation trains sequence-to-sequence models on labels and external-LLM explanations while predicting only labels at inference \citep{hsieh2023distilling}. Dual-Head Reasoning Distillation (DHRD) \citep{xu2025dualhead} instead pairs a pooled MLP classifier with a train-only causal language modeling (LM) head on external-teacher rationales. However, prior weight-internalization methods still target autoregressive text decoding, hint annealing (Curriculum) incurs train--test input shift, and LUPI supervises only outcome probabilities (\cref{sec:exp-sdd}). SDD also departs from prior rationale distillation in two ways. First, it self-distills from the same pretrained LLM that initializes the student, requiring no external teacher. Second, unlike DHRD's query-level rationales and fixed-class classifier, it pairs PostOpt's variable-option scalar head with option-conditioned rationales.

\paragraph{Auxiliary-Task Representation Learning} Training with extra tasks that are discarded at test time is a long-standing strategy for improving shared representations across deep learning and RL \citep{caruana1997multitask,jaderberg2017reinforcement,liu2019self,lyle2021effect}. SDD adapts this idea to LLM2Jev by pairing cross-entropy option scoring with option-conditioned next-token prediction. In a causal Transformer, however, an unconstrained auxiliary branch---even in dual-head setups such as DHRD---can read the input independently of the decision head. Without a structural constraint, rationale prediction and option scoring decouple, limiting the benefit of auxiliary supervision (\cref{sec:exp-ablation}).

\paragraph{Information Bottlenecks and Attention-Mask Compression} To couple auxiliary rationale supervision with decision readout, SDD builds on the information bottleneck principle \citep{tishby1999information}, which compresses representations to retain task-relevant signal while discarding extraneous detail. In LLMs, context-compression methods use modified attention masks or summary tokens to pack long inputs and shrink KV caches for autoregressive generation \citep{mu2023learning,chevalier2023adapting,ge2024incontext}. SDD repurposes attention-mask compression for a different goal: representational coupling rather than KV-cache reduction (\cref{eq:bottleneck_mask}). By restricting both the training-only rationale branch and the \texttt{[CLS]} readout to the same shared bottleneck $\mathcal{B}_i$, SDD prevents independent prefix shortcuts and strengthens decision-relevant representations (\cref{sec:exp-mechanism,sec:exp-ablation}).

\section{Conclusion and Future Work}
\label{sec:conclusion}
We formulated LLM2Jev, the problem of adapting a pretrained autoregressive LLM into a single-pass typed decision model, and presented a joint architectural and algorithmic solution. Our architecture, PostOpt, encodes the shared context once and replays each candidate option in parallel from a common starting position, mitigating causal order bias while scaling cleanly to large option sets. Built on PostOpt, SDD transfers the base LLM's deliberative reasoning into fast decision representations by coupling option-level cross-entropy loss with an auxiliary rationale-prediction loss through a narrow shared attention bottleneck. At deployment, both the rationale branch and the language modeling head are discarded, reducing inference to a single forward pass with zero output tokens.

Across 27 non-game benchmarks and nine Orak games, PostOpt outperforms existing single-pass architectures (Logits Readout and Kev) in accuracy as well as robustness to option count and ordering. On top of PostOpt, SDD surpasses label-only SFT and distillation baselines (Curriculum and LUPI), avoiding input-leakage shortcuts while improving sample efficiency and delivering its largest gains on reasoning-intensive tasks. Diagnostic analyses link these gains to stronger internal representations: SDD shifts attention away from uninformative sink tokens toward task-relevant evidence and encodes richer intermediate game dynamics while suppressing surface shortcuts. When trained on expanded gameplay demonstrations, our SDD-fine-tuned Qwen3-4B-Jev plays all nine Orak games end-to-end without task-specific workflows, achieving an average score of 71.2 and outperforming zero-shot Jev 1.14 as well as much larger zero-shot frontier LLMs with thinking enabled, while running nearly $40\times$ faster (187.7\,ms median latency) at $284\times$ lower cost than the second-best, GPT-6.2 Sol.

\paragraph{Limitations and Future Work}
Compiling test-time deliberation into a single forward pass entails inherent trade-offs. Because decision quality is bounded by both single-pass compute and the reasoning capacity of the LLM base model, our 4B model still trails thinking-enabled frontier LLMs on stochastic, deep-lookahead games such as \emph{Slay the Spire} and \emph{2048}. Moreover, because we train without explicit probability calibration, accuracy gains on Choice and Noul tasks do not consistently translate into lower MAE on ordinal Score tasks. Beyond the method itself, our evaluation focuses on offline LoRA fine-tuning of Qwen3 backbones (1.7B--8B) over in-context discrete option sets. These limitations suggest several natural directions: incorporating calibration objectives and online reinforcement learning to sharpen confidence estimates and counter compounding errors in long-horizon environments, as well as scaling SDD to full-parameter training, diverse model families, and stronger external teachers. More broadly, single-pass decision making and autoregressive reasoning are complementary rather than competing paradigms. A fast, well-calibrated \emph{System-1} Jev model can handle routine decisions in milliseconds while escalating uncertain or high-stakes steps to larger \emph{System-2} LLMs, fostering efficient collaboration between \emph{System-1} and \emph{System-2} models.

\bibliographystyle{plainnat}
{\raggedright\bibliography{references}}

\appendix
\section{Benchmarks, Datasets, and Evaluation Protocols}
\label{app:benchmark_introduction}

\subsection{Non-Game Benchmarks: Descriptions and Data Splits}
\label{app:non_game_benchmark}

We evaluate 27 non-game benchmarks across Choice, Noul, and Score tasks, sampling training examples uniformly within each benchmark. \Cref{tab:benchmark_samples} reports the sample counts for all splits: 17 benchmarks are used for training, validation, and ID testing, and the remaining 10 are held out for OOD testing.

\begin{table}[htbp]
  \centering
  \begingroup
  \scriptsize
  \setlength{\tabcolsep}{10pt}
  \renewcommand{\arraystretch}{1.15}
  \newcommand{\na}{\textcolor{finaimuted}{---}}
  \caption{Per-benchmark sample counts for training, validation, ID testing, and OOD testing.}
  \label{tab:benchmark_samples}
  \begin{tabular*}{0.82\linewidth}{@{\extracolsep{\fill}}lcccc@{}}
  \toprule
  \textbf{Benchmark} & \textbf{Train} & \textbf{Val} & \textbf{ID Test} & \textbf{OOD Test} \\\midrule
  \textbf{Choice} \\\midrule
  ANLI & 500 & 100 & 800 & \na \\
  CLINC150 & 500 & 100 & 800 & \na \\
  CLUTRR & 500 & 150 & 800 & \na \\
  ContractNLI & 500 & 100 & 760 & \na \\
  ESCI & 500 & 100 & 800 & \na \\
  GSM8K & 640 & 200 & 800 & \na \\
  HellaSwag & 500 & 100 & 800 & \na \\
  LogiQA & 500 & 100 & 800 & \na \\
  MNLI & 500 & 100 & 760 & \na \\
  ProofWriter & 500 & 150 & 500 & \na \\
  QASC & 500 & 100 & 800 & \na \\
  Reasoning-Horn & 500 & 200 & 800 & \na \\
  StepGame & 640 & 150 & 800 & \na \\
  ARC-Challenge & \na & \na & \na & 800 \\
  BBH & \na & \na & \na & 800 \\
  MMLU-Pro & \na & \na & \na & 800 \\
  PIQA & \na & \na & \na & 800 \\
  WinoGrande & \na & \na & \na & 800 \\
  \midrule
  \textbf{Noul} \\\midrule
  CLADDER & 500 & 200 & 800 & \na \\
  PAWS-Wiki & 500 & 100 & 800 & \na \\
  ProofWriter & 500 & 100 & 300 & \na \\
  BoolQ & \na & \na & \na & 500 \\
  RTE & \na & \na & \na & 500 \\
  StrategyQA  & \na & \na & \na & 500 \\
  WiC & \na & \na & \na & 800 \\
  \midrule
  \textbf{Score} \\\midrule
  HelpSteer2 & 500 & 100 & 800 & \na \\
  SummEval & \na & \na & \na & 500 \\
  \midrule
  \textbf{Total} & \textbf{8{,}780} & \textbf{2{,}150} & \textbf{12{,}720} & \textbf{6{,}800} \\
  \bottomrule
  \end{tabular*}
  \endgroup
\end{table}

The 18 \textbf{Choice} benchmarks span NLI, classification, commonsense, math, and multi-step reasoning. For ID benchmarks, ANLI~\citep{nie2020adversarial}, ContractNLI~\citep{koreeda2021contractnli}, and MNLI~\citep{williams2018mnli} evaluate three-way NLI; CLINC150~\citep{larson2019clinc} and ESCI~\citep{reddy2022esci} cover intent classification and e-commerce relevance; CLUTRR~\citep{sinha2019clutrr}, LogiQA~\citep{liu2020logiqa}, ProofWriter~\citep{tafjord2021proofwriter}, and StepGame~\citep{shi2022stepgame} test relational, deductive, and spatial reasoning; GSM8K~\citep{cobbe2021gsm8k} frames grade-school math as multiple-choice selection; and HellaSwag~\citep{zellers2019hellaswag} and QASC~\citep{allenai2020qasc} test commonsense and science QA. We also construct Reasoning-Horn, a synthetic signed-Horn logic benchmark following the design of ProofWriter, PrOntoQA~\citep{saparov2023prontoqa}, and SimpleLogic~\citep{zhang2023simplelogic}. Each instance has 14~facts and 18~rules, pairing a verified proof chain for the true label with an equal-length blocked decoy chain for the opposite label; an example is shown below. The five OOD Choice benchmarks are ARC-Challenge~\citep{clark2018arc} for science QA, BBH~\citep{suzgun2023bbh} for hard BIG-Bench tasks, MMLU-Pro~\citep{wang2024mmlupro} for 10-option multi-domain reasoning, PIQA~\citep{bisk2020piqa} for physical commonsense, and WinoGrande~\citep{sakaguchi2020winogrande} for pronoun resolution.

The seven \textbf{Noul} benchmarks use binary \texttt{No}/\texttt{Yes} verification. For ID benchmarks, CLADDER~\citep{jin2023cladder} tests causal reasoning, PAWS-Wiki~\citep{zhang2019paws} tests paraphrase detection, and ProofWriter~\citep{tafjord2021proofwriter} verifies deductive conclusions. The four OOD benchmarks are BoolQ~\citep{clark2019boolq} for yes/no reading comprehension, RTE~\citep{glue2019rte} for textual entailment, StrategyQA~\citep{geva2021did} for multi-hop Boolean QA, and WiC~\citep{pilehvar2019wic} for word-sense disambiguation.

The two \textbf{Score} benchmarks evaluate five-point ordinal ratings: HelpSteer2~\citep{wang2024helpsteer2} rates model responses on a 1--5 scale across five attributes, and SummEval~\citep{fabbri2021summeval} rates summaries on a 1--5 scale across four dimensions. Each item--attribute pair forms a single five-option instance.

\begin{promptbox}[Reasoning-Horn Example (Depth $3$, Ground Truth: False)]
\scriptsize
{\sffamily\bfseries\color{finaiblue}[Facts (14)]}\par\smallskip
\begin{tabular}{@{}p{0.44\linewidth}p{0.44\linewidth}@{}}
Remy is mauve.      & Remy is not kind. \\
Remy is purple.     & Remy is not lime. \\
Remy is not steady. & Remy is not cold. \\
Remy is red.        & Remy is golden. \\
Remy is azure.      & Remy is not tan. \\
Remy is cyan.       & Remy is brisk. \\
Remy is not jade.   & Remy is not maroon. \\
\end{tabular}

\medskip
{\sffamily\bfseries\color{finaiblue}[Rules (18)]}\par\smallskip
R09: If Remy is cyan and Remy is not curious, then Remy is plum.\\
{\color{finaigreen!70!black}\textbf{R02: If Remy is not maroon and Remy is cyan, then Remy is not young. [ACTIVE]}}\\
R13: If Remy is not cold and Remy is azure, then Remy is not eager.\\
{\color{red!65!black}\textbf{R16: If Remy is green, then Remy is not soft. [DECOY]}}\\
{\color{finaigreen!70!black}\textbf{R12: If Remy is not young, then Remy is nimble. [ACTIVE]}}\\
R07: If Remy is brisk and Remy is not white, then Remy is not curious.\\
R15: If Remy is not magenta and Remy is black, then Remy is not crimson.\\
R05: If Remy is mauve and Remy is not tan, then Remy is not mild.\\
R01: If Remy is not cold, then Remy is not light.\\
{\color{finaigreen!70!black}\textbf{R18: If Remy is not jade and Remy is nimble, then Remy is not loud. [ACTIVE]}}\\
R03: If Remy is not white and Remy is brisk, then Remy is not magenta.\\
R14: If Remy is mauve, then Remy is lavender.\\
R11: If Remy is not mild and Remy is purple, then Remy is not round.\\
{\color{red!65!black}\textbf{R10: If Remy is not golden, then Remy is green. [DECOY]}}\\
R08: If Remy is cyan and Remy is mauve, then Remy is not white.\\
{\color{red!65!black}\textbf{R17: If Remy is not jade and Remy is not soft, then Remy is loud. [DECOY]}}\\
R06: If Remy is purple and Remy is not crimson, then Remy is orange.\\
R04: If Remy is not lime, then Remy is black.

\medskip
{\sffamily\bfseries\color{finaiblue}[Question \& Options]}\par\smallskip
Using only the stated facts and rules, is the statement ``Remy is loud'' true or false?\\
True means the statement can be proved. False means its explicit negation can be proved.\\
The rules are implications, not equivalences.\\
Options: True \quad/\quad \textbf{False (Ground Truth)}

\medskip
{\sffamily\bfseries\color{finaiblue}[Derivation]}\par\smallskip
{\normalfont\scriptsize
\textbf{Active chain:} \texttt{not maroon} $\land$ \texttt{cyan} $\xrightarrow{\text{R02}}$ \texttt{not young} $\xrightarrow{\text{R12}}$ \texttt{nimble}; \texttt{not jade} $\land$ \texttt{nimble} $\xrightarrow{\text{R18}}$ \texttt{Remy is not loud} (\texttt{False}).\par\smallskip
\textbf{Decoy chain:} \texttt{not golden} $\xrightarrow{\text{R10}}$ \texttt{green} $\xrightarrow{\text{R16}}$ \texttt{not soft}; \texttt{not jade} $\land$ \texttt{not soft} $\xrightarrow{\text{R17}}$ \texttt{Remy is loud}, blocked because \texttt{Remy is golden}.\par\smallskip
Both terminal rules \texttt{R17} and \texttt{R18} share the known fact \texttt{not jade} and neither intermediate predicate appears in the given facts; the other 12 rules are disjoint distractors.}
\end{promptbox}

\subsection{Game Benchmarks}
\label{app:game_benchmarks}

\begin{figure}[htbp]
    \centering
    \includegraphics[width=0.80\textwidth]{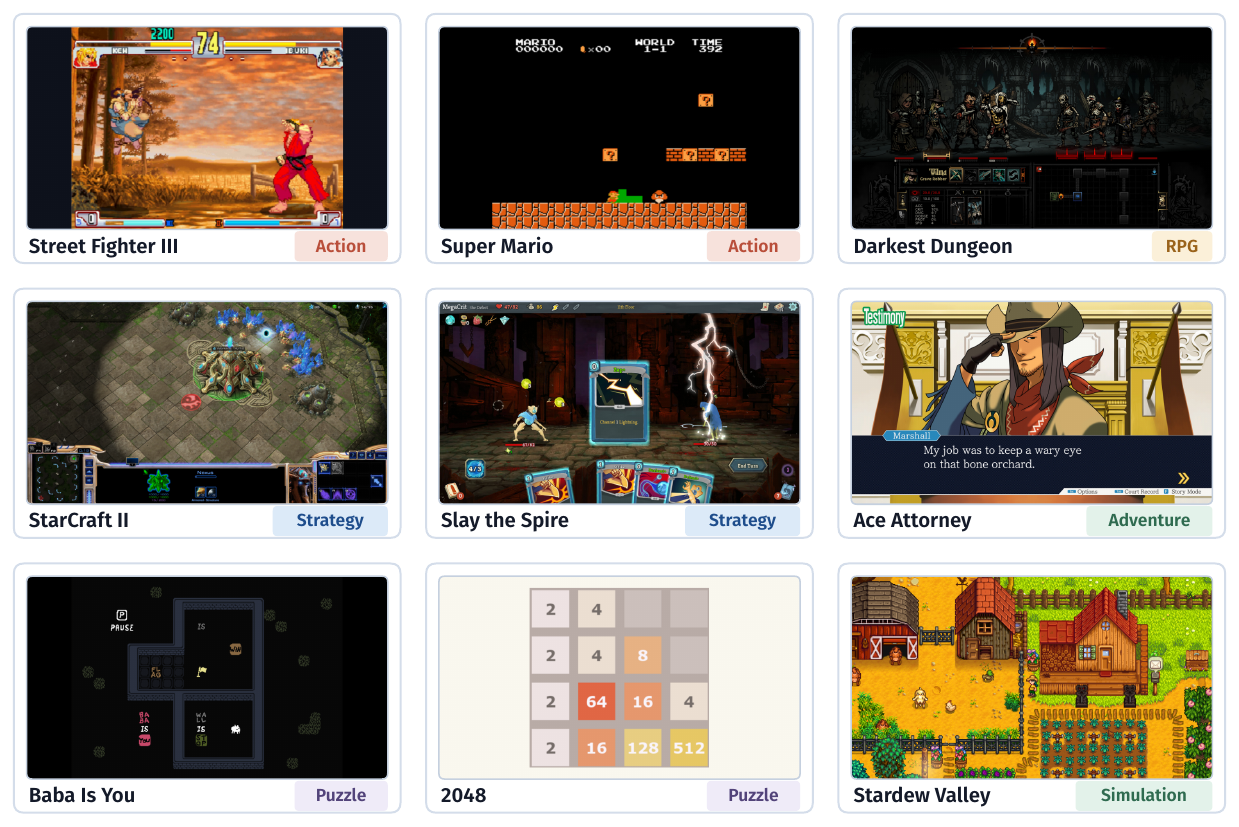}
    \caption{The nine Orak games evaluated in this study span all six genres.}
    \label{fig:orak_games_overview}
\end{figure}

We evaluate on nine of the twelve games in the Orak benchmark~\citep{park2026orak}, spanning all six genres (\cref{fig:orak_games_overview}). Each step provides a text observation and a finite list of candidate actions, matching our Choice setup. We exclude \emph{Her Story}, \emph{Minecraft}, and \emph{Pok\'emon Red} because they require free-form text or code generation rather than discrete action selection.

\subsubsection{Training and Validation Data}
\label{app:game_dataset_stats}
We construct a standard training set and an expanded training set of offline state--action decisions (\cref{tab:game_train_scale}); the standard set corresponds to the $100\%$ scale in \cref{fig:sdd_data_scaling}(c). Ground-truth actions come from scripted trajectories for \emph{Ace Attorney}, \emph{Baba Is You}, and \emph{Stardew Valley}; game-specific solvers for \emph{Street Fighter III}, \emph{Super Mario}, \emph{StarCraft II}, \emph{Slay the Spire}, and \emph{2048}; and GPT-6.1 Sol rollouts for \emph{Darkest Dungeon}. The expanded set additionally includes a small number of human-expert trajectories for \emph{Slay the Spire}.

Both training sets share a held-out validation set of $3{,}325$ states drawn from six games. We exclude \emph{Ace Attorney}, \emph{Baba Is You}, and \emph{Stardew Valley}, as their fixed optimal trajectories would cause train--validation state overlap. Online gameplay is evaluated across all nine games under \cref{app:game_eval_protocol,app:frontier_eval_protocol}, with full results in \cref{app:orak_performance_full}.

\begin{table}[htbp]
  \centering
  \begingroup
  \scriptsize
  \setlength{\tabcolsep}{4pt}
  \renewcommand{\arraystretch}{1.15}
  \caption{Per-game statistics for the standard and expanded game training sets. \textbf{Options} is the mean number of candidate actions per decision, and \textbf{Ratio} is the expanded-to-standard decision ratio.}
  \label{tab:game_train_scale}
  \begin{tabular*}{\linewidth}{@{\extracolsep{\fill}}lrrrrrrr@{}}
  \toprule
  \textbf{Game}
    & \multicolumn{3}{c}{\textbf{Standard Training Set}}
    & \multicolumn{3}{c}{\textbf{Expanded Training Set}}
    & \textbf{Ratio} \\
  \cmidrule(lr){2-4}\cmidrule(lr){5-7}
    & \textbf{Decisions} & \textbf{Episodes} & \textbf{Options}
    & \textbf{Decisions} & \textbf{Episodes} & \textbf{Options}
    & \\
  \midrule
  Street Fighter III & 1{,}512 & 14 & 18.0 & 2{,}451 & 23 & 18.0 & 1.62 \\
  Super Mario & 651 & 173 & 7.0 & 3{,}874 & 487 & 7.0 & 5.95 \\
  Ace Attorney & 170 & 19 & 3.0 & 170 & 19 & 3.0 & 1.00 \\
  Darkest Dungeon & 460 & 14 & 9.2 & 646 & 17 & 9.5 & 1.40 \\
  Stardew Valley & 319 & 9 & 35.5 & 319 & 9 & 35.5 & 1.00 \\
  StarCraft II & 4{,}000 & 45 & 72.0 & 11{,}474 & 45 & 72.0 & 2.87 \\
  Slay the Spire & 1{,}454 & 54 & 6.3 & 8{,}354 & 102 & 6.3 & 5.75 \\
  Baba Is You & 375 & 10 & 4.0 & 1{,}361 & 42 & 4.0 & 3.63 \\
  2048 & 1{,}372 & 42 & 4.0 & 7{,}000 & 42 & 4.0 & 5.10 \\
  \midrule
  \textbf{Total / Mean} & \textbf{10{,}313} & \textbf{380} & \textbf{34.1} & \textbf{35{,}649} & \textbf{786} & \textbf{28.1} & \textbf{3.46} \\
  \bottomrule
  \end{tabular*}
  \endgroup
\end{table}

\FloatBarrier

\subsubsection{Prompt Format and Data Examples}
\label{app:game_data_examples}
For training and single-pass evaluation, we adapt Orak's zero-shot prompt by removing its output-format instructions, listing candidate actions as lettered options, and appending:
\begin{quote}\vspace{-2pt}\small\ttfamily\raggedright
Choose one action from the supplied candidates. Candidate identifiers are arbitrary; read their descriptions.
\end{quote}\vspace{-2pt}
Both training sets share this format; the two examples below show training instances for \emph{2048} and \emph{Baba Is You}.

\begin{promptbox}[Game Data Example: \emph{2048}]
\scriptsize
{\sffamily\bfseries\color{finaiblue}[System Prompt]}\par\smallskip
You are an expert AI agent specialized in playing the 2048 game with advanced strategic reasoning. Your primary goal is to achieve the highest possible tile value while maintaining long-term playability by preserving the flexibility of the board and avoiding premature game over.\par\smallskip
\#\#\# 2048 Game Rules \#\#\#\\
1. The game is played on a 4x4 grid. Zero denotes an empty cell. Tiles slide in one of four directions: `up', `down', `left', or `right'.\\
2. Only two consecutive tiles with the SAME value can merge. Merges cannot occur across empty tiles.\\
3. Merging is directional: row-based merges occur on `left' or `right' actions; column-based merges occur on `up' or `down' actions.\\
4. All tiles first slide in the chosen direction as far as possible, then merges are applied.\\
5. A tile can merge only once per move. When multiple same-value tiles are aligned (e.g., [2, 2, 2, 2]), merges proceed from the movement direction: [2, 2, 2, 2] with `left' -> [4, 4, 0, 0]; [2, 2, 2, 0] with `left' -> [4, 2, 0, 0].\\
6. An action is only valid if it causes at least one tile to slide or merge. Otherwise, the action is ignored, and no new tile is spawned.\\
7. After every valid action, a new tile (90 percent chance of 2, 10 percent chance of 4) appears in a random empty cell.\\
8. The game ends when the board is full and no valid merges are possible.\\
9. Score increases only when merges occur, and the increase equals the value of the new tile created from the merge.\par\smallskip
Choose one action from the supplied candidates. Candidate identifiers are arbitrary; read their descriptions.

\medskip
{\sffamily\bfseries\color{finaiblue}[User Prompt]}\par\smallskip
Current board:\\
{[4, 0, 0, 0]}\\
{[0, 0, 0, 0]}\\
{[8, 0, 0, 2]}\\
{[8, 0, 0, 0]}

\medskip
{\sffamily\bfseries\color{finaiblue}[Action Options]}\par\smallskip
A: Slide up\\
B: Slide down\\
C: Slide right\\
\textbf{D: Slide left (Ground-Truth Action)}

\medskip
{\sffamily\bfseries\color{finaiblue}[Option-Conditioned CoT Analyses]}\par\smallskip
\textbf{A (Slide up):} Sliding up causes the first column to merge two 8s into 16, creating a new 16 in the second row. The fourth column's 2 moves to the top, and a new tile (2 or 4) fills an empty space, potentially increasing high-value tiles but leaving lower-value gaps.\par\smallskip
\textbf{B (Slide down):} Sliding down pushes the 8s in the first column to the bottom, merging them into 16. The 2 in the fourth column moves to the bottom, and a new tile appears in an empty cell, rearranging the board to prioritize bottom-heavy placement.\par\smallskip
\textbf{C (Slide right):} Sliding right moves the 4 to the far right and the 8/2 pair to the right, with no merges. A new tile spawns in an empty cell, creating a scattered layout that may limit future merges but preserves existing tiles.\par\smallskip
\textbf{D (Slide left, Ground-Truth Action):} Sliding left leaves the top row unchanged, moves the 8 and 2 in the third row to the left, and the 8 in the fourth row stays. A new tile fills an empty space, maintaining a compact structure with potential for future merges in the left column.
\end{promptbox}

\begin{promptbox}[Game Data Example: \emph{Baba Is You}]
\scriptsize
{\sffamily\bfseries\color{finaiblue}[System Prompt]}\par\smallskip
You are an AI assistant playing the puzzle game Baba Is You. Your objective is to choose the next one-step movement for the YOU-controlled object.\par\smallskip
Baba Is You Game Mechanics:\\
The ultimate goal is to make the object you control (YOU) touch something defined as WIN.\\
- Rules are formed ONLY when three text blocks are arranged consecutively (directly adjacent with no gaps) in the format [SUBJECT] IS [PROPERTY].\\
- Rules can be arranged horizontally (left to right) or vertically (top to bottom), but the blocks must be in direct contact.\\
- Common properties: YOU (controllable), PUSH (can be moved), STOP (blocks movement), WIN (victory condition).\\
- Text blocks themselves can be pushed.\\
- Often, creating a new rule or breaking an existing rule is key to solving puzzles.\\
- The solution may require multiple rule changes.\\
- If all instances of an object with YOU property are eliminated, you can no longer move.\\
- Common solution patterns include: converting one object to another, changing what object is YOU, making something WIN, negating rules, creating shortcuts.\par\smallskip
Pushing Mechanics and Navigation (IMPORTANT):\\
- To push an object or text block, your controlled object (YOU) must be in the adjacent tile in the direction opposite to the push:\\
\ \ - For pushing UP: YOU at (x:X, y:Y+1) pushes object at (x:X, y:Y).\\
\ \ - For pushing DOWN: YOU at (x:X, y:Y-1) pushes object at (x:X, y:Y).\\
\ \ - For pushing LEFT: YOU at (x:X+1, y:Y) pushes object at (x:X, y:Y).\\
\ \ - For pushing RIGHT: YOU at (x:X-1, y:Y) pushes object at (x:X, y:Y).\\
- IMPORTANT: When getting into position to push, avoid moving directly toward pushable objects.\\
- Example: If you are at (x:8, y:11) and want to push an object at (x:7, y:11) up:\\
\ \ * WRONG: Moving left first would accidentally push the object left.\\
\ \ * CORRECT: Move down first to (x:8, y:12), then left to (x:7, y:12), then up.\\
- Multiple objects in a line can be pushed simultaneously if none are STOP.\par\smallskip
Coordinate System:\\
- (x:0, y:0) is the top-left corner.\\
- x increases right (x+1), decreases left (x-1).\\
- y increases down (y+1), decreases up (y-1).\\
- Each candidate moves the YOU-controlled object by exactly one step in its direction.\par\smallskip
Choose one action from the supplied candidates. Candidate identifiers are arbitrary; read their descriptions.

\medskip
{\sffamily\bfseries\color{finaiblue}[User Prompt]}\par\smallskip
Previous observation:\\
Level: where do i go? | Dimensions: 24x18 (max x: 23, max y: 17)\\
Objects:\\
- object:grass: at positions [(x:2, y:9), (x:3, y:10), (x:3, y:16), (x:8, y:2), (x:18, y:4), (x:19, y:5), (x:20, y:17), (x:21, y:8), (x:21, y:14), (x:22, y:13), (x:22, y:14), (x:23, y:3)]\\
- object:wall: at positions [(x:6, y:7), (x:6, y:8), (x:6, y:9), (x:6, y:10), (x:6, y:11), (x:7, y:7), (x:7, y:11), (x:8, y:7), (x:8, y:11), (x:9, y:7), (x:9, y:11), (x:10, y:3), (x:10, y:4), (x:10, y:5), (x:10, y:6), (x:10, y:7), (x:10, y:11), (x:10, y:12), (x:10, y:13), (x:10, y:14), (x:10, y:15), (x:10, y:16), (x:10, y:17), (x:11, y:3), (x:11, y:11), (x:11, y:17), (x:12, y:3), (x:12, y:11), (x:12, y:17), (x:13, y:3), (x:13, y:11), (x:13, y:17), (x:14, y:3), (x:14, y:11), (x:14, y:17), (x:15, y:3), (x:15, y:11), (x:15, y:17), (x:16, y:3), (x:16, y:11), (x:16, y:17), (x:17, y:3), (x:17, y:4), (x:17, y:5), (x:17, y:6), (x:17, y:7), (x:17, y:8), (x:17, y:9), (x:17, y:10), (x:17, y:11), (x:17, y:12), (x:17, y:13), (x:17, y:14), (x:17, y:15), (x:17, y:16), (x:17, y:17)]\\
- object:tile: at positions [(x:7, y:8), (x:7, y:9), (x:7, y:10), (x:8, y:8), (x:8, y:10), (x:9, y:8), (x:9, y:9), (x:9, y:10), (x:10, y:8), (x:10, y:9), (x:10, y:10)]\\
- text:baba: [(x:7, y:13)] | text:is: [(x:7, y:14), (x:9, y:9), (x:12, y:14)] | text:you: [(x:7, y:15)]\\
- text:flag: [(x:8, y:9)] | object:flag: [(x:12, y:9)] | text:wall: [(x:11, y:13)] | text:stop: [(x:12, y:15)]\\
- text:win: [(x:10, y:9)] | object:baba: [(x:11, y:8)]\\
Active Rules: BABA IS YOU | FLAG IS WIN\par\smallskip
Current observation:\\
Level: where do i go? | Dimensions: 24x18 (max x: 23, max y: 17)\\
Objects:\\
- object:grass: at positions [(x:2, y:9), (x:3, y:10), (x:3, y:16), (x:8, y:2), (x:18, y:4), (x:19, y:5), (x:20, y:17), (x:21, y:8), (x:21, y:14), (x:22, y:13), (x:22, y:14), (x:23, y:3)]\\
- object:wall: at positions [(x:6, y:7), (x:6, y:8), (x:6, y:9), (x:6, y:10), (x:6, y:11), (x:7, y:7), (x:7, y:11), (x:8, y:7), (x:8, y:11), (x:9, y:7), (x:9, y:11), (x:10, y:3), (x:10, y:4), (x:10, y:5), (x:10, y:6), (x:10, y:7), (x:10, y:11), (x:10, y:12), (x:10, y:13), (x:10, y:14), (x:10, y:15), (x:10, y:16), (x:10, y:17), (x:11, y:3), (x:11, y:11), (x:11, y:17), (x:12, y:3), (x:12, y:11), (x:12, y:17), (x:13, y:3), (x:13, y:11), (x:13, y:17), (x:14, y:3), (x:14, y:11), (x:14, y:17), (x:15, y:3), (x:15, y:11), (x:15, y:17), (x:16, y:3), (x:16, y:11), (x:16, y:17), (x:17, y:3), (x:17, y:4), (x:17, y:5), (x:17, y:6), (x:17, y:7), (x:17, y:8), (x:17, y:9), (x:17, y:10), (x:17, y:11), (x:17, y:12), (x:17, y:13), (x:17, y:14), (x:17, y:15), (x:17, y:16), (x:17, y:17)]\\
- object:tile: at positions [(x:7, y:8), (x:7, y:9), (x:7, y:10), (x:8, y:8), (x:8, y:10), (x:9, y:8), (x:9, y:9), (x:9, y:10), (x:10, y:8), (x:10, y:9), (x:10, y:10)]\\
- text:baba: [(x:7, y:13)] | text:is: [(x:7, y:14), (x:9, y:9), (x:12, y:14)] | text:you: [(x:7, y:15)]\\
- text:flag: [(x:8, y:9)] | object:flag: [(x:12, y:9)] | text:wall: [(x:11, y:13)] | text:stop: [(x:12, y:15)]\\
- text:win: [(x:10, y:9)] | object:baba: [(x:12, y:8)]\\
Active Rules: BABA IS YOU | FLAG IS WIN

\medskip
{\sffamily\bfseries\color{finaiblue}[Action Options]}\par\smallskip
A: left x-1\\
\textbf{B: down y+1 (Ground-Truth Action)}\\
C: right x+1\\
D: up y-1

\medskip
{\sffamily\bfseries\color{finaiblue}[Option-Conditioned CoT Analyses]}\par\smallskip
\textbf{A (left x-1):} The player is at (12,8). Moving left to (11,8) is passable as no wall or stop block exists there. However, this action does not directly approach the flag at (12,9), which is the win target. The path to the flag requires downward movement, making this choice less efficient for achieving the goal.\par\smallskip
\textbf{B (down y+1, Ground-Truth Action):} The player is at (12,8). Moving down to (12,9) directly places them on the object:flag at (12,9), which is the WIN target per active rules. This action immediately satisfies the win condition, as the flag is explicitly marked as win in the active rules. No obstacles block this path, making it the optimal choice.\par\smallskip
\textbf{C (right x+1):} The player is at (12,8). Moving right to (13,8) is passable but does not progress toward the flag at (12,9). This action creates a lateral movement away from the win target, requiring additional steps to reach the flag. It is less direct than moving downward.\par\smallskip
\textbf{D (up y-1):} The player is at (12,8). Moving up to (12,7) is passable but does not align with the flag's location at (12,9). This action moves the player away from the win target, increasing the number of steps needed to reach the flag. It is not the most efficient path.
\end{promptbox}
\FloatBarrier

\subsection{Multi-Seed Evaluation Protocols and Episode Budgets for Online Gameplay}
\label{app:game_eval_protocol}

For online gameplay, we train three models per method using different random seeds with identical data and hyperparameters, and adopt two evaluation protocols to ensure fair comparisons under different settings. In controlled comparisons among locally trained methods (\cref{tab:game_all}), our method and all baselines use the same three-seed probability ensemble to reduce variance in online performance caused by training stochasticity. Specifically, at each step we average the three checkpoints' predicted action probabilities, select the highest-probability action, and report mean $\pm$ SD over the evaluation episodes.

In comparisons against zero-shot LLMs (\cref{tab:orak_performance,fig:teaser_orak}), where each baseline makes decisions with a single model, we align with this setting by evaluating each of our three checkpoints independently without ensembling and reporting mean $\pm$ SD over the pooled episodes across all three seeds. This also matches the single-model setup used for the latency and cost measurements in \cref{tab:orak_efficiency}. In both settings, macro-average scores and average ranks are computed from per-game means, and \cref{tab:game_eval_episodes} lists the minimum number of evaluation episodes per game.

\begin{table}[htbp]
  \centering
  \begingroup
  \scriptsize
  \setlength{\tabcolsep}{6pt}
  \renewcommand{\arraystretch}{1.15}
  \caption{Minimum online evaluation episodes per game for locally trained models.}
  \label{tab:game_eval_episodes}
  \begin{tabular*}{\linewidth}{@{\extracolsep{\fill}}lr@{\hspace{2em}}lr@{\hspace{2em}}lr@{}}
  \toprule
  \textbf{Game} & \textbf{Min. Episodes} & \textbf{Game} & \textbf{Min. Episodes} & \textbf{Game} & \textbf{Min. Episodes} \\\midrule
  Street Fighter III & 32 & Darkest Dungeon & 6 & Slay the Spire & 96 \\
  Super Mario & 100 & Stardew Valley & 20 & Baba Is You & 10 \\
  Ace Attorney & 4 & StarCraft II & 14 & 2048 & 200 \\
  \bottomrule
  \end{tabular*}
  \endgroup
\end{table}
\FloatBarrier

\section{Training and Implementation Details}
\label{app:training_implementation}

\subsection{CoT Data Generation}
\label{app:cot_generation}
Across both domains, auxiliary rationales are generated offline by the frozen pretrained LLM (the teacher) and are used only during training. For \textbf{non-game tasks}, we prompt the teacher without the ground-truth label to generate one rationale per training example, with native thinking disabled. The prompt asks for intermediate reasoning without stating the final answer or option identifiers. We then ask the teacher for a final decision from the rationale and retain only rationales that match the ground-truth label; examples without a verified rationale fall back to $\mathcal{L}_{\mathrm{CE}}$ alone. Under SDD, each verified rationale supervises only the ground-truth option branch. For Curriculum and LUPI, we strip explicit mentions of the target option to prevent label leakage.

For \textbf{game environments}, the teacher generates option-conditioned rationales in two stages. Given explicit game rules withheld from the student, the teacher first reasons in a thinking stage and then writes a brief explanation of the immediate state transition and strategic effect for each selected action. We explain all options when a state has at most ten candidates, and otherwise prompt the teacher to choose up to ten, always including the ground-truth action. Only the final explanations supervise $\mathcal{L}_{\mathrm{CoT}}$; examples that fail generation or exceed the context limit are trained with $\mathcal{L}_{\mathrm{CE}}$ alone.

\subsection{Optimization Setup and Default Hyperparameters}
\label{app:training_setting}
We fine-tune Qwen3 backbones with LoRA~\citep{hu2022lora} and AdamW~\citep{loshchilov2019adamw}, using Qwen3-4B by default and Qwen3-1.7B and Qwen3-8B in the backbone-size experiments (\cref{app:model_size_scaling}). Training runs in \texttt{bf16} precision with a OneCycleLR schedule and distributed data parallelism across eight NVIDIA H20 GPUs. \Cref{tab:hyperparams} lists the default hyperparameters, and any ablation-specific changes are noted in the corresponding sections.

\begin{table}[htbp]
  \centering
  \begingroup
  \scriptsize
  \setlength{\tabcolsep}{8pt}
  \renewcommand{\arraystretch}{1.15}
  \caption{Default training configuration and hyperparameters.}
  \label{tab:hyperparams}
  \begin{tabular}{@{}lc@{}}
  \toprule
  \textbf{Hyperparameter} & \textbf{Value} \\
  \midrule
  Backbone & Qwen3-4B \\
  LoRA & $r_{\mathrm{LoRA}}=64$, $\alpha_{\mathrm{LoRA}}=128$ \\
  Epochs & $4$ \\
  Batch size & $64$ \\
  Maximum sequence length & $8{,}192$ \\
  Optimizer & AdamW \\
  Learning rate & $1.0\times10^{-4}$ \\
  Learning-rate scheduler & OneCycleLR (warmup ratio $0.1$) \\
  Weight decay & $0.1$ \\
  Gradient clipping & $1.0$ \\
  Precision & \texttt{bf16} \\
  Hardware & 8 NVIDIA H20 GPUs \\
  Distributed training & DDP \\
  SDD bottleneck width & $B=2$ \\
  SDD auxiliary CoT loss weight & $\lambda=1$ \\
  \bottomrule
  \end{tabular}
  \endgroup
\end{table}
\FloatBarrier

\subsection{Qwen3 Tokenization and Bottleneck Implementation}
\label{app:token_implementation}

\begin{figure}[htbp]
  \centering
  \includegraphics[width=0.98\textwidth]{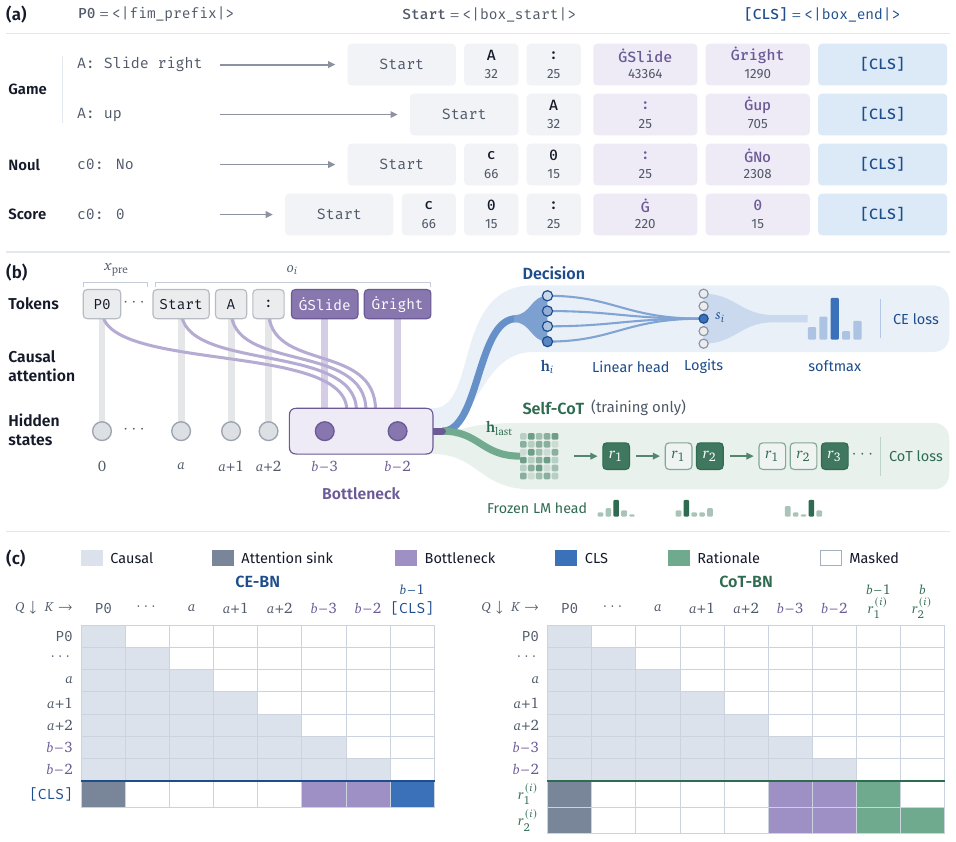}
  \caption{Qwen3 implementation of PostOpt and SDD with $B=2$. \textbf{(a)} Structural-token mapping and tokenization examples. Ġ denotes a leading space in Qwen3's byte-level BPE vocabulary. \textbf{(b)} The state at $b-2$ predicts the first rationale token through the frozen language-model head in parallel with the \texttt{[CLS]} readout. \textbf{(c)} \texttt{[CLS]} and the first rationale token share position $b-1$ under separate CE-BN and CoT-BN masks.}
  \label{fig:qwen3_token_impl}
\end{figure}

We repurpose five unused special tokens from the Qwen3 vocabulary as structural delimiters (\cref{tab:qwen3_special_tokens}), leaving the embedding table and pretrained language-model head $\mathbf{W}_{\mathrm{vocab}}$ unchanged. As shown in \cref{fig:qwen3_token_impl}, each replayed option spans $[a,b)$ with \texttt{[CLS]} at $b-1$. The bottleneck window $\mathcal{B}_i$ consists of the $B$ tokens before \texttt{[CLS]}, extending leftward into the opening delimiter or shared prefix when an option is shorter than $B$. During training, the hidden state at $b-2$ predicts the first rationale token through the frozen $\mathbf{W}_{\mathrm{vocab}}$, while \texttt{[CLS]} and the rationale branch share position $b-1$ under the separate CE-BN and CoT-BN masks. At inference, the rationale branch and $\mathbf{W}_{\mathrm{vocab}}$ are omitted.

\begin{table}[htbp]
  \centering
  \begingroup
  \footnotesize
  \setlength{\tabcolsep}{6pt}
  \renewcommand{\arraystretch}{1.16}
  \caption{Repurposed Qwen3 special tokens and IDs used as structural delimiters across Qwen3-1.7B, 4B, and 8B.}
  \label{tab:qwen3_special_tokens}
  \begin{tabularx}{\textwidth}{l l c X}
  \toprule
  \textbf{Role / Symbol} & \textbf{Qwen3 Token} & \textbf{Token ID} & \textbf{Role in PostOpt / SDD} \\
  \midrule
  Prefix start (\texttt{P0}) & \texttt{<|fim\_prefix|>} & \texttt{151659} & Opens Stage~1 prefix at position 0; kept visible as attention sink in CE-BN and CoT-BN. \\
  Prefix separator & \texttt{<|fim\_middle|>} & \texttt{151660} & Separates shared state $c$ from question $q$ in Stage~1. \\
  Option start & \texttt{<|box\_start|>} & \texttt{151648} & Opening delimiter at index $a$ of each replayed option. \\
  \texttt{[CLS]} & \texttt{<|box\_end|>} & \texttt{151649} & Closing delimiter at index $b-1$ and decision readout position. \\
  \texttt{<decide>} & \texttt{<|fim\_suffix|>} & \texttt{151661} & Query token used only by the Kev baseline. \\
  \bottomrule
  \end{tabularx}
  \endgroup
\end{table}

\FloatBarrier

\section{Additional Architecture Analysis}
\label{app:model-architecture}

\subsection{Comparison of Single-Pass Decision Architectures}
\begin{figure}[htbp]
    \centering
    \includegraphics[width=1.0\textwidth]{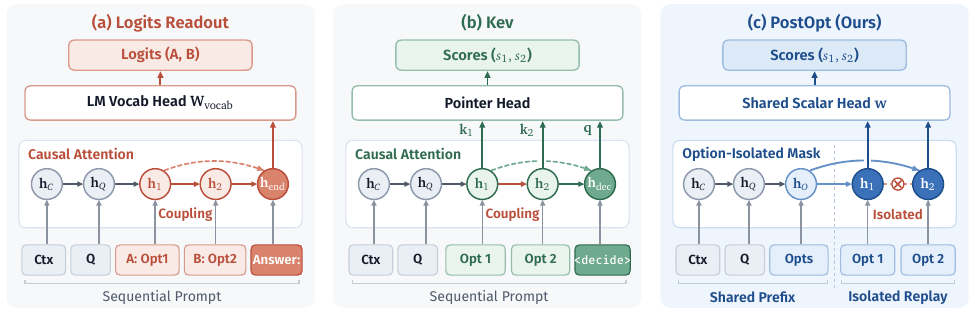}
    \caption{Single-pass decision architectures. \textbf{(a)} Logits Readout uses the LM head to compute the logits of the option labels from $\mathbf{h}_{\mathrm{end}}$. \textbf{(b)} Kev's pointer head matches the query at \texttt{<decide>} against a key computed at the end of each option. \textbf{(c)} PostOpt replays the options in parallel and applies a shared linear head to each \texttt{[CLS]} representation ($s_i=\mathbf{w}^\top\mathbf{h}_i$).}
    \label{fig:arch_comparison_3models}
\end{figure}

The architectures compared in \cref{sec:exp-arch} differ in how they encode and score the options (\cref{fig:arch_comparison_3models}).
Logits Readout and Kev both encode the options sequentially with causal attention.
PostOpt replays each option after the shared prefix so that all branches have access to the full option list.

\subsection{Kev Query and Readout-Head Analysis}
\begin{figure}[t]
  \centering
  \includegraphics[width=0.92\textwidth]{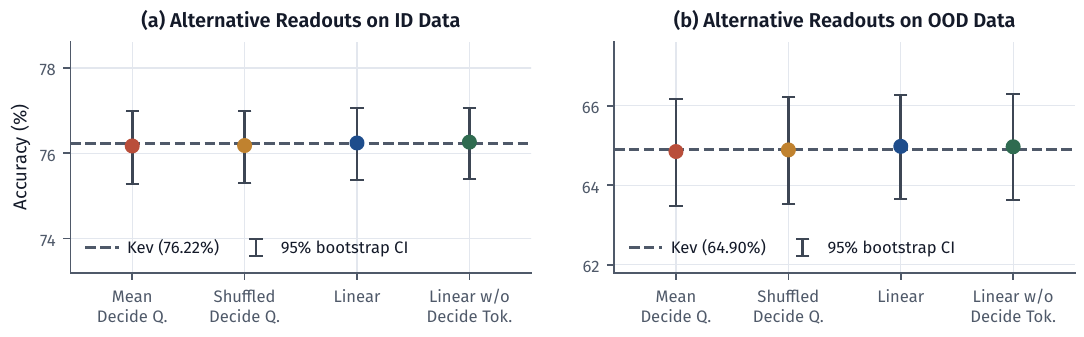}
  \caption{Accuracy (\%) on \textbf{(a)} ID and \textbf{(b)} OOD Choice benchmarks after replacing Kev's \texttt{<decide>} query or pointer head.}
  \label{fig:arch_kev_decide_readout}
\end{figure}

To test whether Kev needs the question-specific query token (\texttt{<decide>}) for each question, we freeze the fine-tuned Qwen3-4B model and replace the \texttt{<decide>} query with either the mean query over the training set or a query from another example.
We also fit a shared linear head to the hidden states at the end of each option and evaluate it with and without \texttt{<decide>}.
On both ID and OOD Choice benchmarks, replacing the query has little effect on accuracy. The shared linear head performs about as well as Kev even without \texttt{<decide>} (\cref{fig:arch_kev_decide_readout}).

\subsection{Cross-Option Attention}
\begin{figure}[htbp]
  \centering
  \includegraphics[width=0.96\textwidth]{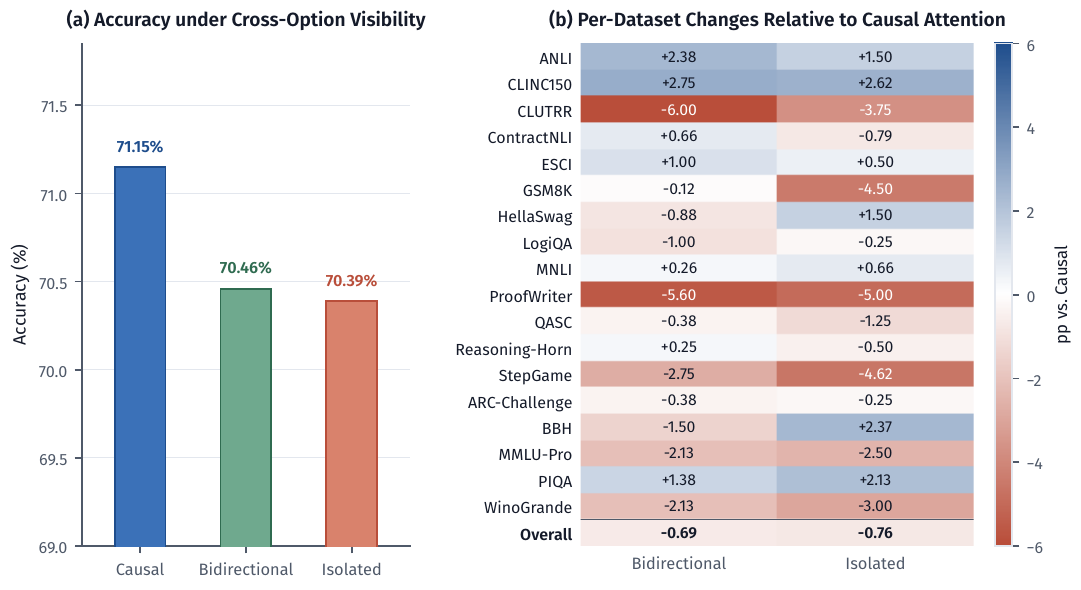}
  \caption{Effect of cross-option attention on Choice benchmarks. \textbf{(a)} Overall accuracy (\%) with a shared linear head. \textbf{(b)} Change in accuracy (pp) on each benchmark relative to causal attention.}
  \label{fig:arch_cross_option_visibility}
\end{figure}

\begin{samepage}
With the shared linear head, we compare three attention masks on Choice benchmarks.
Causal attention allows each option to attend to the last token of earlier options, while bidirectional attention extends this to all options. In the isolated setting, each option can attend only to the question and its own tokens.
Causal attention yields the highest overall accuracy, although the preferred mask varies across benchmarks (\cref{fig:arch_cross_option_visibility}).
\par\end{samepage}

\FloatBarrier

\subsection{Option Replay and Access to the Shared Prefix}
\begin{figure}[t]
  \centering
  \includegraphics[width=0.90\textwidth]{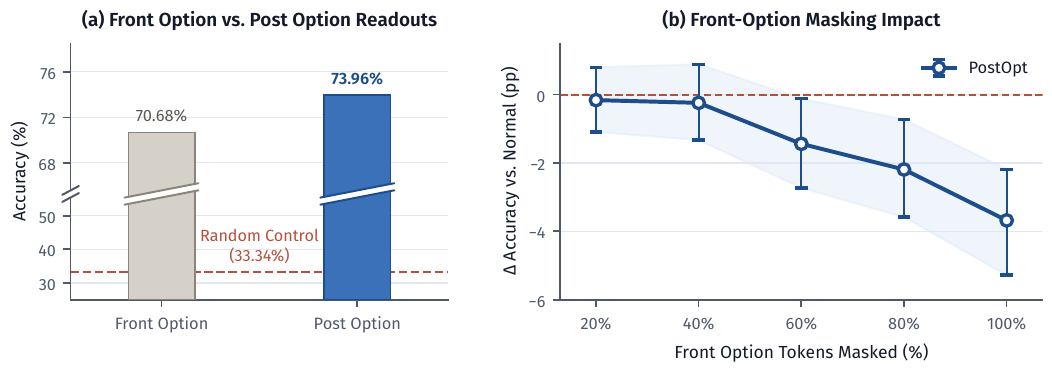}
  \caption{Option replay in PostOpt. \textbf{(a)} Accuracy (\%) of linear probes trained on option representations in the shared prefix (Front Option) or after replay (Post Option).
  \textbf{(b)} Change in accuracy (pp) relative to unmasked PostOpt as a function of the fraction of option tokens masked in the prefix. Error bars show 95\% paired bootstrap confidence intervals.}
  \label{fig:arch_replay_full_context}
\end{figure}

PostOpt retains causal attention in the shared prefix and isolates the options only during replay.
We freeze PostOpt and train two linear probes to predict the ground-truth label. One uses the option representations in the shared prefix and the other uses the representations after replay. Each probe shares its weights across options.
Both outperform a random-selection control trained on shuffled labels, with higher accuracy after replay (\cref{fig:arch_replay_full_context}(a)).

\begin{samepage}
Each PostOpt branch sees its own option twice, once in the shared prefix and once during replay.
To measure how much the model relies on the original list, we progressively mask attention from the replayed options to the option tokens in the prefix at inference (\cref{fig:arch_replay_full_context}(b)).
Accuracy drops when we mask most of the list, even though the full text of each option remains available in its own branch.
\par\end{samepage}

\FloatBarrier

\section{Additional Accuracy and Calibration Results}
\label{app:additional_results}

\subsection{Calibration on Choice and Noul Benchmarks}
\label{app:nongame_ece}
On both the ID and OOD splits of Choice and Noul, SDD achieves higher average accuracy and lower expected calibration error (ECE) than SFT (\cref{tab:nongame_all,tab:ece}).
Curriculum achieves the lowest average ECE even on splits where it is less accurate than SFT. It tends to assign lower probabilities to its top predictions. When a model is overconfident, lowering these probabilities can improve calibration without changing which answers it selects.

\begin{table}[htbp]
  \centering
  \begingroup
  \scriptsize
  \setlength{\tabcolsep}{3.5pt}
  \renewcommand{\arraystretch}{1.15}
  \newcommand{\bestcell}[1]{\hlcell{#1}}

  \caption{Expected calibration error (ECE, $\downarrow$) on Choice and Noul benchmarks.
  We report the mean $\pm$ SD (in~\%) for each benchmark and the macro-average ECE for each split.}
  \label{tab:ece}

  \begin{tabularx}{\textwidth}{lc *{6}{>{\centering\arraybackslash}X}}
  \toprule
  \textbf{Dataset} & \textbf{Split}
    & \makecell{\textbf{Logits}\\\textbf{Readout}}
    & \textbf{Kev}
    & \makecell{\textbf{PostOpt}\\\textbf{(SFT)}}
    & \textbf{Curriculum}
    & \textbf{LUPI}
    & \makecell{\textbf{SDD}\\\textbf{(Ours)}} \\\midrule

  \multicolumn{8}{l}{\textbf{Choice} (ECE $\downarrow$)} \\\midrule
  ANLI & \multirow{13}{*}{ID}
    & \meanstd{15.40}{2.24}
    & \meanstd{13.83}{1.61}
    & \meanstd{14.26}{2.35}
    & \bestcell{\meanstd{\mathbf{7.78}}{3.55}}
    & \meanstd{14.46}{1.07}
    & \meanstd{14.48}{1.80} \\
  CLINC150 &
    & \meanstd{8.15}{1.89}
    & \meanstd{10.04}{1.04}
    & \meanstd{9.14}{0.37}
    & \bestcell{\meanstd{\mathbf{7.31}}{0.54}}
    & \meanstd{8.89}{1.32}
    & \meanstd{8.28}{0.39} \\
  CLUTRR &
    & \meanstd{17.97}{5.74}
    & \meanstd{22.16}{2.70}
    & \meanstd{22.93}{1.62}
    & \bestcell{\meanstd{\mathbf{15.15}}{4.92}}
    & \meanstd{20.67}{1.40}
    & \meanstd{20.86}{3.82} \\
  ContractNLI &
    & \meanstd{9.95}{2.08}
    & \meanstd{9.77}{1.28}
    & \meanstd{10.12}{2.33}
    & \bestcell{\meanstd{\mathbf{5.53}}{2.76}}
    & \meanstd{9.73}{1.08}
    & \meanstd{10.28}{1.14} \\
  ESCI &
    & \meanstd{27.69}{6.49}
    & \meanstd{27.15}{5.11}
    & \meanstd{30.23}{6.95}
    & \bestcell{\meanstd{\mathbf{11.55}}{6.08}}
    & \meanstd{26.00}{3.48}
    & \meanstd{29.98}{4.04} \\
  GSM8K &
    & \meanstd{27.66}{3.84}
    & \meanstd{20.23}{7.16}
    & \meanstd{24.88}{1.73}
    & \bestcell{\meanstd{\mathbf{10.34}}{5.08}}
    & \meanstd{23.73}{2.96}
    & \meanstd{22.15}{3.41} \\
  HellaSwag &
    & \meanstd{7.81}{0.45}
    & \meanstd{7.73}{0.69}
    & \bestcell{\meanstd{\mathbf{6.56}}{1.11}}
    & \meanstd{7.21}{0.72}
    & \meanstd{6.79}{0.53}
    & \meanstd{6.76}{0.68} \\
  LogiQA &
    & \meanstd{28.21}{3.17}
    & \meanstd{27.06}{3.15}
    & \meanstd{27.16}{1.97}
    & \bestcell{\meanstd{\mathbf{22.52}}{3.55}}
    & \meanstd{26.13}{0.92}
    & \meanstd{25.26}{2.03} \\
  MNLI &
    & \meanstd{11.37}{1.34}
    & \meanstd{11.09}{1.30}
    & \meanstd{9.96}{1.28}
    & \bestcell{\meanstd{\mathbf{4.73}}{2.39}}
    & \meanstd{8.46}{0.61}
    & \meanstd{10.01}{1.71} \\
  ProofWriter &
    & \meanstd{16.30}{4.58}
    & \meanstd{14.32}{3.55}
    & \meanstd{15.85}{4.09}
    & \bestcell{\meanstd{\mathbf{7.02}}{2.08}}
    & \meanstd{18.89}{3.94}
    & \meanstd{13.95}{4.08} \\
  QASC &
    & \meanstd{20.36}{3.21}
    & \meanstd{20.19}{2.18}
    & \meanstd{19.72}{2.27}
    & \bestcell{\meanstd{\mathbf{17.90}}{2.62}}
    & \meanstd{19.11}{1.43}
    & \meanstd{18.45}{1.83} \\
  Reasoning-Horn &
    & \meanstd{19.86}{4.37}
    & \meanstd{17.89}{7.15}
    & \meanstd{23.57}{7.82}
    & \bestcell{\meanstd{\mathbf{8.03}}{3.99}}
    & \meanstd{23.43}{7.27}
    & \meanstd{21.25}{7.75} \\
  StepGame &
    & \meanstd{20.64}{7.55}
    & \meanstd{16.36}{4.38}
    & \meanstd{18.31}{4.57}
    & \bestcell{\meanstd{\mathbf{10.84}}{5.35}}
    & \meanstd{17.74}{2.86}
    & \meanstd{20.32}{3.91} \\
  \midrule
  \textbf{Average} & ID
    & $17.80$
    & $16.76$
    & $17.90$
    & \bestcell{$\mathbf{10.45}$}
    & $17.23$
    & $17.08$ \\\midrule

  ARC-Challenge & \multirow{5}{*}{OOD}
    & \meanstd{10.21}{1.72}
    & \meanstd{10.09}{1.24}
    & \meanstd{8.77}{1.07}
    & \bestcell{\meanstd{\mathbf{7.09}}{1.06}}
    & \meanstd{8.10}{0.58}
    & \meanstd{8.77}{1.24} \\
  BBH &
    & \meanstd{31.87}{5.57}
    & \meanstd{35.32}{3.53}
    & \meanstd{33.93}{3.42}
    & \bestcell{\meanstd{\mathbf{22.98}}{5.76}}
    & \meanstd{32.97}{2.17}
    & \meanstd{31.99}{4.10} \\
  MMLU-Pro &
    & \meanstd{42.25}{4.16}
    & \meanstd{37.19}{6.20}
    & \meanstd{38.28}{4.70}
    & \bestcell{\meanstd{\mathbf{24.30}}{4.93}}
    & \meanstd{36.80}{3.10}
    & \meanstd{32.27}{4.68} \\
  PIQA &
    & \meanstd{11.99}{2.40}
    & \meanstd{13.85}{0.72}
    & \meanstd{10.90}{1.89}
    & \bestcell{\meanstd{\mathbf{9.18}}{1.84}}
    & \meanstd{10.59}{0.52}
    & \meanstd{9.57}{1.30} \\
  WinoGrande &
    & \meanstd{30.73}{3.25}
    & \meanstd{27.72}{1.40}
    & \meanstd{29.04}{1.91}
    & \bestcell{\meanstd{\mathbf{25.40}}{2.33}}
    & \meanstd{28.15}{2.13}
    & \meanstd{26.30}{1.90} \\
  \midrule
  \textbf{Average} & OOD
    & $25.41$
    & $24.83$
    & $24.18$
    & \bestcell{$\mathbf{17.79}$}
    & $23.32$
    & $21.78$ \\\midrule

  \multicolumn{8}{l}{\textbf{Noul} (ECE $\downarrow$)} \\\midrule
  CLADDER & \multirow{3}{*}{ID}
    & \meanstd{15.25}{3.02}
    & \meanstd{12.48}{2.74}
    & \meanstd{12.94}{2.16}
    & \bestcell{\meanstd{\mathbf{6.43}}{3.80}}
    & \meanstd{13.32}{1.39}
    & \meanstd{11.18}{2.29} \\
  PAWS-Wiki &
    & \meanstd{11.82}{1.32}
    & \meanstd{10.96}{1.00}
    & \meanstd{11.41}{0.69}
    & \bestcell{\meanstd{\mathbf{5.80}}{3.20}}
    & \meanstd{10.04}{0.47}
    & \meanstd{10.66}{1.59} \\
  ProofWriter &
    & \meanstd{0.62}{0.55}
    & \meanstd{0.37}{0.34}
    & \meanstd{0.45}{0.32}
    & \meanstd{0.87}{0.20}
    & \meanstd{0.53}{0.47}
    & \bestcell{\meanstd{\mathbf{0.24}}{0.19}} \\
  \midrule
  \textbf{Average} & ID
    & $9.23$
    & $7.94$
    & $8.27$
    & \bestcell{$\mathbf{4.37}$}
    & $7.96$
    & $7.36$ \\\midrule

 BoolQ & \multirow{4}{*}{OOD}
    & \meanstd{12.26}{1.56}
    & \meanstd{13.11}{1.36}
    & \meanstd{12.45}{0.80}
    & \bestcell{\meanstd{\mathbf{7.21}}{3.74}}
    & \meanstd{12.29}{0.16}
    & \meanstd{11.03}{0.95} \\
  RTE &
    & \meanstd{10.77}{2.02}
    & \meanstd{11.07}{1.25}
    & \meanstd{10.33}{0.61}
    & \bestcell{\meanstd{\mathbf{6.07}}{2.39}}
    & \meanstd{8.95}{0.96}
    & \meanstd{10.52}{0.77} \\
  StrategyQA &
    & \meanstd{28.82}{2.75}
    & \meanstd{26.17}{1.73}
    & \meanstd{27.76}{3.55}
    & \bestcell{\meanstd{\mathbf{16.26}}{6.96}}
    & \meanstd{27.31}{1.64}
    & \meanstd{27.05}{0.55} \\
  WiC &
    & \meanstd{34.43}{7.87}
    & \meanstd{29.93}{5.06}
    & \meanstd{31.25}{4.38}
    & \bestcell{\meanstd{\mathbf{12.77}}{5.52}}
    & \meanstd{30.29}{3.32}
    & \meanstd{26.64}{5.28} \\
  \midrule
  \textbf{Average} & OOD
    & $21.57$
    & $20.07$
    & $20.45$
    & \bestcell{$\mathbf{10.58}$}
    & $19.71$
    & $18.81$ \\\bottomrule

  \end{tabularx}
  \endgroup
\end{table}
\FloatBarrier

\subsection{Offline Game Action Accuracy and Calibration}
\label{app:game_offline_acc_ece}
On the game validation set, SDD matches the ground-truth action more often than SFT (\cref{tab:game_offline_acc_ece}).
An alternative action may lead to an equally good outcome and still count as an error under this criterion. We therefore evaluate game performance separately in online play (\cref{tab:game_all}).

\begin{table}[htbp]
  \centering
  \begingroup
  \scriptsize
  \setlength{\tabcolsep}{4pt}
  \renewcommand{\arraystretch}{1.15}
  \newcommand{\bestcell}[1]{\hlcell{#1}}
  \caption{Offline action accuracy (Acc, $\uparrow$) and expected calibration error (ECE, $\downarrow$) on the game validation set. We train each model on the standard training set and report the mean $\pm$ SD (in~\%) for each game. The last row of each group reports the macro-average across games.}
  \label{tab:game_offline_acc_ece}
  \begin{tabularx}{\textwidth}{@{}l *{6}{>{\centering\arraybackslash}X}@{}}
  \toprule
  \textbf{Game} & \makecell{\textbf{Logits}\\\textbf{Readout}} & \textbf{Kev}
    & \makecell{\textbf{PostOpt}\\\textbf{(SFT)}} & \textbf{Curriculum} & \textbf{LUPI} & \makecell{\textbf{SDD}\\\textbf{(Ours)}} \\
  \midrule
  \multicolumn{7}{l}{\textbf{Acc} ($\uparrow$)} \\
  \midrule
  2048 & \meanstd{37.75}{1.30} & \meanstd{41.05}{1.21} & \meanstd{41.63}{3.97} & \meanstd{37.35}{1.62} & \meanstd{40.16}{0.65} & \bestcell{\meanstd{\mathbf{49.84}}{3.15}} \\
  Darkest Dungeon & \meanstd{52.66}{0.85} & \meanstd{56.16}{2.38} & \meanstd{56.84}{0.52} & \meanstd{49.27}{0.85} & \meanstd{56.16}{0.71} & \bestcell{\meanstd{\mathbf{60.68}}{2.77}} \\
  Slay the Spire & \meanstd{59.47}{2.12} & \meanstd{58.07}{2.32} & \meanstd{59.73}{0.81} & \meanstd{56.87}{1.86} & \meanstd{59.67}{1.79} & \bestcell{\meanstd{\mathbf{63.40}}{0.53}} \\
  StarCraft II & \meanstd{82.73}{1.61} & \meanstd{83.03}{0.85} & \meanstd{82.34}{1.21} & \meanstd{80.60}{0.85} & \meanstd{82.55}{1.60} & \bestcell{\meanstd{\mathbf{83.59}}{0.60}} \\
  Street Fighter III & \meanstd{37.12}{2.48} & \meanstd{36.17}{1.12} & \meanstd{35.81}{1.33} & \bestcell{\meanstd{\mathbf{38.86}}{0.44}} & \meanstd{36.54}{1.53} & \meanstd{37.19}{0.45} \\
  Super Mario & \meanstd{51.41}{0.93} & \meanstd{48.59}{3.81} & \meanstd{50.23}{2.99} & \meanstd{39.55}{1.63} & \meanstd{50.00}{2.31} & \bestcell{\meanstd{\mathbf{53.29}}{0.54}} \\
  \midrule
  \textbf{Average} & $53.52$ & $53.84$ & $54.43$ & $50.42$ & $54.18$ & \bestcell{$\mathbf{58.00}$} \\
  \midrule
  \multicolumn{7}{l}{\textbf{ECE} ($\downarrow$)} \\
  \midrule
  2048 & \meanstd{9.98}{2.14} & \meanstd{17.12}{3.27} & \meanstd{12.67}{4.24} & \bestcell{\meanstd{\mathbf{6.43}}{0.56}} & \meanstd{7.45}{1.56} & \meanstd{11.57}{3.37} \\
  Darkest Dungeon & \meanstd{15.04}{4.47} & \meanstd{21.30}{1.76} & \meanstd{17.91}{2.91} & \bestcell{\meanstd{\mathbf{10.86}}{0.72}} & \meanstd{15.08}{1.50} & \meanstd{16.37}{2.25} \\
  Slay the Spire & \meanstd{13.62}{3.92} & \meanstd{24.31}{3.69} & \meanstd{19.66}{0.25} & \bestcell{\meanstd{\mathbf{9.17}}{0.90}} & \meanstd{16.78}{2.85} & \meanstd{15.22}{0.20} \\
  StarCraft II & \meanstd{5.53}{0.80} & \meanstd{4.73}{0.35} & \meanstd{5.15}{0.84} & \meanstd{3.61}{0.37} & \bestcell{\meanstd{\mathbf{3.37}}{0.21}} & \meanstd{5.86}{0.99} \\
  Street Fighter III & \meanstd{13.42}{4.04} & \meanstd{13.04}{3.95} & \meanstd{11.52}{1.39} & \bestcell{\meanstd{\mathbf{5.67}}{0.56}} & \meanstd{10.99}{3.20} & \meanstd{10.13}{1.44} \\
  Super Mario & \meanstd{8.75}{3.18} & \meanstd{15.69}{3.80} & \meanstd{9.59}{1.47} & \bestcell{\meanstd{\mathbf{7.05}}{1.82}} & \meanstd{8.18}{1.20} & \meanstd{8.72}{2.71} \\
  \midrule
  \textbf{Average} & $11.06$ & $16.03$ & $12.75$ & \bestcell{$\mathbf{7.13}$} & $10.31$ & $11.31$ \\
  \bottomrule
  \end{tabularx}
  \endgroup
\end{table}
\FloatBarrier

\section{Mechanisms and Effective Regimes}
\label{app:appendix_sdd_analysis}

\subsection{Linear-Probe Protocols and Targets}
\label{app:probe_protocol}
On non-game tasks, we test how well a linear probe can distinguish the ground-truth option from the distractors using the option representations. In games, we test whether each action representation encodes the action's preconditions and consequences. We fit separate probes to frozen PostOpt models trained with SFT and SDD.

\subsubsection{Non-Game Decision Information}


In SDD, the decision token \texttt{[CLS]} reads from the two preceding bottleneck tokens ($B=2$). At layer~36, we probe the mean hidden state of these two tokens and the hidden state at \texttt{[CLS]} separately. We use the same positions in SFT, where \texttt{[CLS]} can attend to the full prefix.

We use stratified 5-fold cross-validation to fit and evaluate $\ell_2$-regularized linear classifiers on 400 non-game test questions (200 ID and 200 OOD).
Since questions vary in the number of options, we use a uniform prior over the $K(x)$ options for each question $x$. The linear-probe information gain $G_{\mathrm{probe}}$ is the mean reduction in cross-entropy on held-out questions relative to this baseline of $\log_2 K(x)$ bits.
Relative to SFT, SDD increases $G_{\mathrm{probe}}$ by $0.08$ bits at the bottleneck and $0.06$ bits at \texttt{[CLS]} (\cref{fig:sdd_mechanism_nongame}(c)).

\subsubsection{Game-Mechanics Targets}

In games, the rules let us probe the consequences of actions the player did not choose. In \emph{2048}, for example, the demonstration specifies a single direction, but we can simulate every move to determine whether it would merge any tiles.
For each candidate action in the validation set, we derive probe targets from the game rules and the current state.
For each target, we train a linear probe on the layer~36
\texttt{[CLS]} representation of the corresponding action.
We use $\ell_2$-regularized logistic regression for binary targets
and ridge regression for continuous targets.
We evaluate both types of probes using the fraction of deviance
explained ($D^2$) on held-out episodes.
Within each game, we give each target equal weight when averaging $D^2$ and report the mean $\pm$ SD over three seeds (\cref{fig:sdd_physics_game}).

In \emph{2048}, we simulate each move on the $4 \times 4$ board to derive three binary targets (whether the move is legal, whether any tiles merge, and whether the largest tile stays in a corner) and three continuous targets (log score gain $\log_2(\mathrm{gain}+1)$, change in the number of empty cells, and change in board monotonicity). We set the change in monotonicity to $0$ for illegal moves.

For \emph{Super Mario}, we use Mario's position and nearby hazards to define four binary trajectory outcomes: landing in a pit, clearing a pit, clearing an enemy or pipe, and landing near a hazard.

For \emph{Slay the Spire}, we predict how much energy remains after the action and how much incoming damage is absorbed by block. For targeted attacks, we also predict the target's health fraction and whether the attack defeats it.

In \emph{Darkest Dungeon}, we predict four properties of the targeted enemy: whether it can be defeated in one hit, its health fraction, its threat level, and whether it is stunned.

For \emph{StarCraft II}, we predict whether the required technology is available, whether the player has sufficient resources and supply, and whether the action is executable.

In \emph{Street Fighter III}, we use the distance to the opponent and the super meter to define four binary targets. They indicate whether a super move is ready, whether the opponent is within melee range, whether the action closes the gap to a distant opponent, and whether it launches a projectile at range.

Across all six games, probes fitted to SDD representations achieve higher mean $D^2$ than those fitted to SFT representations (\cref{fig:sdd_physics_game}(b)).

\subsection{Non-Game Attention Case Studies}
\label{app:appendix_sdd_attention_cases}

\begin{figure}[htbp]
    \centering
    \includegraphics[width=1.0\textwidth]{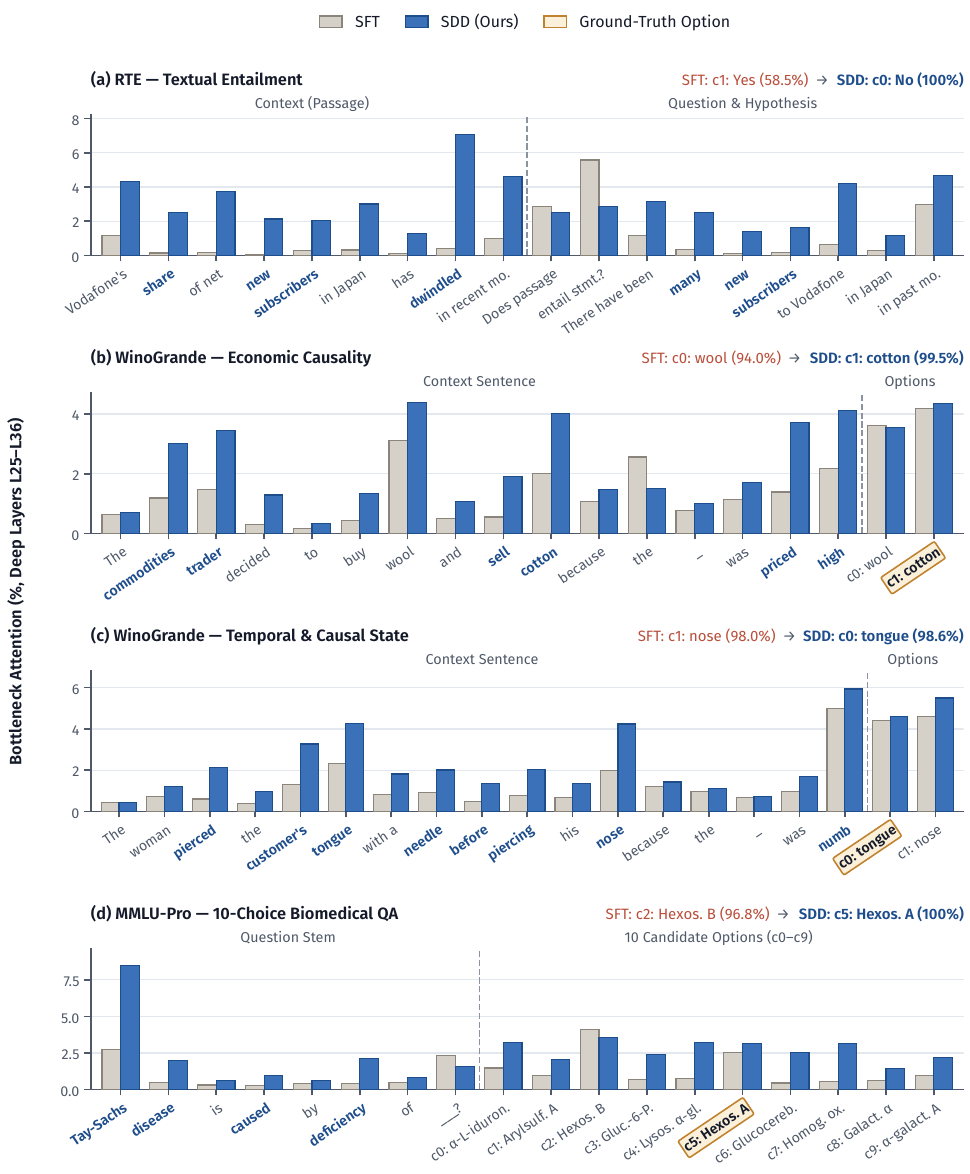}
    \caption{Bottleneck attention on four OOD questions from \textbf{(a)} RTE, \textbf{(b)} and \textbf{(c)} WinoGrande, and \textbf{(d)} MMLU-Pro. Bars show attention on the branch for the ground-truth option, averaged over heads and layers~25--36 and summed over the two positions preceding \texttt{[CLS]}.}
    \label{fig:sdd_case_study_token_attention}
\end{figure}

\Cref{fig:sdd_mechanism_nongame}(d) shows that at layer~36, the bottleneck tokens in SDD allocate more attention to the question and the options in the shared prefix than the corresponding tokens in SFT. To see whether the additional attention falls on words that help distinguish the options, we examine four OOD examples from the probe set that SDD answers correctly and SFT answers incorrectly (\cref{fig:sdd_case_study_token_attention}).

For both models, we examine the attention patterns of the two tokens immediately preceding \texttt{[CLS]} in the ground-truth option branch.
For each of these two tokens, we average its post-softmax attention weights across all heads and layers~25--36~\citep{liu2026seeing}.
We then sum the attention weights from both positions to each word or phrase in the input.

In the RTE example (\cref{fig:sdd_case_study_token_attention}(a)), the passage says that Vodafone's \emph{share} of new subscribers declined. The hypothesis states that Vodafone gained \emph{many} new subscribers. A declining share is consistent with either a large or a small number of new subscribers.
SDD correctly answers ``No'' and assigns more attention than SFT to ``share'' and ``dwindled'' in the passage and to ``many'' in the hypothesis.

In both WinoGrande examples (\cref{fig:sdd_case_study_token_attention}(b,c)), SFT and SDD attend more to the second option than to the first, yet they select different answers.
The surrounding words help resolve the ambiguity. In the first example, SDD attends more than SFT to ``sell'' and ``priced high'' and selects cotton, the commodity the trader sells.
In the second, SDD attends more to ``before'' and ``numb'' and selects the tongue, which was pierced before the nose.

On MMLU-Pro (\cref{fig:sdd_case_study_token_attention}(d)), SDD pays more attention than SFT to ``Tay-Sachs'' and ``deficiency'' and correctly selects hexosaminidase A.
In all four examples, SDD assigns more attention than SFT to words that help distinguish the options.

\subsection{Game Attention Case Studies}
\label{app:appendix_sdd_attention_cases_game}
To see which state tokens receive more attention under SDD, we apply the analysis in \cref{app:appendix_sdd_attention_cases} to the demonstrated action, grouping input tokens by state variable and candidate action.

\begin{figure}[htbp]
    \centering
    \includegraphics[width=1.0\textwidth]{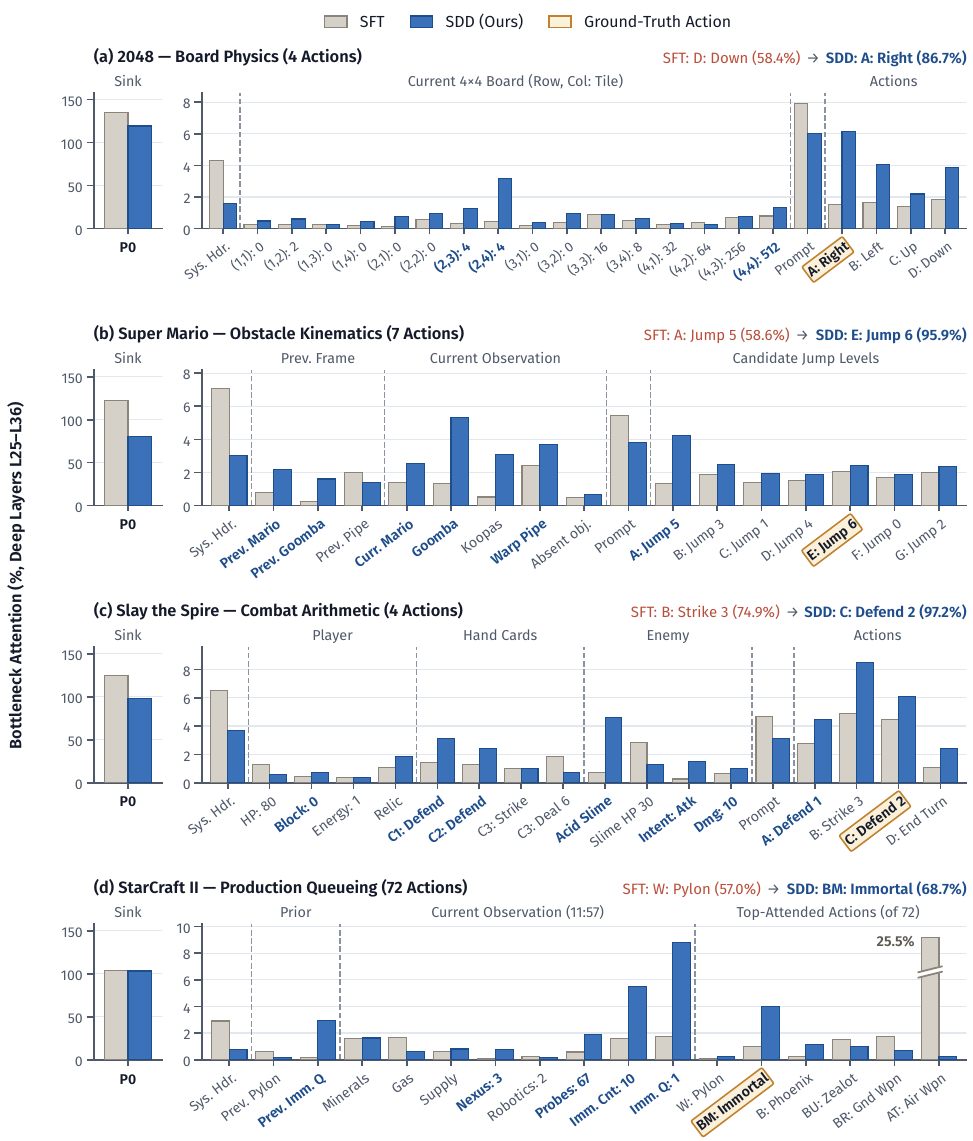}
    \caption{Bottleneck attention in \textbf{(a)} \emph{2048}, \textbf{(b)} \emph{Super Mario}, \textbf{(c)} \emph{Slay the Spire}, and \textbf{(d)} \emph{StarCraft II}. On the branch for the ground-truth action, we average attention over heads and layers~25--36 and sum the weights from the two tokens preceding \texttt{[CLS]}. We show the initial sink token (P0) on a separate scale because the sum can exceed $100\%$.}
    \label{fig:sdd_case_study_token_attention_game}
\end{figure}

In all six games, SDD gives more attention than SFT to the words and numbers describing the current state and less to the fixed instructions.
Within the observation, SDD also devotes a smaller share of attention than SFT to punctuation and whitespace.
\Cref{fig:sdd_case_study_token_attention_game} shows four states in which SDD matches the demonstration and SFT does not.

In \emph{2048} (\cref{fig:sdd_case_study_token_attention_game}(a)), SDD pays more attention than SFT to the two adjacent fours in the second row.
SFT selects Down, which leaves the fours unmerged. SDD selects Right, merging them into an eight directly above another eight. Moving Left would also merge the fours, but only Right sets up a second merge on the next move.

In \emph{Super Mario} (\cref{fig:sdd_case_study_token_attention_game}(b)), SDD chooses a higher jump than SFT (Jump~6 vs.\ Jump~5). To judge how high to jump, the player must account for both the pipe and the nearby Goomba's movement relative to Mario.
SDD pays more attention than SFT to the pipe in the current frame and to the positions of Mario and the Goomba in both frames.

In \emph{Slay the Spire} (\cref{fig:sdd_case_study_token_attention_game}(c)), the enemy is about to deal 10 damage, and the player has no block.
SDD assigns more attention than SFT to the enemy's intent and the player's lack of block.
SFT selects Strike, which would use the last energy point and deal 6 damage to an enemy with 30 health. The enemy would survive and deal the full 10 damage. SDD instead selects Defend, which would block part of the attack.

In \emph{StarCraft II} (\cref{fig:sdd_case_study_token_attention_game}(d)), the player has ten Immortals but only one more in production across two Robotics Facilities.
SDD pays more attention than SFT to the number of Immortals on the field and especially to the number in production.
SDD chooses to train another Immortal, while SFT chooses to build a Pylon even though one is already under construction.

The action that receives the most attention need not receive the highest score. In \cref{fig:sdd_case_study_token_attention_game}(b,c), SDD attends most to Jump~5 and Strike among the candidate actions, yet selects Jump~6 and Defend, respectively.

\subsection{Effect of Backbone Size}
\label{app:model_size_scaling}
\begin{figure}[t]
  \centering
  \includegraphics[width=0.96\linewidth]{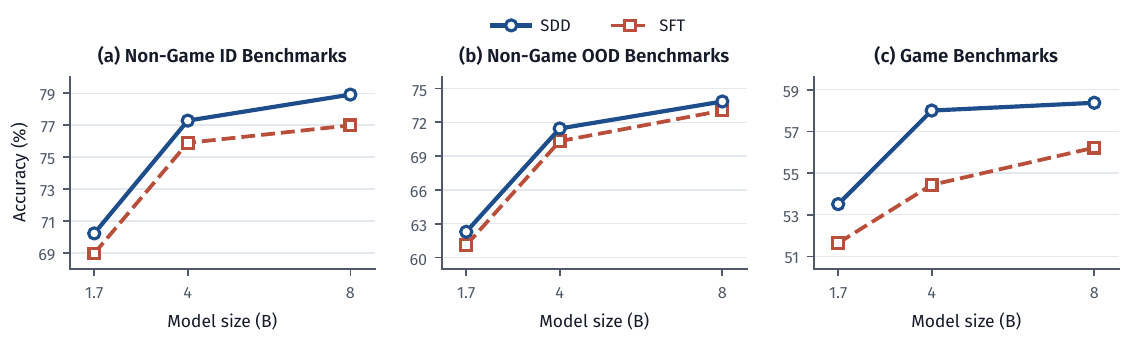}
  \caption{Macro-average accuracy (\%) of SDD and SFT as a function of backbone size. Panels \textbf{(a)} and \textbf{(b)} show ID and OOD accuracy on Choice and Noul benchmarks. Panel \textbf{(c)} shows offline action accuracy on the game validation set.}
  \label{fig:sdd_model_scaling}
\end{figure}

To examine whether the gains from SDD generalize across model sizes,
we compare SDD with SFT on Qwen3-1.7B, Qwen3-4B, and Qwen3-8B
(\cref{fig:sdd_model_scaling}).
At each scale, we use the same pretrained model to generate rationales and initialize the student.
SDD consistently outperforms SFT across all three model sizes on
both ID and OOD non-game benchmarks and on the game benchmark.

\FloatBarrier
\section{Ablations and Hyperparameter Robustness}
\label{app:additional_ablations}

\subsection{CoT Generation Quality: Teacher Thinking and Rule Grounding}
\label{app:cot_gen_quality}

By default, the frozen Qwen3-4B teacher generates game rationales in two stages. It first reasons about the candidate actions using explicit game rules and then writes an explanation for each selected action (\cref{app:cot_generation}). We test how the teacher's thinking stage and its access to the rules each affect the student's decision accuracy (\cref{sec:exp-ablation}).

Starting from this default (Full CoT), we either skip the thinking stage but retain the rules (w/o Thinking) or replace the rules with a generic prompt but retain the thinking stage (w/o Rules). We keep the student's input prompt and training procedure fixed (\cref{app:training_setting}). In all three settings, only the final explanations supervise rationale prediction.

\begin{table}[htbp]
  \centering
  \begingroup
  \footnotesize
  \setlength{\tabcolsep}{4pt}
  \renewcommand{\arraystretch}{1.18}
  \newcommand{\bestcell}[1]{\hlcell{#1}}
  \caption{SDD performance on the game validation set under three CoT
  generation settings. \textbf{Macro Acc} reports mean $\pm$ SD (\%).
  Other columns report means, with NLL and Margin macro-averaged
  across games.}
  \label{tab:game_ablation_cot_gen}
  \begin{tabular*}{\textwidth}{@{\extracolsep{\fill}}lcccccc@{}}
  \toprule
  \textbf{CoT Variant}
    & \makecell[c]{\textbf{Macro Acc}\\\textbf{(\%)}}
    & \makecell[c]{\textbf{Bal.\ Acc}\\\textbf{(\%)}}
    & \makecell[c]{\textbf{Macro NLL}\\\textbf{($\downarrow$)}}
    & \makecell[c]{\textbf{Margin}\\\textbf{($\uparrow$)}}
    & \makecell[c]{\textbf{Ep.4 CoT}\\\textbf{Loss}}
    & \makecell[c]{\textbf{Ep.4 CE}\\\textbf{Loss ($\downarrow$)}} \\
  \midrule
  \textbf{Full CoT (Thinking + Rules)}
    & \bestcell{\meanstd{\mathbf{58.00}}{0.94}}
    & \bestcell{$\mathbf{45.75}$}
    & \bestcell{$\mathbf{1.1665}$}
    & \bestcell{$\mathbf{0.787}$}
    & $0.8777$
    & \bestcell{$\mathbf{0.6226}$} \\
  w/o Thinking
    & \meanstd{56.23}{0.61}
    & $44.25$
    & $1.1848$
    & $0.619$
    & $0.6763$
    & $0.6703$ \\
  w/o Rules
    & \meanstd{56.98}{0.60}
    & $44.60$
    & $1.1893$
    & $0.673$
    & $0.9447$
    & $0.6540$ \\
  \bottomrule
  \end{tabular*}
  \endgroup
\end{table}

\begin{figure}[htbp]
    \centering
    \includegraphics[width=0.98\linewidth]{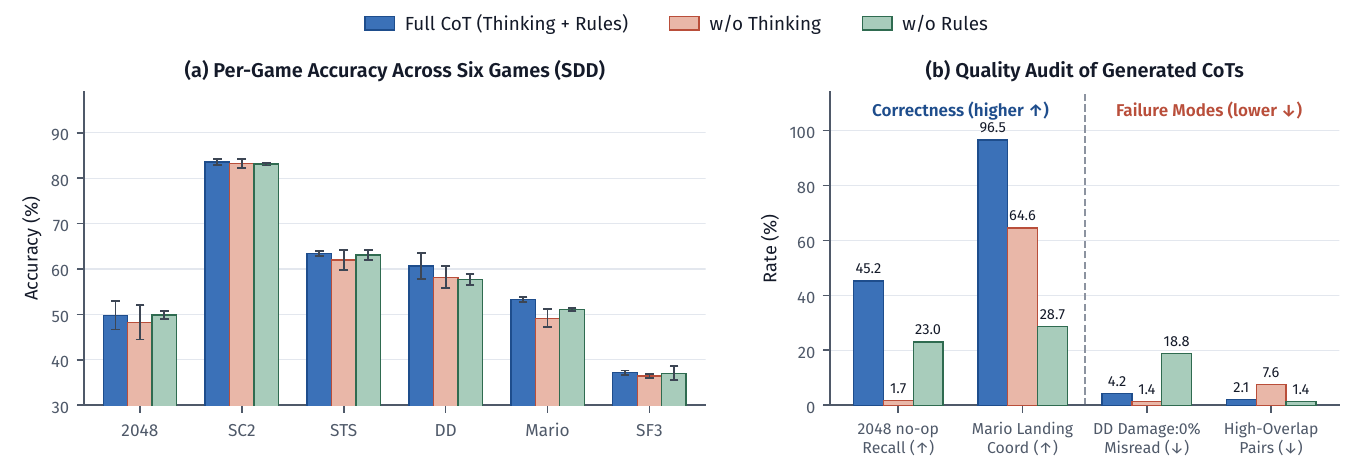}
    \caption{Effect of teacher thinking and explicit game rules on SDD. \textbf{(a)} Validation accuracy (mean~$\pm$~SD) by game. \textbf{(b)} Programmatic audit of the training rationales.}
    \label{fig:sdd_ablation_cot_gen_game}
\end{figure}




Full CoT yields the highest macro-average action accuracy
(\cref{tab:game_ablation_cot_gen,fig:sdd_ablation_cot_gen_game}(a)).
Interestingly, skipping the teacher's thinking stage leads to a lower
auxiliary CoT loss but worse decision accuracy.
As shown in \cref{fig:sdd_ablation_cot_gen_game}(b), the resulting
rationales are more repetitive and often fail to distinguish between
actions with different consequences.
Such rationales may be easier to predict but less informative for
decision-making.

Removing explicit game rules has a different effect.
The rationales remain diverse, but the teacher makes more errors
when applying game mechanics, such as miscalculating landing coordinates
in \emph{Super Mario} or misinterpreting damage modifiers in
\emph{Darkest Dungeon}.

\subsection{Ablation of CoT-BN and CE-BN}
\label{app:write_read_synergy}
The two masks in \cref{eq:bottleneck_mask} restrict how the rationale branch (CoT-BN) and the decision branch (CE-BN) access the input. To separate their effects on action accuracy, we enable or disable each mask independently while retaining CoT supervision in all four variants (\cref{fig:sdd_method}).

CE-BN alone raises macro-average accuracy by $0.97$~pp over \mbox{SDD (no BN)} (\cref{tab:sdd_ablation_2x2_game}). The effect of adding CoT-BN depends on whether CE-BN is active. With CE-BN, mean accuracy rises by a further $0.42$~pp. Without it, mean accuracy falls by $0.33$~pp. In the latter setting, \texttt{[CLS]} can still attend directly to the shared prefix even though the rationale branch must use the bottleneck.

\begin{table}[htbp]
  \centering
  \begingroup
  \scriptsize
  \setlength{\tabcolsep}{12pt}
  \renewcommand{\arraystretch}{1.15}
  \newcommand{\bestcell}[1]{\hlcell{#1}}
  \newcommand{\na}{\textcolor{finaimuted}{---}}
  \caption{Ablation of CoT-BN and CE-BN on the game validation set ($B=2$). We report macro-average action accuracy as the mean $\pm$ SD. $\Delta$ denotes the change in accuracy (pp) relative to \mbox{SDD (no BN)}.}
  \label{tab:sdd_ablation_2x2_game}
  \begin{tabular}{lcccc}
  \toprule
  \textbf{Variant} & \textbf{CoT-BN} & \textbf{CE-BN} & \textbf{Macro Acc (\%)} & \textbf{$\Delta$ (pp)} \\
  \midrule
  SDD (no BN) & \textcolor{finaimuted}{\ding{55}} & \textcolor{finaimuted}{\ding{55}} & \meanstd{56.61}{0.60} & \na \\
  CoT-BN only & \ding{51} & \textcolor{finaimuted}{\ding{55}} & \meanstd{56.28}{0.64} & $-0.33$ \\
  CE-BN only & \textcolor{finaimuted}{\ding{55}} & \ding{51} & \meanstd{57.58}{1.22} & $+0.97$ \\
  \textbf{SDD} & \ding{51} & \ding{51} & \bestcell{\meanstd{\mathbf{58.00}}{0.94}} & \bestcell{$\mathbf{+1.39}$} \\
  \bottomrule
  \end{tabular}
  \endgroup
\end{table}

\FloatBarrier

\subsection{Sensitivity to the Auxiliary CoT Loss Weight}
\label{app:cot_loss_weight}
\begin{figure}[htbp]
  \centering
  \includegraphics[width=0.68\linewidth]{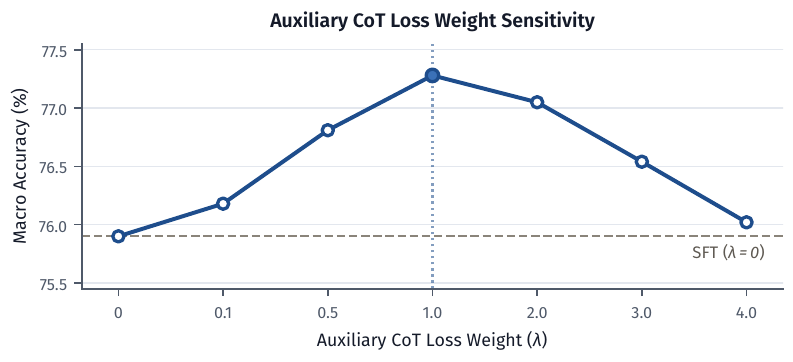}
  \caption{Sensitivity to the auxiliary CoT loss weight $\lambda$, measured by non-game ID macro-average accuracy.}
  \label{fig:sdd_cot_w}
\end{figure}

We next examine how much weight to give the auxiliary CoT loss relative to the decision loss (\cref{eq:sdd_total_loss}). We vary $\lambda$ with both masks enabled for all positive values. The point at $\lambda=0$ in \cref{fig:sdd_cot_w} denotes plain PostOpt SFT.

On the non-game ID validation split, macro-average accuracy exceeds the SFT baseline at every positive weight tested. Accuracy peaks at $\lambda=1$, which we use in the main experiments.

\FloatBarrier

\subsection{CoT Supervision: Ground-Truth vs.\ All Selected Actions}
\label{app:cot_supervision_scope}
In game environments, SDD provides rationale supervision for both
the ground-truth action and selected alternative actions.
To assess the benefit of supervising alternative actions, we compare
this setting with a variant that uses only the rationale for the
ground-truth action.

As shown in \cref{tab:cot_supervision_scope}, extending rationale
supervision to alternative actions improves macro-average action
accuracy and reduces sample-weighted NLL.
One possible explanation is that predicting the consequences of
alternative actions helps the model distinguish between actions
with similar immediate effects but different downstream consequences.

\begin{table}[htbp]
  \centering
  \footnotesize
  \renewcommand{\arraystretch}{1.15}
  \setlength{\tabcolsep}{10pt}
  \caption{Effect of CoT supervision on alternative actions. We report mean results on the game validation set.}
  \label{tab:cot_supervision_scope}
  \begin{tabular}{@{}lcc@{}}
  \toprule
  \textbf{CoT Supervision} & \textbf{Macro Acc (\%)} $\uparrow$ & \textbf{Sample-Weighted NLL} $\downarrow$ \\
  \midrule
  Ground-truth action only & $56.18$ & $1.1116$ \\
  \textbf{All selected actions} & \hlcell{$\mathbf{58.00}$} & \hlcell{$\mathbf{1.0932}$} \\
  \bottomrule
  \end{tabular}
\end{table}

\FloatBarrier

\section{Online Gameplay Performance and Efficiency}
\label{app:online_gameplay}

\subsection{Evaluation Settings for Frontier LLMs and Official Jev}
\label{app:frontier_eval_protocol}

The Orak results in \cref{sec:exp-orak} draw on three sets of evaluations. We evaluate three frontier LLMs and the official Jev model (Jev 1.14) under the settings in \cref{tab:frontier_eval_config}. For our trained models, we follow the protocol in \cref{app:game_eval_protocol}. The remaining baseline scores and the \emph{Human (Novice)} scores come from the original Orak study~\citep{park2026orak}.

For each of the four models in \cref{tab:frontier_eval_config}, we use Orak's default of five completed episodes per game, with four exceptions. To account for greater variability in \emph{2048} and \emph{Slay the Spire}, we allow up to ten episodes per game. We use smaller budgets for two deterministic games, with three episodes for \emph{Baba Is You} and two for \emph{Ace Attorney}. We exclude failed runs.

\begin{table}[htbp]
  \centering
  \begingroup
  \scriptsize
  \setlength{\tabcolsep}{4pt}
  \renewcommand{\arraystretch}{1.15}
  \caption{Evaluation configurations for the three frontier LLMs and the official Jev model in \cref{tab:orak_performance,tab:orak_performance_full}.}
  \label{tab:frontier_eval_config}
  \begin{tabularx}{\linewidth}{l *{4}{>{\raggedright\arraybackslash}X}}
  \toprule
  \textbf{Setting} & \textbf{GPT-6.2 Sol} & \textbf{Gemini 4 Argon} & \textbf{Claude Opus 4.6} & \textbf{Jev 1.14} \\
  \midrule
  Model ID & \makecell[tl]{\texttt{gpt-6.2-sol-}\\\texttt{2026-11-17}} & \texttt{gemini-4-argon} & \texttt{claude-opus-4-6} & \texttt{jev-1.14.0} \\
  Agent & Discrete-action (thinking) & Discrete-action (thinking) & Discrete-action (thinking) & Same as Ours (single-pass) \\
  Temperature & \texttt{1} (API default) & \texttt{0} & \texttt{0} & N/A (not exposed) \\
  Reasoning Effort & \texttt{medium} & \texttt{medium} & \texttt{high} & None \\
  Thinking Budget & Shared in output cap & \texttt{4096} tokens & Shared in output cap & None \\
  Max Output Tokens & \texttt{5120} (incl.\ thinking) & \texttt{5120} (incl.\ thinking) & \texttt{5120} (incl.\ thinking) & 0 (typed probabilities) \\
  \bottomrule
  \end{tabularx}
  \endgroup
\end{table}
\FloatBarrier

\subsection{Full Orak Performance Comparison}
\label{app:orak_performance_full}
\Cref{tab:orak_performance_full} lists all 18 models used to compute the average ranks in \cref{tab:orak_performance}. For each game, we rank the models by mean episode score, excluding \emph{Human (Novice)}. We then average each model's ranks over the nine games. Each game thus carries equal weight regardless of the number of episodes.
\begin{table}[htbp]
  \centering
  \begingroup
  \scriptsize
  \setlength{\tabcolsep}{1.2pt}
  \renewcommand{\arraystretch}{1.15}
  \newcommand{\topone}[1]{\hlcellsm{#1}}
  \newcommand{\na}{\textcolor{finaimuted}{---}}
  \caption{Full 18-model Orak leaderboard on a normalized 0--100 scale ($\uparrow$, mean $\pm$ SD over episodes). We take the scores for the first two model groups and \emph{Human (Novice)} from Orak and evaluate the third group using the settings in \cref{tab:frontier_eval_config}. For Qwen3-4B-Jev (Ours), we pool episodes across three independently evaluated checkpoints trained with SDD on the expanded game training set (\cref{app:game_eval_protocol}). \textbf{Avg.\ Rank} ($\downarrow$) excludes \emph{Human (Novice)}.}
  \label{tab:orak_performance_full}
  \begin{tabular*}{\textwidth}{@{\extracolsep{\fill}}lccccccccc@{\hspace{6pt}}cc@{}}
  \toprule
  \multirow{2}{*}{\textbf{Model}}
    & \multicolumn{2}{c}{\textbf{Action}}
    & \textbf{Adv.}
    & \textbf{RPG}
    & \textbf{Sim.}
    & \multicolumn{2}{c}{\textbf{Strategy}}
    & \multicolumn{2}{c}{\textbf{Puzzle}}
    & \multicolumn{2}{c}{\textbf{Overall}} \\
  \cmidrule(lr){2-3}\cmidrule(lr){4-4}\cmidrule(lr){5-5}\cmidrule(lr){6-6}\cmidrule(lr){7-8}\cmidrule(lr){9-10}\cmidrule(lr){11-12}
    & \textbf{SF3} & \textbf{Mario} & \textbf{AA} & \textbf{DD} & \textbf{SV}
    & \textbf{SC2} & \textbf{STS} & \textbf{Baba} & \textbf{2048}
    & \textbf{Avg.} & \textbf{Avg.\ Rank} \\
  \midrule
  \emph{Human (Novice)}
    & \meanstd{20.0}{20.0} & \meanstd{100.0}{0.0} & \meanstd{87.8}{2.6} & \meanstd{90.3}{2.0} & \meanstd{69.8}{19.9}
    & \meanstd{33.3}{57.7} & \meanstd{52.9}{23.2} & \meanstd{100.0}{0.0} & \meanstd{22.7}{10.4}
    & 64.1 & \na \\
  \midrule
  Llama-3.2-1B
    & \meanstd{0.0}{0.0} & \meanstd{18.7}{8.6} & \meanstd{1.3}{2.2} & \meanstd{0.0}{0.0} & \meanstd{0.0}{0.0}
    & \meanstd{0.0}{0.0} & \meanstd{0.0}{0.0} & \meanstd{6.7}{11.5} & \meanstd{0.0}{0.1}
    & 3.0 & 16.9 \\
  Llama-3.2-3B
    & \meanstd{13.3}{5.8} & \meanstd{31.8}{10.1} & \meanstd{4.6}{1.3} & \meanstd{47.5}{39.2} & \meanstd{0.0}{0.0}
    & \meanstd{0.0}{0.0} & \meanstd{0.0}{0.0} & \meanstd{20.0}{0.0} & \meanstd{0.3}{0.2}
    & 13.1 & 14.1 \\
  Qwen-2.5-3B
    & \meanstd{20.0}{0.0} & \meanstd{23.4}{14.1} & \meanstd{20.0}{17.4} & \meanstd{44.8}{22.2} & \meanstd{0.0}{0.0}
    & \meanstd{0.0}{0.0} & \meanstd{0.0}{0.0} & \meanstd{13.3}{11.5} & \meanstd{0.1}{0.1}
    & 13.5 & 14.6 \\
  Qwen-2.5-7B
    & \meanstd{16.7}{11.5} & \meanstd{27.2}{9.6} & \meanstd{9.3}{0.2} & \meanstd{88.8}{2.0} & \meanstd{0.0}{0.0}
    & \meanstd{0.0}{0.0} & \meanstd{5.0}{0.0} & \meanstd{20.0}{0.0} & \meanstd{0.6}{0.4}
    & 18.6 & 13.4 \\
  Minitron-4B
    & \meanstd{16.7}{11.5} & \meanstd{24.4}{6.0} & \meanstd{35.7}{4.5} & \meanstd{0.0}{0.0} & \meanstd{0.0}{0.0}
    & \meanstd{0.0}{0.0} & \meanstd{0.0}{0.0} & \meanstd{20.0}{0.0} & \meanstd{0.1}{0.0}
    & 10.8 & 14.3 \\
  Minitron-8B
    & \meanstd{23.3}{5.8} & \meanstd{31.3}{12.8} & \meanstd{29.9}{3.6} & \meanstd{63.8}{30.4} & \meanstd{0.0}{0.0}
    & \meanstd{0.0}{0.0} & \meanstd{0.0}{0.0} & \meanstd{20.0}{0.0} & \meanstd{0.7}{0.7}
    & 18.8 & 12.6 \\
  \midrule
  GPT-4o-mini
    & \meanstd{16.7}{11.5} & \meanstd{28.8}{8.8} & \meanstd{28.4}{2.8} & \meanstd{81.3}{5.8} & \meanstd{16.1}{27.8}
    & \meanstd{75.0}{50.0}& \meanstd{3.3}{2.9} & \meanstd{13.3}{11.5} & \meanstd{1.1}{1.0}
    & 29.3 & 11.7 \\
  GPT-4o
    & \meanstd{29.7}{14.3} & \meanstd{34.1}{14.2} & \meanstd{85.3}{1.5} & \meanstd{93.4}{1.5}& \meanstd{81.4}{4.8}
    & \topone{\meanstd{\mathbf{100.0}}{0.0}}& \meanstd{23.6}{22.1} & \meanstd{20.0}{0.0} & \meanstd{5.6}{1.5}
    & 52.6 & 5.8 \\
  GPT-5
    & \meanstd{19.5}{11.0} & \meanstd{31.6}{10.5} & \meanstd{59.1}{26.5} & \meanstd{92.9}{0.7} & \meanstd{92.3}{8.6}
    & \meanstd{25.0}{50.0} & \meanstd{26.2}{19.4} & \topone{\meanstd{\mathbf{100.0}}{0.0}}& \meanstd{10.2}{2.1}
    & 50.8 & 6.8 \\
  o3-mini
    & \meanstd{33.3}{15.3} & \meanstd{34.9}{14.6} & \meanstd{91.7}{1.5}& \meanstd{89.0}{2.1} & \meanstd{55.1}{16.0}
    & \meanstd{25.0}{50.0} & \meanstd{15.0}{0.0} & \meanstd{73.3}{46.2}& \meanstd{25.3}{7.3}
    & 49.2 & 6.4 \\
  Gemini-2.5-Pro
    & \meanstd{13.3}{11.5} & \meanstd{38.0}{14.4}& \meanstd{55.7}{3.4} & \meanstd{93.7}{1.6}& \meanstd{59.2}{10.1}
    & \topone{\meanstd{\mathbf{100.0}}{0.0}}& \meanstd{51.9}{31.9}& \meanstd{73.3}{46.2}& \meanstd{5.1}{2.5}
    & 54.5 & 6.6 \\
  Claude-3.7
    & \meanstd{16.7}{11.5} & \meanstd{31.7}{8.2} & \meanstd{81.9}{1.6} & \meanstd{89.9}{2.5} & \meanstd{53.6}{20.9}
    & \meanstd{50.0}{57.7} & \meanstd{15.0}{0.0} & \meanstd{46.7}{46.2} & \meanstd{5.3}{2.7}
    & 43.4 & 8.7 \\
  DeepSeek-R1
    & \meanstd{20.0}{0.0} & \meanstd{28.7}{13.2} & \meanstd{83.3}{1.5} & \meanstd{91.7}{1.1} & \meanstd{66.1}{11.5}
    & \meanstd{50.0}{57.7} & \meanstd{24.9}{17.1} & \meanstd{20.0}{0.0} & \meanstd{11.5}{3.4}
    & 44.0 & 7.8 \\
  \midrule
  GPT-6.2 Sol
    & \meanstd{28.0}{11.0} & \meanstd{47.1}{22.6} & \meanstd{92.8}{4.5} & \meanstd{93.6}{1.0} & \meanstd{75.9}{0.0}
    & \meanstd{40.0}{54.8} & \topone{\meanstd{\mathbf{81.3}}{20.6}} & \topone{\meanstd{\mathbf{100.0}}{0.0}} & \topone{\meanstd{\mathbf{61.3}}{26.2}}
    & 68.9 & 3.6 \\
  Gemini 4 Argon
    & \topone{\meanstd{\mathbf{36.0}}{5.5}} & \meanstd{55.4}{18.5} & \meanstd{88.7}{0.0} & \topone{\meanstd{\mathbf{94.8}}{1.1}} & \meanstd{83.0}{0.0}
    & \meanstd{25.0}{50.0} & \meanstd{59.1}{33.4} & \topone{\meanstd{\mathbf{100.0}}{0.0}} & \meanstd{25.8}{16.3}
    & 63.1 & 3.1 \\
  Claude Opus 4.6
    & \meanstd{26.0}{15.2} & \meanstd{21.4}{0.0} & \meanstd{36.8}{16.4} & \meanstd{94.5}{1.4} & \meanstd{41.7}{32.0}
    & \meanstd{80.0}{44.7} & \meanstd{20.1}{16.3} & \meanstd{0.0}{0.0} & \meanstd{1.4}{1.2}
    & 35.8 & 9.5 \\
  Jev 1.14
    & \meanstd{6.0}{5.5} & \meanstd{19.7}{1.2} & \meanstd{10.0}{0.0} & \meanstd{92.9}{1.4} & \meanstd{14.6}{20.1}
    & \meanstd{0.0}{0.0} & \meanstd{31.9}{15.0} & \meanstd{0.0}{0.0} & \meanstd{4.6}{2.5}
    & 20.0 & 12.9 \\
  \midrule
  \textbf{Ours}
    & \meanstd{30.0}{0.0} & \topone{\meanstd{\mathbf{56.2}}{29.6}} & \topone{\meanstd{\mathbf{94.1}}{5.1}} & \meanstd{93.6}{2.5} & \topone{\meanstd{\mathbf{94.9}}{6.1}}
    & \topone{\meanstd{\mathbf{100.0}}{0.0}} & \meanstd{52.6}{29.2} & \topone{\meanstd{\mathbf{100.0}}{0.0}} & \meanstd{19.7}{11.3}
    & \topone{\textbf{71.2}} & \topone{\textbf{2.4}} \\
  \bottomrule
  \end{tabular*}
  \endgroup
\end{table}
\FloatBarrier

\subsection{Per-Game Latency, Token Usage, and Cost}
\label{app:orak_efficiency}

We evaluate Qwen3-4B-Jev and GPT-6.2 Sol on the same game states.
After warmup, we issue one request at a time and measure end-to-end
latency at the client.
Input token counts differ slightly due to differences in tokenization
and prompt formatting.

We estimate inference costs per 1{,}000 decisions.
For Qwen3-4B-Jev, we use the median server-side latency and an H20
rental rate of \$1.06 per GPU-hour.\footnote{Median of 24 public
on-demand quotes for an H20 96GB, GPUZone, 29 November 2026.
\url{https://www.gpuzone.com/gpus/h20}.}
For GPT-6.2 Sol, we apply uncached API rates of \$2.00 per million
input tokens and \$10.00 per million output tokens to the measured
token counts.\footnote{Standard uncached API pricing for
\texttt{gpt-6.2-sol-2026-11-17}, November 2026.}
\Cref{tab:orak_efficiency_detail} reports per-game results.

\begin{table}[htbp]
  \centering
  \begingroup
  \scriptsize
  \setlength{\tabcolsep}{1.8pt}
  \renewcommand{\arraystretch}{1.15}
  \caption{Per-game latency, token usage, and inference cost on matched
    game states. We run Qwen3-4B-Jev on a single H20 GPU with a batch
    size of 1 and no output-token generation.
    \textbf{$\Delta$ Tot.} denotes the percentage change in total token
    usage relative to GPT-6.2 Sol.
    \textbf{P50} and \textbf{P95} report client-side end-to-end latency,
    while \textbf{P50\textsubscript{srv}} denotes the median server-side
    latency used to estimate GPU cost.
    \textbf{Spd.} and \textbf{Ratio} denote the speedup and cost ratio,
    respectively (GPT-6.2 Sol / Ours).
    We compute \textbf{$\Delta$ Tot.}, \textbf{Spd.}, and \textbf{Ratio}
    in the \textbf{Macro Average} row from the corresponding nine-game
    averages.}
  \label{tab:orak_efficiency_detail}
  \begin{tabular*}{\textwidth}{@{\extracolsep{\fill}}l rrr r r rr rrr r rrr@{}}
  \toprule
  \multirow{3}{*}{\textbf{Game}}
    & \multicolumn{5}{c}{\textbf{Tokens / Decision ($\downarrow$)}}
    & \multicolumn{6}{c}{\textbf{Latency (ms, $\downarrow$)}}
    & \multicolumn{3}{c}{\textbf{Cost (\$/1k, $\downarrow$)}} \\
  \cmidrule(lr){2-6}\cmidrule(lr){7-12}\cmidrule(l){13-15}
    & \multicolumn{3}{c}{\textbf{GPT-6.2 Sol}}
    & \textbf{Ours}
    & \multirow{2}{*}{\makecell[c]{\textbf{$\Delta$ Tot.}\\\textbf{($\downarrow$)}}}
    & \multicolumn{2}{c}{\textbf{GPT-6.2 Sol}}
    & \multicolumn{3}{c}{\textbf{Ours}}
    & \multirow{2}{*}{\makecell[c]{\textbf{Spd.}\\\textbf{($\uparrow$)}}}
    & \textbf{GPT-6.2}
    & \multirow{2}{*}{\textbf{Ours}}
    & \multirow{2}{*}{\makecell[c]{\textbf{Ratio}\\\textbf{($\uparrow$)}}} \\
  \cmidrule(lr){2-4}\cmidrule(lr){5-5}\cmidrule(lr){7-8}\cmidrule(lr){9-11}
    & \textbf{In} & \textbf{Out} & \textbf{Tot.} & \textbf{Tot.} &
    & \textbf{P50} & \textbf{P95} & \textbf{P50} & \textbf{P95} & \textbf{P50\textsubscript{srv}} &
    & \textbf{Sol} & & \\
  \midrule
  Street Fighter III & 1{,}006 & 616 & 1{,}622 &   963   & $-40.6\%$ & 7{,}521 &  8{,}758 & 176.2 & 226.3 &  89.8 & 42.7$\times$ &  8.17 & 0.0264 & 309$\times$ \\
  Super Mario        &   967   & 705 & 1{,}672 &   932   & $-44.3\%$ & 7{,}764 &  8{,}939 & 180.2 & 194.1 &  87.8 & 43.1$\times$ &  8.99 & 0.0259 & 348$\times$ \\
  Ace Attorney       &   807   & 535 & 1{,}342 &   742   & $-44.7\%$ & 6{,}269 &  6{,}819 & 150.9 & 164.6 &  68.1 & 41.5$\times$ &  6.96 & 0.0201 & 347$\times$ \\
  Darkest Dungeon    & 1{,}403 & 745 & 2{,}148 & 1{,}344 & $-37.4\%$ & 7{,}870 &  8{,}467 & 203.8 & 353.0 & 124.5 & 38.6$\times$ & 10.25 & 0.0367 & 280$\times$ \\
  Stardew Valley     & 1{,}284 & 569 & 1{,}853 & 1{,}342 & $-27.6\%$ & 6{,}629 &  7{,}172 & 211.3 & 251.4 & 128.9 & 31.4$\times$ &  8.26 & 0.0380 & 218$\times$ \\
  StarCraft II       & 1{,}610 & 515 & 2{,}125 & 1{,}658 & $-22.0\%$ & 6{,}064 &  7{,}315 & 240.7 & 255.2 & 158.9 & 25.2$\times$ &  8.37 & 0.0468 & 179$\times$ \\
  Slay the Spire     &   878   & 779 & 1{,}657 &   809   & $-51.2\%$ & 8{,}469 & 10{,}829 & 151.5 & 183.0 &  76.0 & 55.9$\times$ &  9.54 & 0.0224 & 426$\times$ \\
  Baba Is You        & 1{,}667 & 783 & 2{,}450 & 1{,}712 & $-30.1\%$ & 8{,}458 & 10{,}849 & 247.3 & 261.0 & 166.8 & 34.2$\times$ & 11.17 & 0.0491 & 227$\times$ \\
  2048               &   609   & 681 & 1{,}290 &   531   & $-58.8\%$ & 8{,}107 &  8{,}922 & 127.4 & 148.2 &  52.3 & 63.6$\times$ &  8.03 & 0.0154 & 521$\times$ \\
  \midrule
  \textbf{Macro Average} & \textbf{1{,}137} & \textbf{659} & \textbf{1{,}795} & \textbf{1{,}115} & $\mathbf{-37.9\%}$ & \textbf{7{,}461} & \textbf{8{,}674} & \textbf{187.7} & \textbf{226.3} & \textbf{105.9} & $\mathbf{39.7\times}$ & \textbf{8.86} & \textbf{0.0312} & $\mathbf{284\times}$ \\
  \bottomrule
  \end{tabular*}
  \endgroup
\end{table}

\end{document}